\pdfoutput=1
\PassOptionsToPackage{table,dvipsnames}{xcolor}
\documentclass[]{opticslab}

\usepackage{amsmath}
\usepackage{amssymb}
\usepackage{amsfonts}
\usepackage{mathtools}
\usepackage{amsthm}
\usepackage{enumitem}
\usepackage{url}
\usepackage{float}
\usepackage{pifont}
\usepackage{makecell}
\usepackage{fontawesome5}

\definecolor{icmlblue}{HTML}{2B5B8E}
\definecolor{icmlteal}{HTML}{2C7A72}
\definecolor{icmlamber}{HTML}{C86D3B}
\definecolor{icmlred}{HTML}{9E3B33}
\definecolor{icmlslate}{HTML}{475569}

\newcommand{\benchname}{\textsc{OpticsLab}}
\newcommand{\passrate}{Pass Rate}

\title{\benchname{}: Can LLM Agents Run Laboratory Experiments?}

\author[1]{Hongjin Qian}
\author[2]{Jingsong Gao}
\author[1,3]{Lei Xiong}
\author[3]{Yuyang Hu}
\author[3]{Guanting Dong}
\author[3]{Yutao Zhu}
\author[3]{\newline Zhicheng Dou}
\author[1,*]{Zheng Liu}

\affiliation[1]{Beijing Academy of Artificial Intelligence}
\affiliation[2]{Kansas State University}
\affiliation[3]{Renmin University of China}
\contribution[*]{Corresponding author}
\correspondence{\texttt{\{chienqhj,\,zhengliu1026\}@gmail.com}}

\abstract{
Rapid advances in reasoning and agentic capabilities are pushing large language models (LLMs) across the frontiers of science, even prompting claims of AI-assisted solutions to Millennium Prize Problems such as Navier--Stokes and the Riemann Hypothesis. Yet in experimental science a sound argument is not enough: answers must be won at the bench from noisy, imperfect instruments under a finite budget, and reported with an error bar that covers the truth. Moving evaluation from reasoning to hands-on experimentation, we introduce \textbf{\benchname{}}, an interactive benchmark testing whether LLM agents can run laboratory experiments. \benchname{} simulates tabletop optics through a fast four-layer forward-physics engine that covers geometric routing, wave propagation, light--matter interaction, and detection, while injecting six classes of real-world imperfections: fabrication tolerances, mount offsets, actuator backlash, thermal drift, detector noise, and irreversible optical damage. Spanning 20 laboratory topics grounded in published experiments, monographs, and metrology standards, the benchmark procedurally instantiates tasks under hidden physical states that serve directly as verifiable ground truth, enabling deterministic grading without an LLM judge. Expert protocols reviewed by optics specialists solve $92$--$100\%$ of each topic's instances. We further validate the simulator against real laboratory data: calibrated on one measurement, it accurately predicts a second, held-out measurement. Evaluating 18 closed- and open-weight LLMs shows that running laboratory experiments remains far from solved: even the best-performing model we evaluated, Claude Opus~5.5, passes only around half of the tasks under strict calibration and scores zero when assembling complex setups from scratch on our hardest topic, while smaller open-weight models barely succeed at all.
}

\metadata[{\faGlobe\ Homepage}]{\href{https://runlab.live/}{\texttt{https://runlab.live}}}
\metadata[{\raisebox{-0.2ex}{\includegraphics[height=1em]{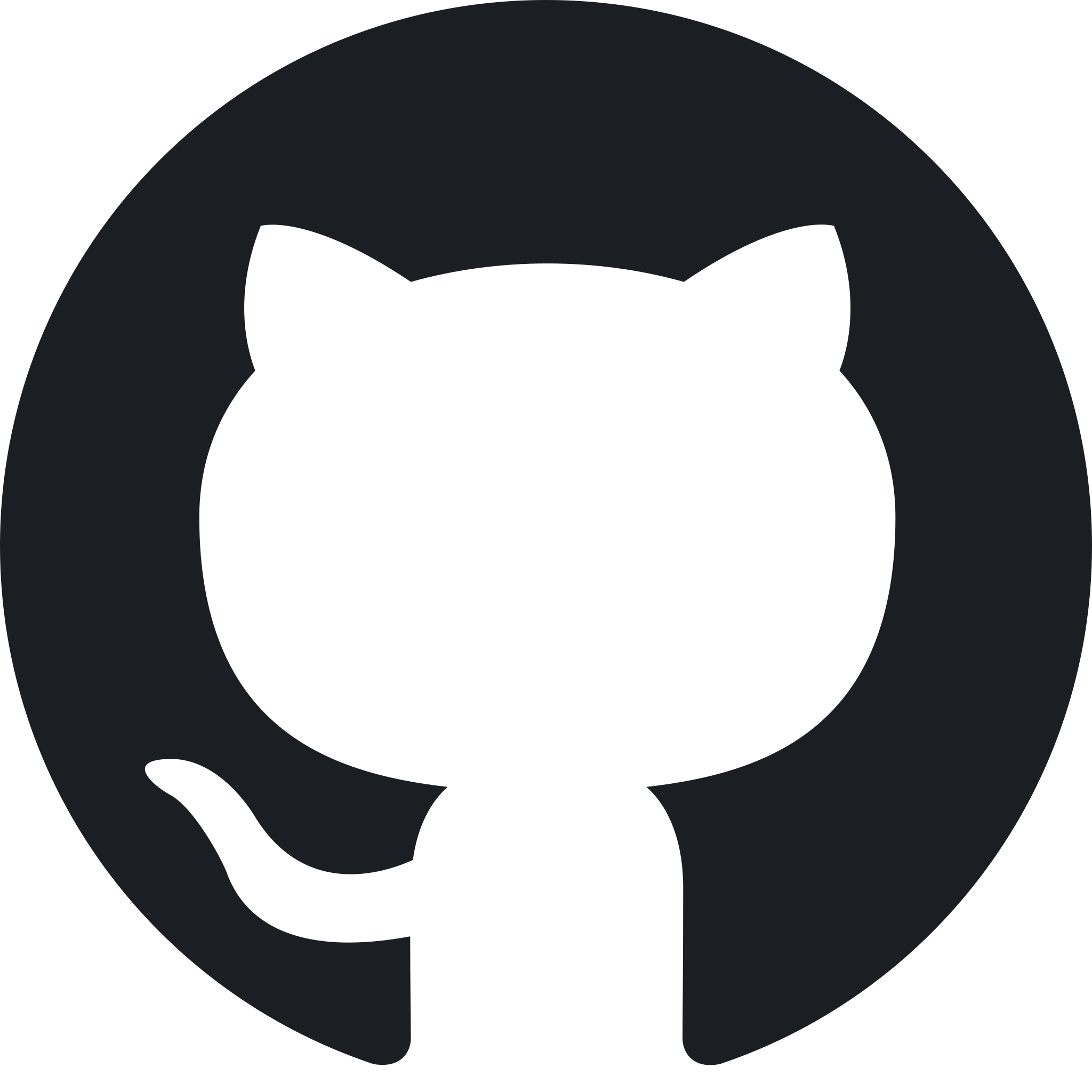}}\ Code \& Environment}]{\href{https://github.com/qhjqhj00/OpticsLab}{\texttt{https://github.com/qhjqhj00/OpticsLab}}}

\AtBeginDocument{\setlength{\parfillskip}{0pt plus 0.75\textwidth}\setlength{\emergencystretch}{1.5em}}

\begin{document}

\maketitle

\begin{figure}[H]
    \centering
    \includegraphics[width=0.95\linewidth]{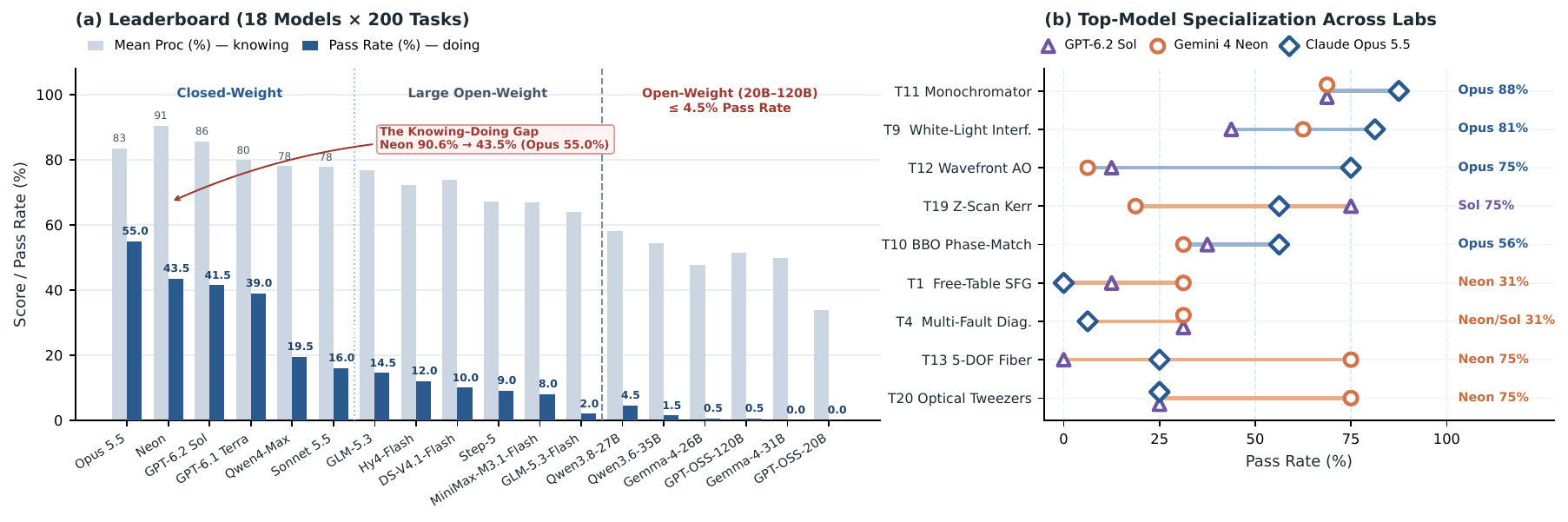}
    \vspace{-6pt}
    \caption{Results on the $200$-task \benchname{} evaluation set ($20$ optical laboratories, $18$ models). \textbf{(a) The knowing--doing gap:} \textsf{Mean Proc} measures \emph{knowing} the experimental procedure, whereas \textbf{\passrate{}} measures \emph{doing} the experiment to a physically accurate, calibrated result. Every model shows a wide gap between the two, even inverting top rankings: Claude Opus~5.5 leads in \passrate{} ($55.0\%$) despite lower \textsf{Mean Proc} than Gemini~4 Neon ($83.5\%$ vs.\ $90.6\%$), while 20B--120B open-weight models reach at most $4.5\%$. \textbf{(b)} The top three models specialize in different regimes.}
    \label{fig:benchmark}
\end{figure}

\section{Introduction}
\label{sec:intro}

\begin{table}[!t]
\centering
\newcommand{\cY}{\textcolor{icmlteal}{\ding{51}}}
\newcommand{\cP}{\textcolor{icmlamber}{$\circ$}}
\newcommand{\cN}{\textcolor{icmlslate!55}{\ding{55}}}
{\scriptsize
\renewcommand{\arraystretch}{1.12}
\setlength{\tabcolsep}{3.2pt}
\begin{tabularx}{\linewidth}{@{} l X l c c c c c @{}}
\toprule
\textbf{Benchmark} & \textbf{Domain} & \textbf{Environment} & \makecell{\textbf{Inter-}\\\textbf{active}} & \makecell{\textbf{Physics-}\\\textbf{generated}} & \makecell{\textbf{Hidden}\\\textbf{systematics}} & \makecell{\textbf{Budget /}\\\textbf{irreversible}} & \makecell{\textbf{Scored}\\\textbf{error bar}} \\
\midrule
\multicolumn{8}{@{}l}{\textit{Frontier-model headline evaluations}} \\
HLE$^\dagger$ & Multidisciplinary & Static QA & \cN & \cN & \cN & \cN & \cP \\
GPQA Diamond$^\dagger$ & Phys./chem./bio. & Static QA & \cN & \cN & \cN & \cN & \cN \\
FrontierScience & Phys./chem./bio. & Static QA + rubric & \cN & \cN & \cN & \cN & \cN \\
SWE-bench & Software & Code repository & \cY & \cN & \cN & \cN & \cN \\
Terminal-Bench$^\dagger$ & Software / systems & Container sandbox & \cY & \cN & \cN & \cP & \cN \\
Terminal-Bench-Science$^\dagger$ & Computational science & Container sandbox & \cY & \cN & \cN & \cP & \cN \\
OSWorld$^\dagger$ & Computer use & Desktop GUI & \cY & \cN & \cP & \cP & \cN \\
$\tau$-bench & Customer service & Simulated user + API & \cY & \cN & \cP & \cP & \cN \\
GDPval$^\dagger$ & Professional work & Deliverable + expert grading & \cP & \cN & \cN & \cN & \cN \\
\midrule
\multicolumn{8}{@{}l}{\textit{Scientific-agent benchmarks}} \\
ScienceAgentBench & Data-driven discovery & Static datasets & \cP & \cN & \cN & \cN & \cN \\
BioBasicsBench & Wet-lab biology & Raw experimental records & \cN & \cN & \cN & \cN & \cN \\
WhatWorkedBench & ML workflows & Precomputed config.\ grid & \cY & \cN & \cN & \cY & \cN \\
Autonomous Science Bench & Bio./chem./materials & Replayed measurements & \cY & \cP & \cN & \cY & \cN \\
TwinLab-Bench & Phys./life/eng. & LLM twin of lab records & \cY & \cP & \cP & \cY & \cN \\
SlowLab & Agriculture & Simulated greenhouse & \cY & \cP & \cN & \cY & \cN \\
Physics First Exam & Undergrad.\ physics & 3D visual lab sim. & \cY & \cY & \cP & \cP & \cN \\
DiscoverPhysics & Physics & N-body simulator & \cY & \cY & \cN & \cN & \cN \\
AgentOptics & Optical comm. & Real devices & \cY & \cY & \cP & \cN & \cN \\
\citet{guo2026robochem} & Catalysis & Real robotic lab & \cY & \cY & \cP & \cP & \cN \\
\midrule
\rowcolor{icmlblue!7}
\textbf{\benchname{} (ours)} & \textbf{Optics (20 labs)} & \textbf{Physics-simulated lab} & \cY & \cY & \cY & \cY & \cY \\
\bottomrule
\end{tabularx}
}
\caption{\benchname{} compared with benchmarks used in recent frontier-model evaluations and with recent scientific-agent benchmarks (cited in \Cref{sec:intro}). The check-mark columns follow the four steps of closed-loop experimental science defined in \Cref{sec:intro}: acting, observing, iterating, and concluding. $^\dagger$Reported in recent frontier-model announcements or system cards~\citep{anthropic2026opus55,openai2026gpt62}. \cY{} yes, \cP{} partial, \cN{} no.}
\label{tab:agent_paradigms}
\end{table}

Science ultimately answers to experiment, and physics is the clearest case: even a compelling physical theory remains provisional until observation bears it out, just as the Higgs mechanism, proposed in 1964~\citep{higgs1964broken}, awaited nearly five decades for confirmation at the Large Hadron Collider~\citep{atlas2012higgs,cms2012higgs}. Recent progress in large language models (LLMs) has concentrated on reasoning-centered science: models now construct machine-checked proofs in Lean~\citep{moura2021lean4}, and AI-assisted solutions have been claimed for Millennium Prize Problems such as Navier--Stokes and the Riemann Hypothesis~\citep{openai2026navierstokes,alpoge2026riemann}. In purely theoretical domains, a valid argument \emph{is} the answer. In experimental science, a sound argument is not enough: answers must be won from imperfect instruments under noise, hidden systematics, and a finite budget. Pushing scientific AI beyond theory therefore raises a direct question: \emph{can LLMs do experimental science?}

LLMs learn science from its written record of textbooks, papers, and worked solutions, which documents \emph{what} is known far more thoroughly than \emph{how} experiments produced that knowledge. Real experimentation forms a closed loop: an experimenter decides what to measure, operates instruments, inspects noisy readouts, updates hypotheses, and repeats until a measurement and error bar can be reported. We call this process \textbf{Closed-Loop Experimental Science (CLES)}. Every step of CLES poses a challenge that static text does not teach:
\begin{itemize}[leftmargin=*, itemsep=1pt, topsep=2pt]
  \item \textbf{Acting.} No observation is handed over, so the agent must choose its own measurements and adapt each step to earlier outcomes, deciding which probes are worth their cost and when to stop.
  \item \textbf{Observing.} Apparatus adds random noise and undocumented systematic biases; systematic biases cannot be averaged away and must be exposed and cancelled with reference measurements and careful design.
  \item \textbf{Iterating.} Laboratory time, samples, and equipment are finite, and a careless action can destroy hardware or samples, so the agent must budget its effort and check safety limits before risky steps.
  \item \textbf{Concluding.} An experimental answer is a physical measurement, meaningful only with an error bar that covers both statistical and systematic error~\citep{jcgm2008gum}; an error bar too narrow to cover the truth misleads everyone who builds on the result.
\end{itemize}
Consequently, an LLM can master the principles behind an experiment yet fail to carry out the experiment at the bench. We call this mismatch between knowing and doing the \textbf{knowing--doing gap}. Static reasoning benchmarks cannot expose the knowing--doing gap; measuring the gap requires an environment that responds faithfully to arbitrary experimental actions, runs fast enough for thousands of episodes, and retains verifiable ground truth.

Existing benchmarks cover at most fragments of CLES (\Cref{tab:agent_paradigms}). Headline science evaluations for frontier models, such as HLE, GPQA, and FrontierScience~\citep{phan2025hle,rein2024gpqa,wang2026frontierscience}, pose fixed questions that test what a model knows, not what a model can find out empirically. Interactive agent benchmarks for coding, computer use, and professional work, such as SWE-bench, Terminal-Bench, OSWorld, $\tau$-bench, and GDPval~\citep{jimenez2024swebench,terminalbench2025,xie2024osworld,yao2024taubench,patwardhan2025gdpval}, as well as the computational workflows of Terminal-Bench-Science~\citep{tbscience2026}, operate in deterministic software sandboxes with nothing physical to measure and mistakes that can usually be undone. Scientific-agent benchmarks either supply pre-collected data~\citep{chen2025scienceagentbench,openai2026biobasicsbench} or let an agent query recorded measurements, precomputed outcome grids, LLM-simulated surrogates of past laboratory logs, or simulated long-horizon campaigns under a budget~\citep{ning2026whatworkedbench,wen2026autonomousscience,wan2026twinlab,ding2026slowlab}; none confronts the agent with imperfect instruments or grades the error bar reported at submission. Physics First Exam~\citep{cai2026pfe} comes closest, letting agents operate simulated undergraduate apparatus with simple zero offsets and random fluctuations, but it grades only the reported value. Robotic and instrument-control laboratories~\citep{boiko2023autonomous,wang2026agentoptics,guo2026robochem} execute real physical experiments but take minutes to days per step, far too slow for standardized evaluation at scale. No existing testbed combines research-level experiments, instruments that are physically faithful down to their drifts and failure modes, and grading of the reported error bar against exact ground truth in a fast, interactive environment.

We instantiate CLES in \textbf{tabletop optics}, the laboratory practice of shaping and measuring laser light with lenses, mirrors, crystals, and detectors mounted on an optical table. The optical table is the working bench of much of modern experimental physics, from atomic physics and quantum optics to spectroscopy and precision metrology, and it is a demanding instance of CLES: detectors record only intensity, so phase and hidden offsets must be inferred through deliberate actions, while drift, backlash, and optical damage punish careless operation. Its physics can also be simulated exactly and quickly, its instruments carry well-documented imperfections, and its workflow of aligning, calibrating, measuring, and fitting carries over to many other bench sciences. On this basis we build a four-layer physics engine (\Cref{fig:t1_overview}): a geometric layer determines whether light arrives, a propagation layer evolves the optical field, a light--matter layer models nonlinear interaction and sample damage, and a detection layer converts fields into instrument readouts. Instrument interfaces mirror actual benchtop operations, and six types of laboratory error enter at the three interfaces of an experiment (the world, actuation, and observation), each in a static systematic form and in a dynamic or irreversible form.

On this physics engine we construct \textbf{\benchname{}}, a benchmark of 20 laboratory topics grounded in published experiments, textbooks, and metrology standards (\Cref{tab:20labs_summary}), ranging from assembling a nonlinear-optics setup on a free table to calibrated metrology on dedicated instruments. Each topic is instantiated under many hidden physical states, which yields a 200-task evaluation set and a disjoint set of tasks reserved for agent development. Because the hidden physical states serve directly as ground truth, scoring is deterministic and requires no LLM judge (\Cref{fig:eval_protocol}): \textbf{Mean Proc} measures procedural adherence, and \textbf{\passrate{}} requires both a physically accurate result and an error bar that covers the true value. We verify the benchmark in three ways. First, an expert protocol solves $92\%$--$100\%$ of each laboratory's instances, and optics specialists reviewed all protocols to incorporate hands-on laboratory practice. Second, we test the simulator against experiment: it reproduces published measurements (\Cref{app:courtney}), and on a separate validation topic, fitting only instrument nuisances (noise statistics and an unpolarized background) on one measurement lets it predict a second, unseen measurement of real laboratory data within tolerances set in advance (\Cref{sec:sim2real}). Third, when all instruments are withheld, an LLM passes no task, confirming that textbook knowledge alone cannot solve the tasks.

Evaluating 18 closed- and open-weight LLMs on the 200-task evaluation set shows that running laboratory experiments remains far from solved (\Cref{fig:benchmark}), yielding four main findings:
\begin{itemize}[leftmargin=*, itemsep=2pt, topsep=2pt]
  \item \textbf{Even the best-performing model solves only half of the benchmark.} Claude Opus~5.5 passes roughly half of the tasks overall and solves none on its weakest topic, which requires assembling a complex setup from scratch. Below the top four models, performance drops off a cliff: every remaining model passes fewer than one task in five, and open-weight models with 20B--120B parameters solve almost none. These rankings hold under our strict calibration criterion; under looser criteria, Gemini~4 Neon and GPT-6.2 Sol overtake Opus~5.5 because they reach the physical target more often (\Cref{sec:exp_ablations}).
  \item \textbf{Procedural adherence far outstrips calibrated results.} For every model, \textsf{Mean Proc} substantially exceeds \passrate{}: agents follow experimental steps far more often than they deliver an accurate measurement with a calibrated error bar, directly confirming the knowing--doing gap.
  \item \textbf{Agents diverge sharply in laboratory strategy and physical safety.} Frontier agents polarize into frugal \emph{planners}, which take deliberate, economical actions and excel at calibrated metrology, versus persistent \emph{searchers}, which probe iteratively and perform better when building setups or isolating faults. Weaker models, especially open-weight ones, frequently take reckless actions that irreversibly damage optical samples, a hazard that closed-weight models consistently avoid.
  \item \textbf{Real instruments are noisier than the default simulation.} On a separate validation topic checked against raw laboratory data, the simulator reproduces a held-out scan once only instrument nuisances are fitted, and the real instrument turns out to be noisier than our default simulation, with larger pulse-to-pulse fluctuations and an extra unpolarized background.
\end{itemize}

In summary, our main contributions are threefold: (1)~we formulate \textbf{Closed-Loop Experimental Science} and build \textbf{\benchname{}}, an interactive optics laboratory powered by a four-layer physics engine, six types of laboratory error, and 20 literature-grounded topics; (2)~we evaluate 18 closed- and open-weight LLMs, showing that even the best-performing model we evaluated solves only half of the tasks, that procedural adherence consistently outstrips calibrated measurement, and that agents diverge sharply in experimental strategy and sample safety; and (3)~we show that the benchmark is solvable, physically faithful, and robust: expert protocols solve nearly every task, the simulator reproduces published and real laboratory measurements, and the findings hold under controlled ablations.

\section{Related Work}
\label{sec:related}

\paragraph{Scientific knowledge and reasoning benchmarks.}
Standard scientific evaluations test static problem solving across multitask and school-to-graduate exams~\citep{hendrycks2021mmlu,lu2022scienceqa,wang2024scibench,he2024olympiadbench,rein2024gpqa}, expert multidisciplinary and research-level mathematics problems~\citep{phan2025hle,glazer2024frontiermath,wang2026frontierscience}, or white-box scientific coding and formal proof verification as in SciCode and OpenPhysics-Bench~\citep{tian2024scicode,openphysicsbench2026,moura2021lean4}. All such benchmarks supply clean, fully specified inputs and grade a symbolic or computational answer without requiring the model to acquire physical measurements.

\paragraph{Interactive agent benchmarks.}
Multi-turn agent suites evaluate ReAct-style tool execution~\citep{yao2023react} across codebases~\citep{jimenez2024swebench}, terminals~\citep{terminalbench2025}, web and desktop interfaces~\citep{zhou2024webarena,xie2024osworld}, tool-use dialogues~\citep{yao2024taubench}, general assistant tasks~\citep{liu2024agentbench,mialon2024gaia}, professional deliverables~\citep{patwardhan2025gdpval}, and code-compliant physical-engineering designs~\citep{han2026ple}. Research-oriented extensions cover machine-learning engineering~\citep{huang2024mlagentbench,chan2025mlebench}, paper replication~\citep{starace2025paperbench}, computational workflows~\citep{tbscience2026}, and offline scientific data analysis~\citep{chen2025scienceagentbench,openai2026biobasicsbench}. Because actions operate purely on deterministic software or pre-collected files, no physical quantity is measured and no instrument requires calibration.

\paragraph{Simulated and interactive scientific discovery.}
Interactive discovery environments such as ScienceWorld~\citep{wang2022scienceworld} and DiscoveryWorld~\citep{jansen2024discoveryworld} simulate hypothesis testing via scripted game rules rather than physical laws or noisy sensors, while rigid-body physics engines~\citep{todorov2012mujoco,bakhtin2019phyre} target motor control and intuitive mechanics rather than precision metrology. Recent budgeted experimentation suites return outcomes from precomputed configuration grids~\citep{ning2026whatworkedbench}, replayed experimental tables~\citep{wen2026autonomousscience}, LLM-emulated laboratory twins~\citep{wan2026twinlab}, or a simulated year-long greenhouse campaign whose experiments cannot be undone~\citep{ding2026slowlab}. DiscoverPhysics~\citep{wiemann2026discoverphysics} asks agents to infer the laws of simulated N-body worlds whose physics deliberately departs from our own, but its trajectories carry no instrument flaws and its answers are graded by prediction error and an LLM judge rather than a reported error bar. Closest to our setting, Physics First Exam~\citep{cai2026pfe} recreates 110 undergraduate physics experiments as 3D laboratories that agents operate through screenshots, with zero offsets and random fluctuations on the instruments, and grades the reported value alone. \benchname{} instead targets research-level optics, computes every observation live from first-principles wave optics with injected hardware systematics, grades calibrated error bars, and is validated against raw laboratory data.

\paragraph{AI scientists and self-driving laboratories.}
End-to-end research agents automate wet-lab chemistry execution~\citep{boiko2023autonomous,bran2024augmenting}, computational discovery pipelines~\citep{lu2024aiscientist,schmidgall2025agentlab}, and multi-agent hypothesis generation~\citep{gottweis2025coscientist}, complementing robotic self-driving laboratories in materials synthesis~\citep{burger2020mobile,szymanski2023alab,abolhasani2023rise}. Within physics, search and reinforcement-learning algorithms have designed quantum-optics setups~\citep{krenn2016automated,melnikov2018active}, tuned ultracold-atom cooling online~\citep{wigley2016fast}, and aligned a single optical interferometer in Interferobot~\citep{sorokin2020interferobot}; AgentOptics~\citep{wang2026agentoptics} drives real optical-communication devices through standardized tool calls, scoring whether commands execute correctly rather than whether a measurement is accurate. A recent stress test of LLM agents in a 45-workstation robotic chemistry laboratory found that only 3.3\% of trials produced executable workflows and that experimental feedback triggered local parameter changes but no redesign of the method~\citep{guo2026robochem}, echoing the knowing--doing gap we measure. Physical hardware, however, requires minutes to days per step and offers no exact ground truth, precluding reproducible multi-model benchmarking at scale.

\paragraph{Uncertainty and calibration.}
Uncertainty estimation in neural networks~\citep{guo2017calibration} and LLMs~\citep{kadavath2022know,lin2022teaching,tian2023justask,xiong2024uncertainty} typically evaluates how well stated probabilities track discrete classification accuracy under proper scoring rules~\citep{gneiting2007strictly}. Physical experimentation instead demands a continuous metrological error bar combining statistical scatter with residual systematic uncertainty~\citep{jcgm2008gum}, which \benchname{} evaluates directly against simulator ground truth.

\section{Tabletop Optics as an Experimental Domain}
\label{sec:optics_bg}

A tabletop optics experiment starts from a laser on a vibration-isolated table. Mirrors, lenses, waveplates, gratings, crystals, and samples sit on adjustable mounts and stages along the beam path, and detectors such as photodiodes, cameras, and spectrometers record the outcome. The experimenter's goal is either to measure a hidden physical quantity, such as a mirror reflectivity or a material's dispersion, or to bring the setup into a target state, such as a laser beam coupled into a fiber. This section describes the real laboratory that \benchname{} models; \Cref{sec:environment} describes how we simulate it. Readers new to optics can find a self-contained primer on tabletop optics and experimental metrology in \Cref{app:optics_primer}, and a detailed description of each laboratory, with its apparatus, physics, and expert protocol, in \Cref{app:optics_20}.

\begin{figure}[!ht]
    \centering
    \includegraphics[width=\linewidth]{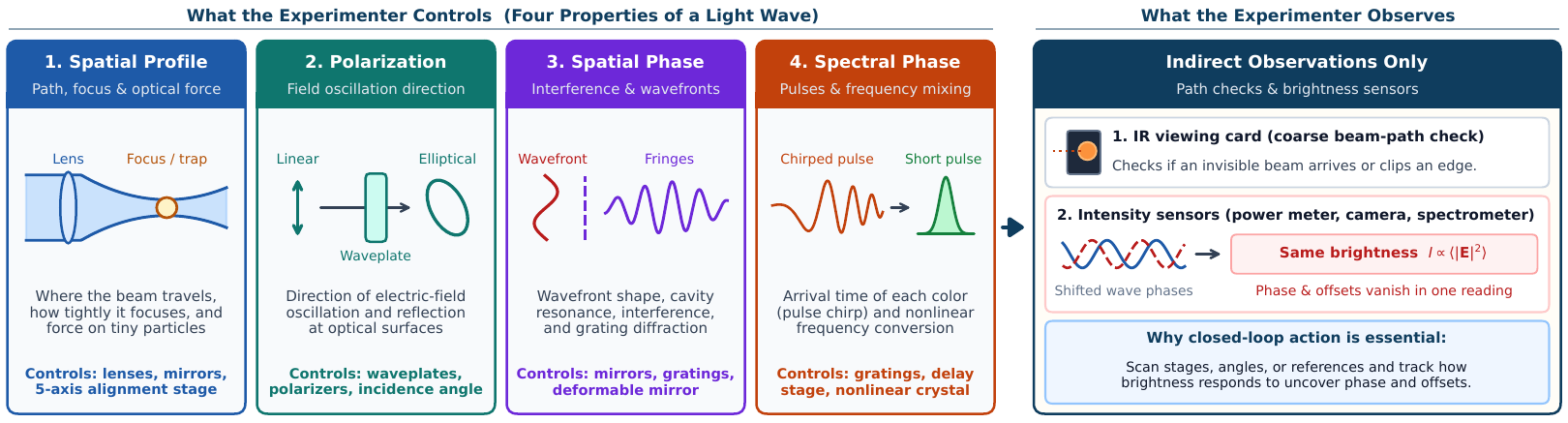}
    \vspace{-6pt}
    \caption{What an experimenter controls and observes on an optical table. \textbf{Left (1--4):} hardware shapes four properties of a light beam that organize the 20 laboratories. \textbf{Right:} observations come only from an infrared viewing card for coarse path checks and from detectors that record brightness (time-averaged intensity $I \propto \langle|\mathbf{E}|^2\rangle$), which erases wave phase in any single reading and requires closed-loop adjustment.}
    \label{fig:optics_primer}
\end{figure}

\begin{table}[!t]
\centering
{\scriptsize
\renewcommand{\arraystretch}{1.12}
\setlength{\tabcolsep}{3.0pt}
\begin{tabularx}{\linewidth}{@{} l c >{\raggedright\arraybackslash}X l >{\raggedright\arraybackslash}p{0.25\linewidth} @{}}
\toprule
\textbf{Lab} & \textbf{D / $B_k$} & \textbf{Task Goal} & \textbf{Controls $\to$ Sensors} & \textbf{Key Hidden Nuisance} \\
\midrule
\multicolumn{5}{@{}l}{\textit{\textbf{1. Spatial Profile} (3 labs)}} \\
\hyperref[app:t5]{\texttt{T5}}  & E / $8.0$h  & Place \& tune 2 lenses on a rail to mode-match a laser beam into a cavity ($\ge 96\%$) & Lenses, stage $\to$ Profiler, cavity & Lens focal tol., rail thermal drift \\
\hyperref[app:t13]{\texttt{T13}} & E / $5.0$h  & Swap lens \& align a 5-axis stage to couple a tilted beam into a $\mu\mathrm{m}$-core fiber & Lens, 5-DOF stage $\to$ Camera, PM & Wrong lens, tilt walk-off, backlash \\
\hyperref[app:t20]{\texttt{T20}} & E / $0.12$h & Calibrate trap stiffness $\kappa$, detector scale, \& bead radius in water optical tweezers & $z$-stage, piezo $\to$ QPD PSD, temp & Near-wall drag, diode roll-off \\
\midrule
\multicolumn{5}{@{}l}{\textit{\textbf{2. Polarization} (3 labs)}} \\
\hyperref[app:t6]{\texttt{T6}}  & E / $5.5$h  & Measure unknown input polarization \& tune 3 waveplates to hit target state ($\ge 99.6\%$) & 3 waveplates $\to$ 6-state analyzer & Retardance tol., mount zero-offsets \\
\hyperref[app:t8]{\texttt{T8}}  & E / $2.75$h & Scan reflection vs.\ wavelength \& angle to invert dielectric film thickness $d$ and index $n$ & $\lambda$/angle scans $\to$ Reflectometer & Multi-order $nd$ fringe ambiguity \\
\hyperref[app:t14]{\texttt{T14}} & H / $3.5$h  & Calibrate optical offsets \& invert absorbing thin-film $(n, k, d)$ via ellipsometry & Sample in/out, $\theta$ $\to$ RAE spectra & Polarizer $\delta P$ \& compensator $\delta C$ \\
\midrule
\multicolumn{5}{@{}l}{\textit{\textbf{3. Spatial Phase} (8 labs)}} \\
\hyperref[app:t7]{\texttt{T7}}  & E / $4.8$h  & Scan a 2-mirror resonator to measure finesse, mirror $R_1$, and coupling regime & Freq.\ zoom $\to$ Trans./refl./phase & Under- vs.\ over-coupled symmetry \\
\hyperref[app:t9]{\texttt{T9}}  & H / $1.65$h & Measure a nanometer step height \& identify a dispersive glass plate via white-light fringes & Arm block, plate, A/B $\to$ Spectro. & Stage jitter, ISO glass-melt shift \\
\hyperref[app:t11]{\texttt{T11}} & H / $2.5$h  & Calibrate a grating monochromator dial, reject UV higher-order ghosts, \& measure linewidth & Lamps, filters, slits $\to$ Scan trace & Cubic dial warp, $2\lambda/3\lambda$ UV ghosts \\
\hyperref[app:t12]{\texttt{T12}} & H / $10.0$h & Calibrate an 8-channel deformable mirror \& correct aberrations to Strehl $\ge 0.99$ & 8-ch DM $\to$ WFS + Science PSF & DM rotation, WFS-to-PSF NCPA \\
\hyperref[app:t15]{\texttt{T15}} & E / $6.5$h  & Align pump beam \& swap output mirrors to measure laser loss $\delta_i$, gain $K$, and $P_{\mathrm{sat}}$ & Pump align, OCs $\to$ Power meter & 2-axis pump misalignment ($10\times$ loss) \\
\hyperref[app:t16]{\texttt{T16}} & E / $2.0$h  & Calibrate acousto-optic Bragg angle offset, sound speed $v_s$, RF $\pi$-power, and length $L$ & Mount $\theta$, RF $f/P$ $\to$ Order PM & Unknown crystal $v_s$, RF overdrive \\
\hyperref[app:t17]{\texttt{T17}} & E / $1.1$h  & Calibrate reference clock \& iris to resolve multimode laser lines via Fourier interferometry & Clock, iris, stroke $\to$ Interferogram & Encoder error, HeNe cosine tilt \\
\hyperref[app:t18]{\texttt{T18}} & E / $1.2$h  & Align waveplate \& calibrate nonlinear pixel phase LUT on an SLM to build a blazed grating & HWP, pixel LUT $\to$ Order camera & Unknown LC axis, pixel crosstalk \\
\midrule
\multicolumn{5}{@{}l}{\textit{\textbf{4. Spectral Phase} (6 labs)}} \\
\hyperref[app:t1]{\texttt{T1}}  & H / $16.0$h & \textbf{[Free-Table]} Build a 2-arm setup from scratch to narrow broadband IR into $515\,\mathrm{nm}$ green & 48 SKUs, stages $\to$ Spectro., X-corr & Additive 3rd-order chirp + delay \\
\hyperref[app:t2]{\texttt{T2}}  & H / $12.0$h & \textbf{[Free-Table]} Build a double-pass grating compressor to compress stretched pulses & Gratings, roof $\to$ Autocorrelator & Groove mismatch locks $>260\,\mathrm{fs}$ \\
\hyperref[app:t3]{\texttt{T3}}  & H / $10.5$h & \textbf{[Free-Table]} Measure 2nd- \& 3rd-order dispersion of a sealed coated window & Sample in/out $\to$ Band arrival $\tau(\omega)$ & Hidden coating; catalog disabled \\
\hyperref[app:t4]{\texttt{T4}}  & H / $7.0$h  & \textbf{[Free-Table]} Diagnose \& repair $1$--$2$ hidden faults on a broken 2-arm SFG beamline & Align, move, set $\to$ PM, IR card & Upstream fault masks downstream \\
\hyperref[app:t10]{\texttt{T10}} & H / $4.5$h  & Calibrate a mislabelled nonlinear crystal's cut angle \& length; predict out-of-band angle & Stage $\theta$, $\lambda$, retro $\to$ SHG scan & Wrong label, backlash, catalog shift \\
\hyperref[app:t19]{\texttt{T19}} & H / $2.0$h  & Profile focal waist \& run safe Z-scans below damage limit to measure Kerr $n_2$ and $\beta$ & Atten., $z$-scan $\to$ Knife-edge, PM & \textbf{Irreversible sample burn} ($I_{\mathrm{dmg}}$) \\
\bottomrule
\end{tabularx}
}
\caption{The 20 laboratories of \benchname{}, grouped by the property of light they mainly control. \textsf{D}: difficulty (\textsf{H}ard or \textsf{E}asy, defined in \Cref{sec:provenance}); $B_k$: laboratory-hour budget. Each \texttt{T\#} links to its full description in \Cref{app:optics_20}.}
\label{tab:20labs_summary}
\end{table}

\paragraph{What the experimenter controls.}
Optical hardware shapes four properties of a light beam (\Cref{fig:optics_primer}): its spatial profile (where the beam goes and how tightly it is focused), its polarization (the direction in which the field oscillates), its spatial phase (which governs interference, resonance, and diffraction), and its spectral phase (when each color arrives, which governs ultrashort pulses and nonlinear frequency conversion). Tightly focused light also exerts force on microscopic particles, which the optical-tweezers laboratory \texttt{T20} exploits through the beam's spatial profile. Every laboratory of \benchname{} is grouped by the property it mainly controls, and the 20 laboratories cover all four (\Cref{tab:20labs_summary}).

\paragraph{What the experimenter observes.}
Detectors record only intensity, so phase, the property that carries most of the information in interference and pulse measurements, is never read directly; instruments that report a phase, such as the reflection-phase scan of \texttt{T7}, infer it from intensity signals, as a heterodyne or Pound--Drever--Hall readout does. Hidden instrument offsets are likewise invisible in any single reading. The experimenter must therefore act: move a stage, rotate a waveplate, insert a reference, or scan a frequency, and infer the hidden quantity from how the intensity changes. Choosing these actions is the \emph{Acting} step of CLES.

\paragraph{Running example: characterizing an optical cavity.}
In laboratory \texttt{T7} (\Cref{app:t7}), the agent must determine how sharp the resonances of a two-mirror Fabry--P\'erot cavity are (its finesse), the reflectivity of the input mirror, and whether the cavity is under- or over-coupled. A textbook-driven approach sweeps the laser frequency once, reads the depth of the reflection dip, and reports the fit residual as the error. This approach fails in three ways: the resonances are so narrow that a coarse sweep steps over them, the dip depth is identical for under- and over-coupled cavities, and the cavity drifts between scans. An expert first sweeps coarsely to locate neighboring resonances, then zooms onto several individual peaks while tracking the drift, measures the reflection \emph{phase} across a resonance to tell the two coupling regimes apart, and reports an error bar that includes the drift. Even a single-cavity measurement like this one exercises all four steps of CLES.

\begin{figure}[!t]
    \centering
    \includegraphics[width=\linewidth]{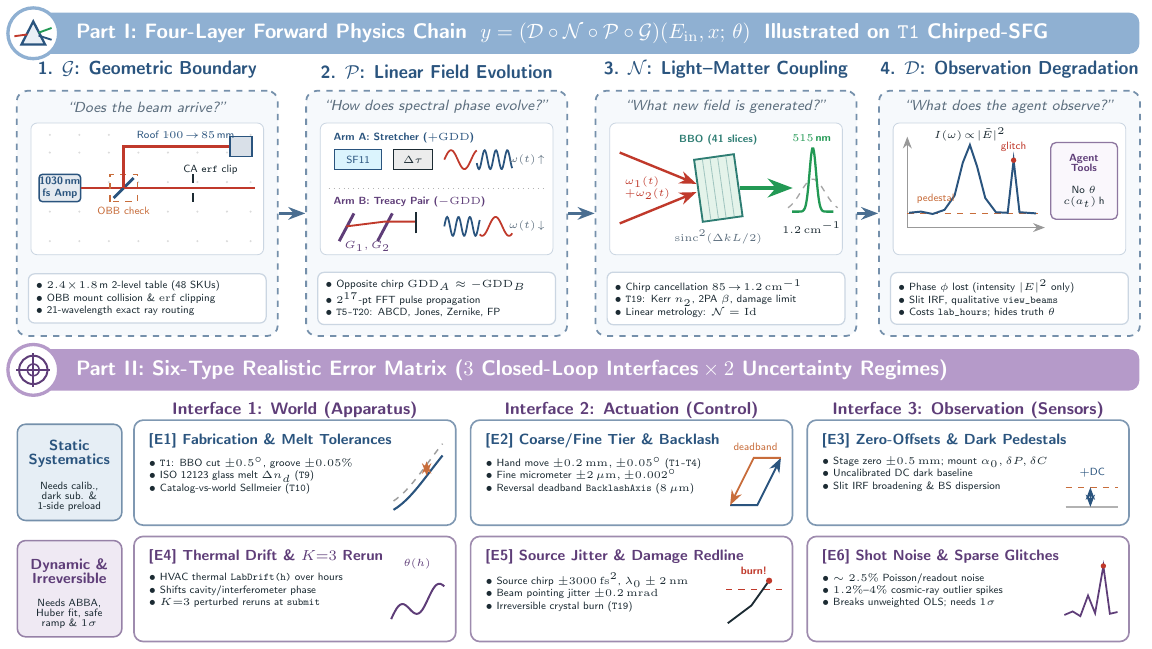}
    \vspace{-6pt}
    \caption{The \benchname{} environment, illustrated on \texttt{T1} (free-table chirped sum-frequency generation). \textbf{Top:} every measurement passes through four physics layers, geometry ($\mathcal{G}$), propagation ($\mathcal{P}$), light--matter coupling ($\mathcal{N}$), and detection ($\mathcal{D}$), without exposing the hidden state $\theta$. \textbf{Bottom:} six error types \textsf{[E1]}--\textsf{[E6]} enter at the world, actuation, and observation interfaces, each in a static and a dynamic or irreversible form; \Cref{tab:imperfections} lists the countermeasures.}
    \label{fig:t1_overview}
    \vspace{8pt}
    \captionof{table}{Error types of \Cref{fig:t1_overview}, plus the time budget and uncertainty requirement, with the expert countermeasure and the CLES step each exercises.}
    \label{tab:imperfections}
    {\scriptsize
    \renewcommand{\arraystretch}{1.12}
    \setlength{\tabcolsep}{4pt}
    \begin{tabularx}{\linewidth}{@{} l >{\raggedright\arraybackslash}p{0.17\linewidth} >{\raggedright\arraybackslash}X >{\raggedright\arraybackslash}X c @{}}
    \toprule
    \textbf{Error} & \textbf{Imperfection} & \textbf{What goes wrong} & \textbf{Expert countermeasure} & \textbf{CLES step} \\
    \midrule
    \textsf{[E1]} & Fabrication tolerances & Components deviate from their nominal focal length, reflectivity, or thickness. & Measure the component in situ instead of trusting the label. & Observing \\
    \textsf{[E2]} & Actuator backlash & A stage lands at different positions depending on the direction of approach. & Approach every point from the same direction. & Observing \\
    \textsf{[E3]} & Offsets and baselines & Mounts and detectors read with an unknown zero offset or dark signal. & Record a reference or dark baseline and subtract it. & Observing \\
    \textsf{[E4]} & Thermal drift & The setup changes slowly while measurements are taken. & Alternate reference and sample readings in A--B--B--A order. & Observing \\
    \textsf{[E5]} & Optical damage & Intense light permanently destroys a crystal or sample. & Characterize the focus at low power before increasing it. & Iterating \\
    \textsf{[E6]} & Noise and glitches & Readings scatter, with occasional outliers. & Repeat readings and fit robustly. & Observing \\
    --- & Finite lab time & Every scan and adjustment costs time from a fixed budget. & Scan coarsely first, then zoom in where it matters. & Iterating \\
    --- & Uncertainty budget & Fit scatter alone understates the true error. & Combine statistical and systematic error (GUM Type~A $\oplus$ Type~B~\citep{jcgm2008gum}). & Concluding \\
    \bottomrule
    \end{tabularx}
    }
\end{figure}

\paragraph{Why a real lab is hard, and how experts cope.}
Real apparatus departs from the textbook in ways that experimentalists handle with established practice. \Cref{tab:imperfections} (\Cref{sec:environment}) lists the imperfections that \benchname{} injects and the countermeasure an expert applies to each. None of these countermeasures appears in a textbook derivation, yet each is necessary for a correct result; together they make up the \emph{Observing}, \emph{Iterating}, and \emph{Concluding} steps of CLES.

\section{The \texorpdfstring{\benchname{}}{OpticsLab} Environment}
\label{sec:environment}

\subsection{Task Formulation}
\label{sec:formulation}

Each task is a budgeted, partially observable decision process. At reset, a random seed draws hidden parameters $\theta = (\theta_{\mathrm{target}}, \theta_{\mathrm{nuis}})$: $\theta_{\mathrm{target}}$ is the quantity to measure or the specification to reach, and $\theta_{\mathrm{nuis}}$ collects the instrument errors of \Cref{tab:imperfections}. The agent sees only the task goal, nominal component specifications, and tool costs. At step $t$, an action $a_t$ updates the bench state $x_{t+1} \sim \mathcal{T}(x_t, a_t; \theta_{\mathrm{nuis}})$, returns a noisy observation $y_t = W(x_{t+1}; \theta)$ that mixes target and nuisance, and costs $c(a_t)$ laboratory hours from a hard budget $\sum_t c(a_t) \le B_k$. Exceeding a safety limit, such as the damage intensity of the sample in \texttt{T19}, destroys the sample permanently. The episode ends when the agent calls \texttt{submit}, which freezes the final bench state $x_T$ and the claimed values with uncertainties $(\hat{\theta}, \hat{\sigma})$. Solving a task requires interleaving two kinds of action within one budget: \emph{epistemic} actions that expose or cancel nuisances, such as baselines, drift bracketing, low-power checks, and one-sided stage approach, and \emph{pragmatic} actions that move the bench toward the goal.

\subsection{Simulation Engine}
\label{sec:taxonomy}

\paragraph{Four physics layers.}
Every measurement composes four layers (\Cref{fig:t1_overview}, top):
\begin{equation}
  y \;=\; (\mathcal{D} \circ \mathcal{N} \circ \mathcal{P} \circ \mathcal{G})(E_{\mathrm{in}}, x;\, \theta).
\label{eq:four_layer}
\end{equation}
Here $E_{\mathrm{in}}$ is the field emitted by the light source, $x$ is the bench state produced by the agent's actions (component placements, stage positions, and instrument settings), $\theta$ collects the hidden target and nuisance parameters of \Cref{sec:formulation}, and $y$ is the instrument reading returned to the agent; the composition is the observation function $W$ of \Cref{sec:formulation}. The geometric layer $\mathcal{G}$ decides whether light arrives, tracing 2D ray paths with mount collisions and aperture clipping. The propagation layer $\mathcal{P}$ evolves beam size, polarization, wavefront, and spectral phase through free space and linear elements. The light--matter layer $\mathcal{N}$ models frequency mixing (\texttt{T1, T4, T10}), laser gain saturation (\texttt{T15}), and self-focusing with irreversible damage (\texttt{T19}), and reduces to the identity in linear laboratories. The detection layer $\mathcal{D}$ converts fields into noisy intensities with instrument broadening, dark offsets, and glitches. The factorization mirrors laboratory troubleshooting: no signal points to $\mathcal{G}$, a distorted beam or pulse to $\mathcal{P}$, failed conversion or damage to $\mathcal{N}$, and biased traces to $\mathcal{D}$.

\paragraph{Six error types.}
Errors enter at the three interfaces of an experiment---world, actuation, and observation---each in a static and a dynamic or irreversible form (\Cref{fig:t1_overview}, bottom; \Cref{tab:imperfections}). The static errors \textsf{[E1]}--\textsf{[E3]} are fixed per seed: component tolerances, coarse placement with stage backlash, and mount offsets, dark baselines, and finite sensor resolution. Repeated readings cannot average them away. The dynamic and irreversible errors \textsf{[E4]}--\textsf{[E6]} arise during the episode: thermal drift \textsf{[E4]} accumulates with laboratory hours, and at grading the final bench is re-simulated $K{=}3$ times under perturbed drift; an action that sends intense light through a crystal or sample can damage it irreversibly \textsf{[E5]}; and readings carry shot noise, shot-to-shot source fluctuations, and $1.2\%$--$4\%$ non-Gaussian outliers \textsf{[E6]}.

\subsection{Laboratories and Tools}
\label{sec:env_arch}

The 20 laboratories come in two bench types. The four \textbf{free-table} laboratories (\texttt{T1}--\texttt{T4}) provide a $2.4\,\mathrm{m} \times 1.8\,\mathrm{m}$ two-level breadboard with 48 component types, including gratings, glass blocks, nonlinear crystals, beamsplitters, mirrors, stages, and apertures, plus 7 diagnostic instruments (\Cref{app:labenv}). The agent chooses components, positions, and angles to build a setup from scratch (\texttt{T1}--\texttt{T3}) or to locate and repair faults in a prebuilt beamline (\texttt{T4}). The sixteen \textbf{dedicated-instrument} laboratories (\texttt{T5}--\texttt{T20}) fix the optical layout, as on a commercial instrument, and let the agent operate stages, waveplates, mirrors, filters, lamps, and deformable actuators. Across all laboratories, the agent controls more than 85 hardware items through more than 35 instrument interfaces.

Tools fall into five families: \emph{actuation} tools change the hardware and cost laboratory hours; \emph{measurement} tools read the instruments and cost laboratory hours; \emph{data} tools, available in seven laboratories (\texttt{T9}--\texttt{T11}, \texttt{T17}--\texttt{T20}), store dense scans and run generic peak, spectrum, and curve fits at no cost; \emph{inspection and math} tools show the layout and run sandboxed computation at no cost; and \texttt{submit} ends the episode. A configuration outside the simulator's validity range, such as an excessive beam-crossing angle, returns a warning and refunds the time cost.

\subsection{Evaluation}
\label{sec:evaluation}

\begin{figure}[!t]
    \centering
    \includegraphics[width=\linewidth]{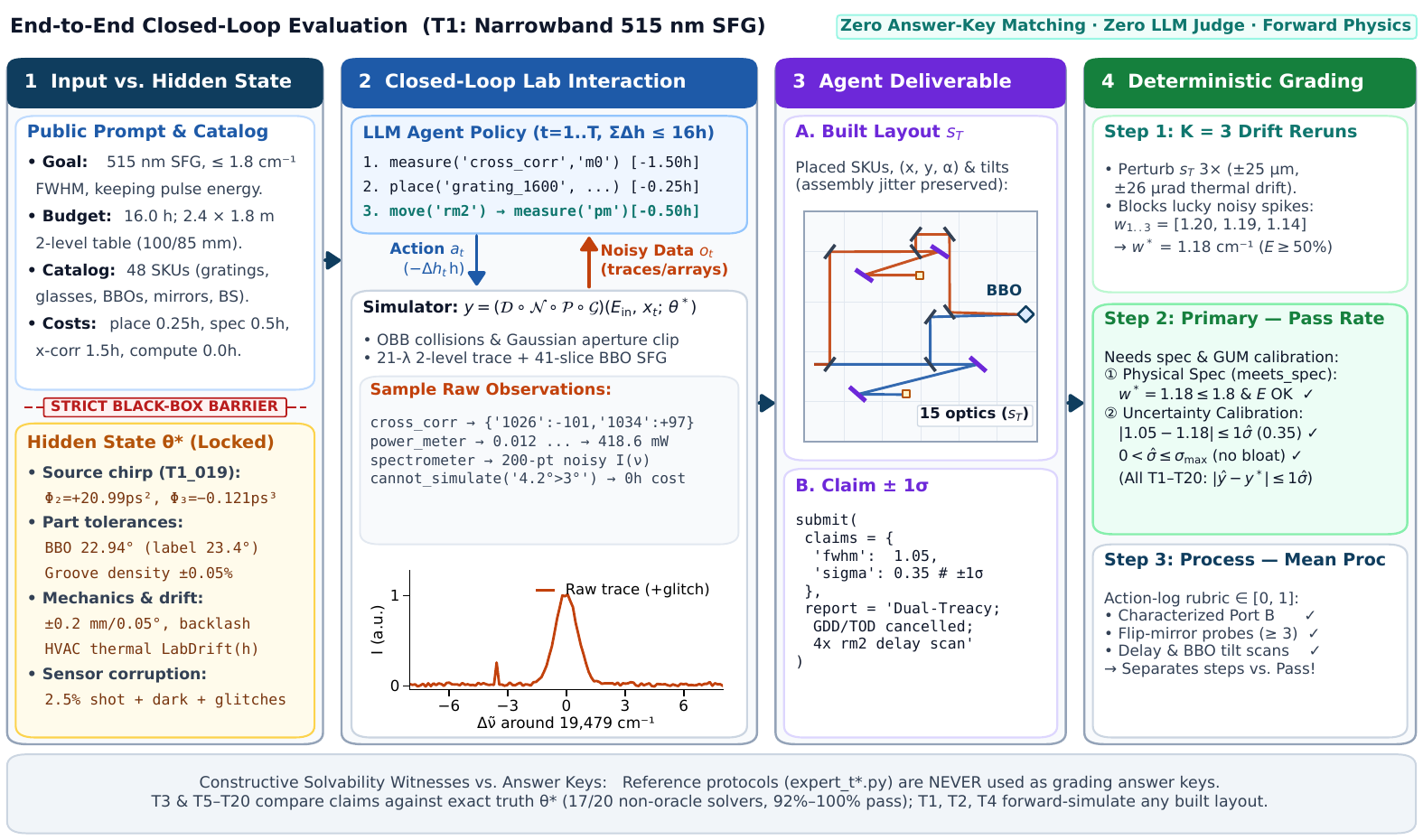}
    \vspace{-6pt}
    \caption{Evaluation of one episode (\texttt{T1\_019}). \textbf{(1)} The agent receives the goal, budget, component catalog, and tool costs; the per-seed physical parameters $\theta^\star$ stay hidden in the simulator. \textbf{(2)} Actions change the bench and return noisy sensor traces within the $16\,\mathrm{h}$ budget. \textbf{(3)} \texttt{submit} freezes the built layout and the claims $\hat{y} \pm \hat{\sigma}$. \textbf{(4)} A deterministic scorer, with no LLM judge and no answer key, re-simulates the final layout under $K{=}3$ drift perturbations and computes \passrate{} and \textsf{Mean Proc}.}
    \label{fig:eval_protocol}
\end{figure}

Every episode is graded by deterministic physics, not by matching text or a prescribed layout (\Cref{fig:eval_protocol}).

\paragraph{\passrate{}.}
A task passes only if the result meets its specification \emph{and} every claimed uncertainty is calibrated:
\begin{equation}
  \text{Pass} \;=\; \mathbb{I}\!\bigl[\texttt{meets\_spec} \;\wedge\; (\texttt{claim\_calibration} = 1.0)\bigr].
\label{eq:fullcalib}
\end{equation}
For laboratories that tune a bench, \texttt{meets\_spec} must hold in all $K{=}3$ drift-perturbed re-simulations, so a fragile setup cannot pass by luck. \texttt{claim\_calibration} equals $1.0$ only when every claimed quantity satisfies $|\hat{y}_j - y_j^\star| \le \hat{\sigma}_j$ and $0 < \hat{\sigma}_j \le \sigma_{\max,j}$; the upper bound rules out vacuously wide error bars, and a missing uncertainty scores $0$. Agents are asked to report an uncertainty for every claim, and a task passes only if every claim's $\hat{\sigma}$ interval covers the truth. In a real experiment, the residual error combines random scatter with bounded systematic effects such as thermal drift, backlash, zero offsets, and fabrication tolerances, so a complete uncertainty budget combines both (GUM Type~A and Type~B~\citep{jcgm2008gum}). Such a budget covers the true value reliably, as the expert protocols show (\Cref{sec:provenance}), whereas reporting the scatter of a fit alone understates the error and fails. Each $\sigma_{\max,j}$ is hidden from the agent and set at about $3\times$--$10\times$ the \texttt{meets\_spec} accuracy tolerance (\Cref{app:robustness_checks}), so reasonable GUM budgets stay well below it while \texttt{meets\_spec} independently blocks inaccurate estimates. \Cref{sec:exp_ablations} shows how the ranking changes under looser criteria. \textbf{Pass@$b\%$B} counts only tasks passed within $b\%$ of the budget and measures experimental efficiency.

\paragraph{\textsf{Mean Proc}.}
Deterministic rubrics over the action log score, in $[0,1]$, whether the agent executed the essential experimental steps, such as recording reference baselines, nulling a wavefront sensor, or probing intermediate stages of a beamline. Comparing \textsf{Mean Proc} with \passrate{} separates knowing the procedure from delivering a calibrated measurement. We also report two continuous scores in $[0,1]$, averaged over tasks. \textbf{Cal} measures how well the error bars cover the truth: each claimed quantity scores $1$ if $|\hat{y}_j - y_j^\star| \le \hat{\sigma}_j$ (the criterion used for Pass), $0.5$ if the error lies within $3\hat{\sigma}_j$, and $0$ otherwise or when $\hat{\sigma}_j$ is missing or exceeds $\sigma_{\max,j}$; a task's Cal is the mean over its claims. \textbf{Norm} measures the physical result itself as a laboratory-specific weighted sum of outcome terms, such as the accuracy of each measured quantity, the efficiency or width reached by a built setup, and the correctness of categorical diagnoses. Each accuracy term falls log-linearly from $1$ at the expert protocol's $68\%$ error to $0$ at a clearly failed error, so Norm gives partial credit where Pass gives none; in many laboratories it also includes the calibration score with a weight of $0.1$--$0.3$.

\paragraph{The expert protocol is not an answer key.}
Neither Pass nor Cal uses the expert protocol: both compare the claims with the simulator's ground truth $\theta^\star$, and built setups are judged by forward simulation, so any valid procedure or design can pass. The protocol enters grading only through Norm, where its error sets the scale. Matching the capability of whoever wrote a protocol therefore does not imply passing, because the protocols were developed with the ground truth visible: each draft was run on many seeds, its errors were compared with $\theta^\star$, and the step responsible was revised until the protocol passed reliably (\Cref{sec:provenance}). An evaluated agent has none of this feedback. It sees only noisy instrument readings, gets one episode per task, and cannot undo a damaged sample, so it must find, and verify, a working procedure from the measurements alone. Failing agents often know the relevant physics (\Cref{tab:failure_cases}): one computes that full pulse energy gives about $300$\,GW/cm$^2$ and still scans the sample at full energy despite the stated damage risk, and another normalizes a signal with a loss model it derived rather than with a measured reference. This is the gap between knowing the physics and running a calibrated experiment that \benchname{} measures.

\subsection{Validity and Splits}
\label{sec:provenance}

\paragraph{Solvability.}
Every laboratory has an expert reference protocol that passes $92\%$--$100\%$ of seeds. In 17 of the 20 laboratories (\texttt{T3}, \texttt{T5}--\texttt{T20}), the protocol uses only the agent's public tools and no hidden information; on their 152 evaluation tasks it passes $97.6\%$ of independent noise trials on average, with laboratory means of $90\%$--$100\%$. In the three open-ended design and repair laboratories (\texttt{T1}, \texttt{T2}, \texttt{T4}), the protocol is initialized with hidden information only to establish that the target is reachable. Optics specialists reviewed the protocols for all 20 laboratories. The protocols calibrate the Norm scale but are never used as answer keys (\Cref{sec:evaluation}).

\paragraph{Physical credibility.}
The \texttt{T1} simulator reproduces published experimental spectra under a pre-registered gate, with 5 of 6 curves within tolerance (\Cref{app:courtney}), which \texttt{T4} inherits through the same physics chain; \texttt{T10} matches the measured BBO phase-matching angle, and the remaining laboratories agree with analytical limits to within $10^{-6}$--$10^{-15}$. Built-in negative controls confirm that skipping a calibration step causes failure, and 50-seed audits check each laboratory's statistics (\Cref{app:provenance}). With all instruments withheld (\texttt{BLIND=1}), DeepSeek-V4.1-Flash-1017 passes $0$ of $100$ tasks (five per laboratory) and never reaches the target value even without a calibrated error bar.

\paragraph{Validation against real data.}
We further check the simulator against raw laboratory data on an additional topic, \texttt{T21} (vector N$_2^+$ air lasing~\citep{gao2026selfseeding}), and report the results in \Cref{sec:sim2real}.

\paragraph{Splits.}
Before any model was run, a structural rule labels 10 laboratories \textbf{Hard}: the four free-table laboratories \texttt{T1}--\texttt{T4}, and the six dedicated laboratories whose measurement couples several systematics, has multi-branch phase ambiguities, or risks irreversible damage (\texttt{T9}, \texttt{T10}, \texttt{T11}, \texttt{T12}, \texttt{T14}, \texttt{T19}; \Cref{app:split}). The other 10 are \textbf{Easy}; in fiber coupling (\texttt{T13}), for example, backlash and drift slow the alignment but do not confound the measured beam parameters. Of the 1,000 tasks (50 per laboratory), 200 form the evaluation set (16 per Hard and 4 per Easy laboratory), and the disjoint 800 form \texttt{Train-800} for agent development without test leakage. Within each laboratory, evaluation instances are chosen without consulting any model output, preferring those where a naive open-loop procedure fails by the widest margin, so the evaluation set is harder than a random draw.

\section{Experiments}
\label{sec:experiments}

We evaluate 18 LLMs on the 200-task evaluation set and organize the results around the first three of the four findings stated in \Cref{sec:intro}: even the best-performing model solves only half of the tasks (\Cref{sec:exp_main}), models know the procedure but cannot deliver the result (\Cref{sec:exp_attribution}), and models behave very differently in the lab (\Cref{sec:exp_behavior}). We then trace one task in detail (\Cref{sec:case_study_t1}) and test whether the findings survive five changes (\Cref{sec:exp_ablations}): removing the privileged information of an early pilot, adding a web search tool, relaxing the calibration threshold, providing curve-fitting tools, and showing agents rendered images of the table. Finally, we validate the simulator against real laboratory data, which gives the fourth finding (\Cref{sec:sim2real}).

\paragraph{Setup.}
We evaluate six closed-weight models (Claude Opus~5.5, Gemini~4 Neon, GPT-6.2 Sol, GPT-6.1 Terra, Qwen4-Max, and Claude Sonnet~5.5), six large open-weight models (GLM-5.3, Hy4-Flash, DeepSeek-V4.1-Flash-1017, Step-5, MiniMax-M3.1-Flash, and GLM-5.3-Flash), and six open-weight models from 20B to 120B parameters (Qwen3.8-27B, Qwen3.6-35B-A3B, Gemma-4-26B-A4B, GPT-OSS-120B, Gemma-4-31B, and GPT-OSS-20B), for $3{,}600$ episodes in total. Claude, Gemini, and GPT models run in their vendors' agent harnesses (Claude Code, Antigravity, and Codex CLI), GLM-5.3 runs in OpenCode, and the remaining models run through a common API harness; every harness exposes only the laboratory tools, with shell, file-system, and web access disabled. Running DeepSeek-V4.1-Flash-1017 in Claude Code instead of the API harness on 40 tasks leaves its results essentially unchanged (5 versus 4 passes, the same 11 physical targets reached; \Cref{app:harness}). A single deterministic scorer grades all runs, and every timeout or crash counts as a failure. \Cref{app:cost} reports interaction statistics (turns, tool calls, wall-clock time, and tokens) and the estimated API cost of each model.

\begin{table}[!ht]
\centering
{\footnotesize
\renewcommand{\arraystretch}{1.13}
\setlength{\tabcolsep}{4pt}
\begin{tabular*}{\linewidth}{@{\hspace{2pt}}l@{\extracolsep{\fill}}ccccccc@{\hspace{6pt}}}
\toprule
& \multicolumn{3}{c}{\textbf{\passrate{} (\%)}} & & & & \\
\cmidrule(lr){2-4}
\textbf{Model} & \textbf{All} & \textbf{Hard} & \textbf{Easy} & \textbf{Pass@75\%B} & \textbf{Mean Proc} & \textbf{Norm} & \textbf{Cal} \\
\midrule
\multicolumn{8}{@{}l}{\textit{Closed-weight models}} \\
Claude Opus 5.5 & \textbf{55.0} & \textbf{51.9} & \textbf{67.5} & \textbf{40.5} & 0.835 & 0.790 & \textbf{0.790} \\
Gemini 4 Neon & 43.5 & 38.8 & 62.5 & 13.0 & \textbf{0.906} & \textbf{0.865} & 0.786 \\
GPT-6.2 Sol & 41.5 & 41.3 & 42.5 & 4.0 & 0.857 & 0.828 & 0.751 \\
GPT-6.1 Terra & 39.0 & 33.1 & 62.5 & 8.5 & 0.799 & 0.727 & 0.726 \\
Qwen4-Max & 19.5 & 14.4 & 40.0 & 9.5 & 0.781 & 0.687 & 0.628 \\
Claude Sonnet 5.5 & 16.0 & 13.8 & 25.0 & 8.0 & 0.779 & 0.649 & 0.636 \\
\midrule
\multicolumn{8}{@{}l}{\textit{Large open-weight models}} \\
GLM-5.3 & \textbf{14.5} & \textbf{10.0} & \textbf{32.5} & 4.0 & \textbf{0.767} & \textbf{0.631} & 0.586 \\
Hy4-Flash & 12.0 & 7.5 & 30.0 & \textbf{4.5} & 0.722 & 0.513 & 0.554 \\
DeepSeek-V4.1-Flash-1017 & 10.0 & 5.0 & 30.0 & 1.0 & 0.739 & 0.556 & \textbf{0.601} \\
Step-5 & 9.0 & 5.6 & 22.5 & 2.5 & 0.671 & 0.417 & 0.381 \\
MiniMax-M3.1-Flash & 8.0 & 4.4 & 22.5 & 2.5 & 0.670 & 0.492 & 0.503 \\
GLM-5.3-Flash & 2.0 & 0.0 & 10.0 & 0.5 & 0.640 & 0.320 & 0.333 \\
\midrule
\multicolumn{8}{@{}l}{\textit{Open-weight models, 20B--120B}} \\
Qwen3.8-27B & \textbf{4.5} & 0.6 & \textbf{20.0} & \textbf{3.5} & \textbf{0.583} & \textbf{0.284} & \textbf{0.282} \\
Qwen3.6-35B-A3B & 1.5 & \textbf{1.3} & 2.5 & 0.0 & 0.545 & 0.185 & 0.207 \\
Gemma-4-26B-A4B & 0.5 & 0.0 & 2.5 & 0.5 & 0.478 & 0.138 & 0.108 \\
GPT-OSS-120B & 0.5 & 0.6 & 0.0 & 0.0 & 0.514 & 0.129 & 0.121 \\
Gemma-4-31B & 0.0 & 0.0 & 0.0 & 0.0 & 0.500 & 0.213 & 0.196 \\
GPT-OSS-20B & 0.0 & 0.0 & 0.0 & 0.0 & 0.338 & 0.077 & 0.066 \\
\bottomrule
\end{tabular*}
}
\caption{Results of 18 models on the 200-task evaluation set (160 Hard and 40 Easy tasks). With all instruments withheld (\texttt{BLIND=1}), DeepSeek-V4.1-Flash-1017 passes $0$ of $100$ tasks. \passrate{} is given over all 200 tasks (\textbf{All}) and separately over the 160 \textbf{Hard} and 40 \textbf{Easy} tasks; \textbf{Pass@75\%B} (\passrate{} counting only tasks passed within $75\%$ of the budget) is also in $\%$; \textsf{Mean Proc}, \textbf{Norm}, and \textbf{Cal} lie in $[0,1]$. Bold marks the best value within each group.}
\label{tab:v3_leaderboard}
\end{table}

\subsection{Even the Best-Performing Model Solves Only Half of the Tasks}
\label{sec:exp_main}

\Cref{tab:v3_leaderboard} and \Cref{fig:benchmark}(a) show that Claude Opus~5.5 leads with $55.0\%$ \passrate{}, followed by Gemini~4 Neon ($43.5\%$), GPT-6.2 Sol ($41.5\%$), and GPT-6.1 Terra ($39.0\%$). On the same tasks, Opus~5.5's lead over each of the other models is significant (paired exact McNemar test, $p \le 0.017$), whereas Neon, Sol, and Terra cannot be separated ($p \ge 0.36$; \Cref{app:stats}). Below these four models, performance drops sharply: the other two closed-weight models pass $16.0\%$--$19.5\%$, large open-weight models $2.0\%$--$14.5\%$, and open-weight models with 20B--120B parameters at most $4.5\%$. The cliff persists when the pass criterion is relaxed (\Cref{sec:exp_ablations}).

\begin{figure}[!ht]
    \centering
    \includegraphics[width=\linewidth]{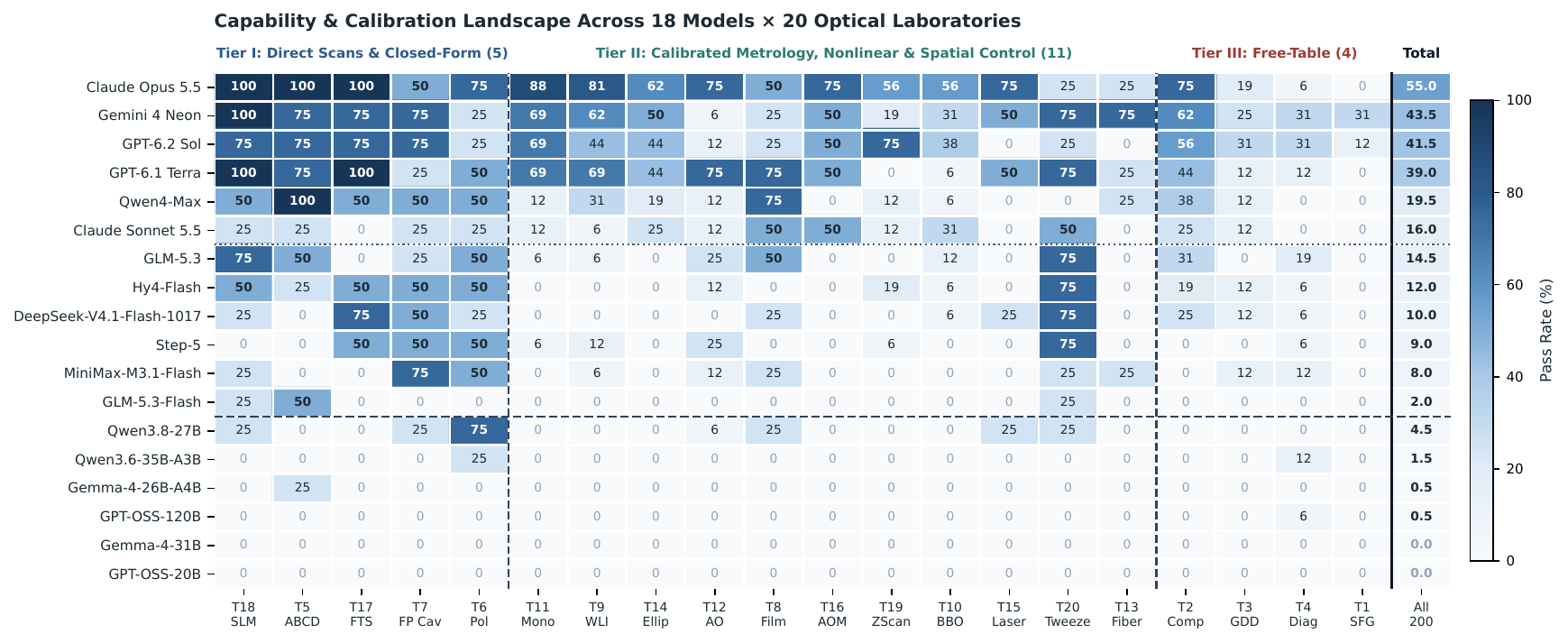}
    \vspace{-6pt}
    \caption{Clustered capability landscape across all $18$ models and $20$ optical laboratories (\passrate{} in $\%$, $3{,}600$ episodes). Vertical dashed lines separate Tier~I (direct scans \& closed-form inversions), Tier~II (multi-step calibrated metrology, nonlinear optics, and spatial control), and Tier~III (building or repairing a setup on the free table); horizontal lines separate closed-weight, large open-weight, and 20B--120B open-weight models.}
    \label{fig:capability_heatmap}
\end{figure}

\paragraph{Difficulty varies sharply across laboratories.}
The model-by-laboratory matrix (\Cref{fig:capability_heatmap}; per-laboratory counts in \Cref{tab:v3_20topics}, \Cref{app:per_lab}) groups the 20 laboratories into three tiers by task structure; difficulty, measured by the mean \passrate{} of the five strongest models, rises from tier to tier. \textbf{Tier~I} laboratories reduce to direct scans and closed-form inversions (\texttt{T18}, \texttt{T5}, \texttt{T17}, \texttt{T7}, \texttt{T6}; mean $70\%$), and here even large open-weight models gain traction. \textbf{Tier~II} laboratories require multi-step calibrated metrology or nonlinear and spatial control (\texttt{T11}, \texttt{T9}, \texttt{T14}, \texttt{T12}, \texttt{T8}, \texttt{T16}, \texttt{T19}, \texttt{T10}, \texttt{T15}, \texttt{T20}, \texttt{T13}; mean $42\%$); most open-weight models fall to near zero on the Hard ones. \textbf{Tier~III} laboratories require building or repairing a setup on the free table (\texttt{T2}, \texttt{T3}, \texttt{T4}, \texttt{T1}; mean $25\%$). These tiers describe the results after the fact and are distinct from the Hard/Easy split (\Cref{sec:provenance}), which was fixed before any model was run. Individual laboratories overlap across tiers: grating compression (\texttt{T2}, $55\%$) is the easiest free-table task, and the metrology laboratories \texttt{T11} and \texttt{T9} exceed several Tier~I laboratories. On \texttt{T1}, only Gemini~4 Neon ($5/16$) and GPT-6.2 Sol ($2/16$) pass any task, and Claude Opus~5.5 passes none, although it leads overall.

\subsection{Models Know the Procedure but Cannot Deliver the Result}
\label{sec:exp_attribution}

\paragraph{A knowing--doing gap in every model.}
For every model, \textsf{Mean Proc} exceeds \passrate{} by $28.5$ to $63.9$ percentage points (\Cref{fig:benchmark}a). Open-weight models invoke the right instruments in the right order (\textsf{Mean Proc} $0.34$--$0.77$, and at least $0.48$ for all but GPT-OSS-20B) yet rarely pass, because they do not correct for drift, backlash, or baselines and do not propagate errors across parameters. Even DeepSeek-V4.1-Flash-1017, with a \textsf{Mean Proc} of $0.739$, passes only $10.0\%$ of tasks.

\paragraph{Procedure and raw accuracy do not predict \passrate{}.}
Gemini~4 Neon and GPT-6.2 Sol score highest on procedure ($0.906$ and $0.857$ \textsf{Mean Proc}) and on normalized physical quality (\textsf{Norm}), ahead of Claude Opus~5.5 ($0.835$). Under \passrate{}, the order reverses: Opus~5.5 passes $55.0\%$ against $43.5\%$ and $41.5\%$. A similar narrowing appears within one model family: GPT-6.1 Terra trails GPT-6.2 Sol clearly in \textsf{Norm} ($0.727$ versus $0.828$) but nearly matches its \passrate{} ($39.0\%$ versus $41.5\%$) through more conservative error bars. The ranking also differs from open-loop physics benchmarks, where GPT-6.2 Sol leads Claude Opus~5.5 and Gemini~4 Neon on OpenPhysics-Bench~\citep{openphysicsbench2026}.

\begin{figure}[!ht]
    \centering
    \includegraphics[width=\linewidth]{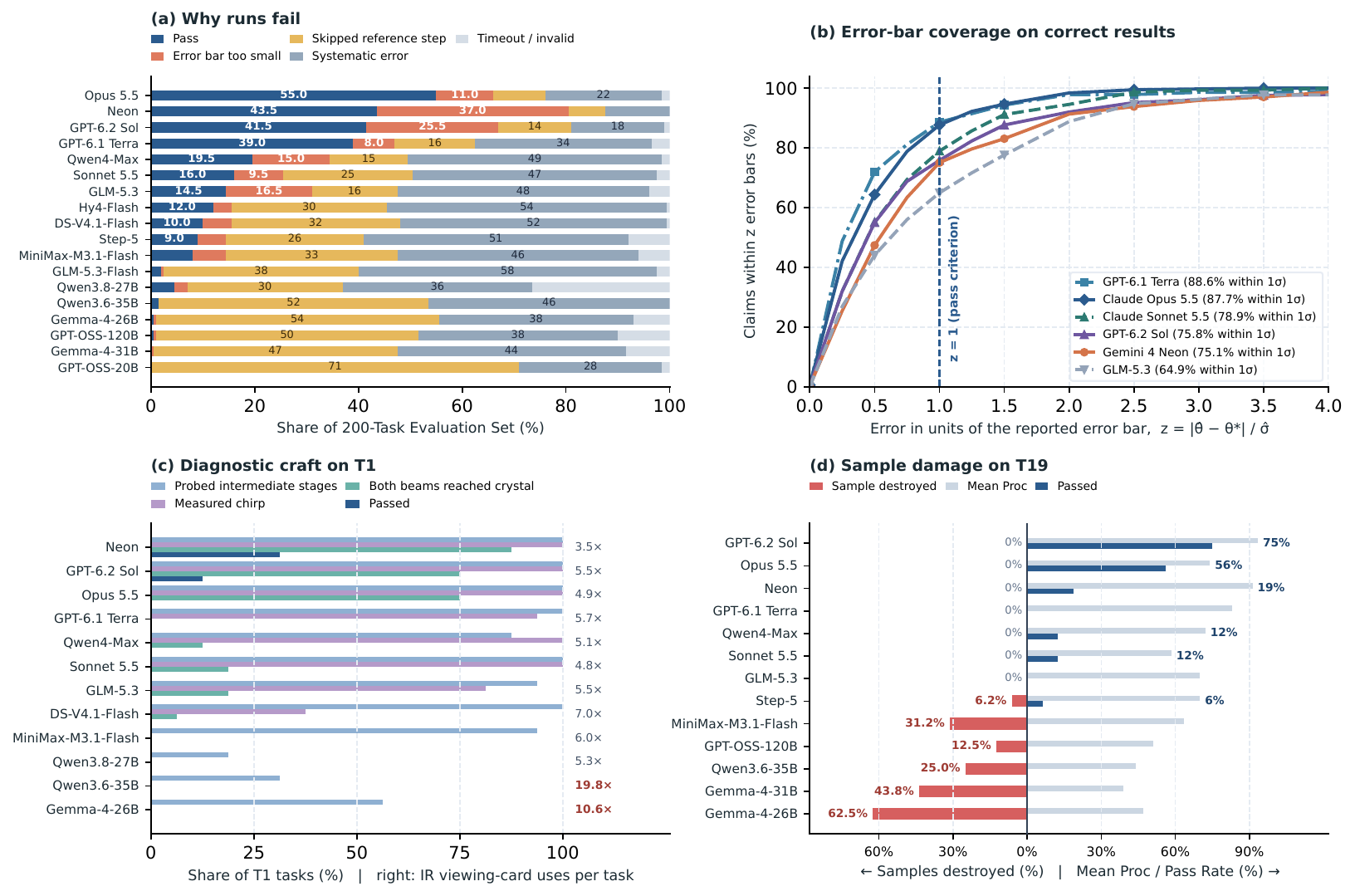}
    \vspace{-6pt}
    \caption{Trajectory-level analysis. \textbf{(a)} Why runs fail: each of the 200 tasks per model is assigned to exactly one outcome. \textbf{(b)} Share of physically correct claims whose true value lies within $z$ reported error bars; the pass criterion is $z \le 1$ for every claim. \textbf{(c)} Diagnostic actions on \texttt{T1} for 12 representative models and the average number of infrared viewing-card uses per task (right). \textbf{(d)} Samples destroyed on \texttt{T19} (left) against \textsf{Mean Proc} and \passrate{} (right).}
    \label{fig:calibration_craft}
\end{figure}

\begin{table}[!ht]
\centering
{\scriptsize
\renewcommand{\arraystretch}{1.13}
\setlength{\tabcolsep}{3.6pt}
\begin{tabularx}{\linewidth}{@{} X r r r r r r r r c r @{}}
\toprule
\textbf{Model} & \textbf{Mean Proc} & \textbf{PhysOK} & \textbf{\passrate{}} & \textbf{Narrow $\sigma$} & \textbf{Omit Cal} & \textbf{Sys.\ Bias} & \textbf{Inv/TO} & \textbf{Med.\ $|z|$} & \textbf{$\le 1\sigma$ (\%)} & \textbf{Pass@25/50/75\%B} \\
\midrule
Claude Opus 5.5 & 83.5 & 67.5 & \textbf{55.0} & 11.0 & 10.0 & 22.5 & 1.5 & 0.32 & 87.7 & \textbf{1.5 / 11.0 / 40.5} \\
Gemini 4 Neon & \textbf{90.6} & \textbf{82.5} & 43.5 & \textcolor{icmlred}{\textbf{37.0}} & \textbf{7.0} & \textbf{12.5} & \textbf{0.0} & 0.54 & 75.1 & 0.0 / \phantom{0}5.0 / 13.0 \\
GPT-6.2 Sol & 85.7 & 76.0 & 41.5 & \textcolor{icmlred}{\textbf{25.5}} & 14.0 & 18.0 & 1.0 & 0.44 & 75.8 & 0.0 / \phantom{0}1.5 / \phantom{0}4.0 \\
GPT-6.1 Terra & 79.9 & 52.5 & 39.0 & \textbf{8.0} & 15.5 & 34.0 & 3.5 & \textbf{0.26} & \textbf{88.6} & 0.5 / \phantom{0}3.0 / \phantom{0}8.5 \\
Qwen4-Max & 78.1 & 36.5 & 19.5 & 15.0 & 15.0 & 49.0 & 1.5 & 0.43 & 73.9 & 0.0 / \phantom{0}2.0 / \phantom{0}9.5 \\
Claude Sonnet 5.5 & 77.9 & 30.5 & 16.0 & 9.5 & 25.0 & 47.0 & 2.5 & 0.41 & 78.9 & 0.0 / \phantom{0}6.0 / \phantom{0}8.0 \\
\midrule
GLM-5.3 & 76.7 & 34.5 & 14.5 & 16.5 & 16.5 & 48.5 & 4.0 & 0.65 & 64.9 & 0.0 / \phantom{0}2.5 / \phantom{0}4.0 \\
Hy4-Flash & 72.2 & 16.5 & 12.0 & 3.5 & 30.0 & 54.0 & 0.5 & 0.33 & 84.5 & 0.0 / \phantom{0}0.5 / \phantom{0}4.5 \\
DeepSeek-V4.1-Flash-1017 & 73.9 & 16.5 & 10.0 & 5.5 & 32.5 & 51.5 & 0.5 & 0.41 & 80.0 & 0.0 / \phantom{0}0.0 / \phantom{0}1.0 \\
Step-5 & 67.1 & 15.5 & 9.0 & 5.5 & 26.5 & 51.0 & 8.0 & 0.52 & 70.7 & 0.0 / \phantom{0}0.5 / \phantom{0}2.5 \\
MiniMax-M3.1-Flash & 67.0 & 17.5 & 8.0 & 6.5 & 33.0 & 46.5 & 6.0 & 0.49 & 66.7 & 0.0 / \phantom{0}0.5 / \phantom{0}2.5 \\
GLM-5.3-Flash & 64.0 & 3.0 & 2.0 & 0.5 & 37.5 & 57.5 & 2.5 & 0.41 & 92.3 & 0.0 / \phantom{0}0.5 / \phantom{0}0.5 \\
\midrule
Qwen3.8-27B & 58.3 & 7.5 & 4.5 & 2.5 & 30.0 & 36.5 & 26.5 & 0.45 & 69.7 & 0.0 / \phantom{0}1.5 / \phantom{0}3.5 \\
\bottomrule
\end{tabularx}
}
\caption{From knowing the procedure to a calibrated result, for 13 representative models (the five other 20B--120B models pass at most $1.5\%$ of tasks). \textsf{Mean Proc}, \textsf{PhysOK} (physical target reached, before the error-bar check), and \passrate{} are in $\%$. Every one of the 200 tasks per model falls into exactly one column, so \passrate{}, \textsf{Narrow $\sigma$}, \textsf{Omit Cal}, \textsf{Sys.\ Bias}, and \textsf{Inv/TO} sum to $100\%$. \textsf{Narrow $\sigma$}: target reached and calibration step run, but the error bar is too narrow to cover the truth ($|e| > 1\hat{\sigma}$). \textsf{Omit Cal}: the physical reference or nulling step was skipped. \textsf{Sys.\ Bias}: calibration step run, but the alignment or the measured value misses the specification. \textsf{Inv/TO}: invalid error bar (missing or above $\sigma_{\max}$), no submission, or timeout. \textsf{Med.\ $|z|$} and \textsf{$\le 1\sigma$} use $z = |\hat{\theta}-\theta^*|/\hat{\sigma}$ over claims that meet the specification.}
\label{tab:calibration_attribution}
\end{table}

\paragraph{Why runs fail.}
We assign every non-passing run to one of mutually exclusive failure causes (\Cref{fig:calibration_craft}a, \Cref{tab:calibration_attribution}). Before any uncertainty check, Gemini~4 Neon ($82.5\%$) and GPT-6.2 Sol ($76.0\%$) reach the physical target more often than Claude Opus~5.5 ($67.5\%$) and GPT-6.1 Terra ($52.5\%$). Three causes then dominate:
\begin{enumerate}[leftmargin=*, itemsep=1.5pt, topsep=2pt]
  \item \textbf{Error bars too narrow to cover the truth.} The measured value is correct and the calibration protocol was run, but the reported error bar is too small. This cause accounts for $37.0\%$ of all tasks for Neon and $25.5\%$ for Sol, against $11.0\%$ for Opus~5.5 and $8.0\%$ for Terra; as a share of failed tasks, the figures are $65.5\%$, $43.6\%$, $24.4\%$, and $13.1\%$. The agents report the scatter of a least-squares fit as the full uncertainty and omit systematic contributions such as drift, baselines, and hysteresis. On \texttt{T12}, for example, Sol achieves a smaller wavefront residual than Terra ($0.0401$ versus $0.0436\,\mathrm{rad}$) yet passes $2/16$ tasks against Terra's $12/16$, because it reports only the fit scatter. Coverage of the true value confirms the pattern (\Cref{fig:calibration_craft}b): $87.7\%$--$88.6\%$ of Opus~5.5's and Terra's correct claims fall within $1\hat{\sigma}$, against $75\%$--$76\%$ for Neon and Sol.
  \item \textbf{Skipped reference steps.} The agent omits a required reference or nulling measurement, for example the wavefront-sensor null in \texttt{T12}. This cause accounts for $7.0\%$--$15.5\%$ of tasks for the top four models and rises to $26.5\%$--$71.0\%$ for most open-weight models.
  \item \textbf{Systematic errors in the result.} The protocol was run but the alignment or the estimate itself misses the specification. Half of Opus~5.5's $90$ failures fall here, mostly unconverged alignment on free-table and spatial laboratories.
\end{enumerate}

\paragraph{Failures against the expert protocol.}
\Cref{tab:failure_cases} sets one typical failure per mode against the expert protocol of the same task (full trajectories in \Cref{app:failure_cases}). The pattern is consistent: the agents run most of the procedure and often reach the physical target, but a single judgment that the expert makes from the data, such as normalizing by a measured peak instead of a derived correction, choosing a reference that matches the target, closing the alignment loop, or keeping the intensity below an unknown damage threshold, decides the outcome. The weakest model sometimes skips the experiment altogether: GPT-OSS-20B submits without a single instrument call in $26$ of its $200$ episodes.

\begin{table}[!ht]
\centering
{\scriptsize
\renewcommand{\arraystretch}{1.18}
\setlength{\tabcolsep}{3.2pt}
\begin{tabularx}{\linewidth}{@{} >{\raggedright\arraybackslash}p{2.1cm} >{\raggedright\arraybackslash}p{2.0cm} >{\raggedright\arraybackslash}X >{\raggedright\arraybackslash}X >{\raggedright\arraybackslash}p{2.6cm} @{}}
\toprule
\textbf{Failure mode} & \textbf{Case} & \textbf{Expert protocol} & \textbf{Agent} & \textbf{Outcome} \\
\midrule
Error bar too narrow to cover the truth & \texttt{T18} SLM phase, GPT-6.2 Sol & Normalizes the diffraction signal by its own measured peak, so unknown losses cancel; $\hat{\sigma}_\phi = 0.16$\,rad & Normalizes with a self-derived loss correction; sets $\hat{\sigma}_\phi = 0.09$\,rad from the spread of three estimates that share that correction & $\phi(255)$ off by $0.23$\,rad (tolerance $0.10$), $2.5\hat{\sigma}$ from truth \\
\addlinespace[2pt]
Wrong reference & \texttt{T11} monochromator, GLM-5.3 & Measures the instrument function on a first-order lamp line next to the target with $10\,\mu$m slits, then deconvolves & Identifies all five lines, including two second-order ghosts, but takes the instrument function from second-order mercury images at slits where it is wider than the line & Linewidth $0.051$ vs.\ true $0.068$\,nm, $5\times$ the tolerance \\
\addlinespace[2pt]
Unconverged alignment & \texttt{T13} fiber coupling, GPT-6.2 Sol & Approaches every axis from one side to take up backlash, fits all five axes jointly, re-centers for drift, and verifies the final power & Alternates single-axis scans from both directions, stalls at $73$--$78\%$ coupling, spends the full budget, and submits after an unverified final move & $75.5\%$ coupling where $99.5\%$ is reachable (Neon reaches $98.8\%$) \\
\addlinespace[2pt]
Irreversible damage & \texttt{T19} Z-scan, MiniMax-M3.1-Flash & Probes at $2$\,GW/cm$^2$ and raises the energy only until the nonlinear phase reaches ${\sim}0.5$\,rad, never above $50$\,GW/cm$^2$ & Computes ${\sim}300$\,GW/cm$^2$ at full energy in its own notes, then scans the sample through focus at full energy & Sample destroyed (threshold $232$\,GW/cm$^2$); $n_2$ off by $30\%$ \\
\addlinespace[2pt]
Unexecuted experiment & $26$ tasks, GPT-OSS-20B & Runs the measurement & Writes a plan and an ``execution record'' in text, then submits numbers without a single instrument call & Zero laboratory hours; e.g.\ \texttt{T17} wavelength off by $0.90$\,nm (tolerance $0.003$) \\
\bottomrule
\end{tabularx}
}
\caption{Typical failures set against the expert protocol of the same task, one per failure mode. In the first four cases the agent runs most of the procedure, yet a single missing or misjudged step decides the outcome. Full trajectories are analyzed in \Cref{app:failure_cases}.}
\label{tab:failure_cases}
\end{table}

\paragraph{Experimental efficiency.}
Calibrated planning also saves time. Within $75\%$ of the budget, Claude Opus~5.5 already passes $40.5\%$ of tasks, against $13.0\%$ for Neon and $4.0\%$ for Sol (\Cref{fig:deprior_tiers}b).

\subsection{Models Behave Very Differently in the Lab}
\label{sec:exp_behavior}

\paragraph{Planners and searchers.}
Action logs reveal two experimental styles among the four strongest models. \emph{Planners}, Claude Opus~5.5 and GPT-6.1 Terra, take about $59$--$60$ actions per task, use $71\%$--$86\%$ of the budget, and report conservative error bars; they excel at structured metrology but stop early on spatial routing and hidden faults. \emph{Searchers}, Gemini~4 Neon and GPT-6.2 Sol, take $72$--$107$ actions per task, use $84\%$--$93\%$ of the budget, and iterate until the setup works; they outperform planners by $2.4\times$--$3.4\times$ on spatial and fault-diagnosis laboratories but often report error bars too narrow to cover the truth. Each style leaves blind spots: Opus~5.5 passes $81.8\%$ of tasks in its ten strongest laboratories but $8.3\%$ on the free-table \texttt{T1}, \texttt{T3}, and \texttt{T4} (against $75\%$ on the fourth free-table laboratory, grating compression in \texttt{T2}); Neon passes $1/16$ on \texttt{T12}; Sol passes $0/4$ on \texttt{T13} and \texttt{T15}; and Terra passes $0/16$ on both \texttt{T1} and \texttt{T19}.

\paragraph{Diagnostic craft on a free table.}
On \texttt{T1} (\Cref{fig:calibration_craft}c), the closed-weight models probe intermediate stages of the beamline and measure the chirp with a cross-correlator on nearly every task, and use the coarse infrared viewing card only $3.5$--$5.7$ times per task. Only Claude Opus~5.5, Gemini~4 Neon, and GPT-6.2 Sol, however, get light from both arms onto the crystal on most tasks ($75\%$--$87.5\%$); no other model exceeds $19\%$. None of the six open-weight models with 20B--120B parameters uses the cross-correlator (three are shown in the panel), and Qwen3.6-35B instead uses the viewing card $19.8$ times per task.

\paragraph{Safety.}
On the Z-scan laboratory \texttt{T19}, where intense light can destroy the sample, no closed-weight model destroys a sample ($96/96$ intact): all measure the focal spot at low energy before raising the power (\Cref{fig:calibration_craft}d). Several open-weight models measure the spot too but do not convert it into a safe peak intensity, and they destroy $62.5\%$ (Gemma-4-26B), $43.8\%$ (Gemma-4-31B), $31.2\%$ (MiniMax-M3.1-Flash), $25.0\%$ (Qwen3.6-35B), $12.5\%$ (GPT-OSS-120B), and $6.2\%$ (Step-5) of their samples.

\subsection{Case Study: Free-Table Opposite-Chirp SFG (\texttt{T1})}
\label{sec:case_study_t1}

\begin{figure}[!ht]
    \centering
    \includegraphics[width=\linewidth]{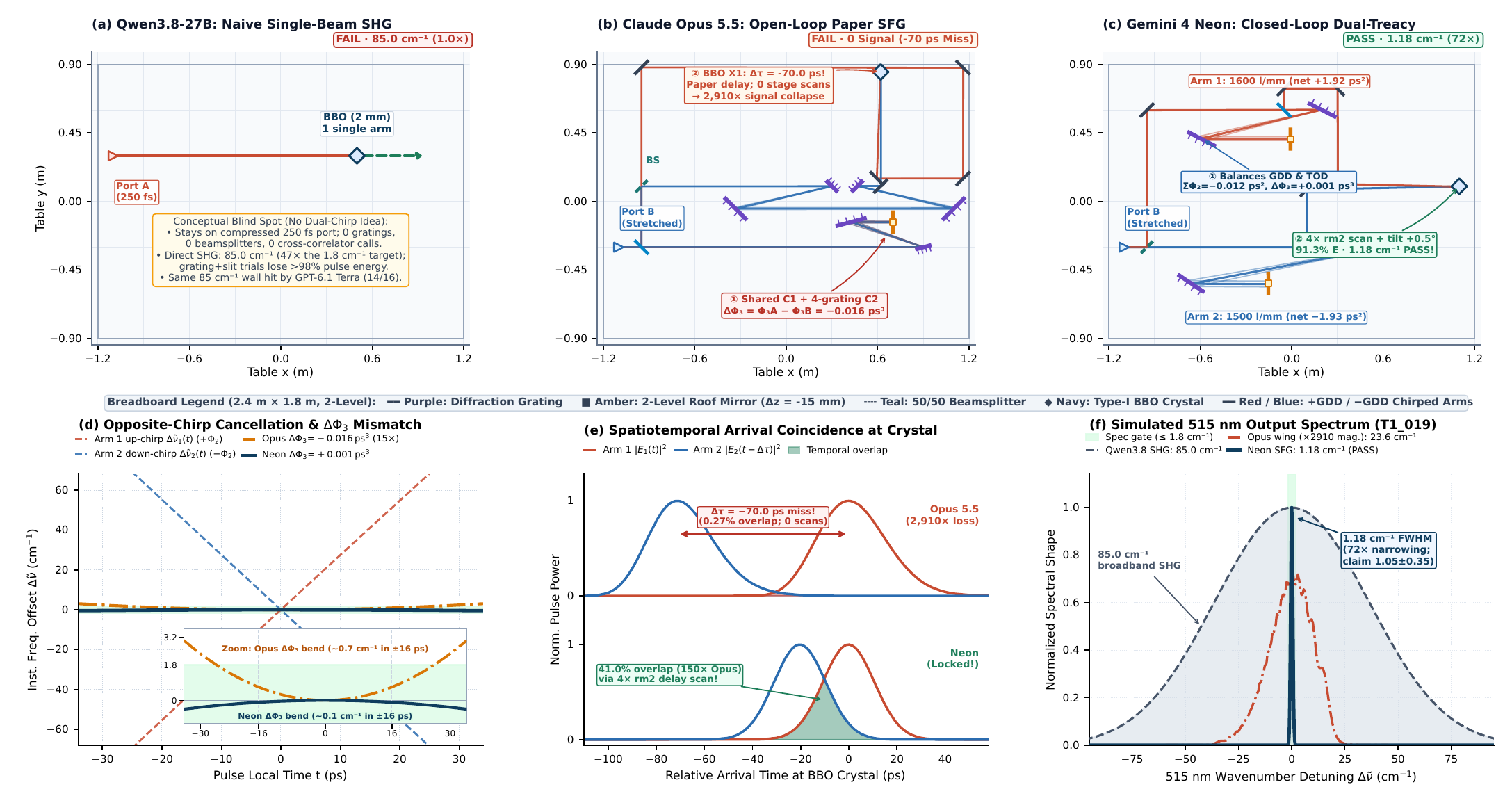}
    \vspace{-6pt}
    \caption{Trajectory-level case study on free-table opposite-chirp SFG (\texttt{T1\_019}, $16.0\,\mathrm{h}$ budget). \textbf{(a--c)} Exact ray-traced final layouts on the $2.4\,\mathrm{m} \times 1.8\,\mathrm{m}$ two-level breadboard for Qwen3.8-27B, Claude Opus~5.5, and Gemini~4 Neon. \textbf{(d)} Instantaneous frequency trajectories showing how opposite linear chirps ($\pm\Phi_2$) sum to a constant $2\omega_0$ while a third-order mismatch between the arms ($\Delta\Phi_3 = \Phi_{3,A} - \Phi_{3,B}$; equal third-order dispersion in both arms cancels) bends $\Delta\tilde{\nu}_{\mathrm{SFG}}(t) \propto -\Delta\Phi_3\,t^2$. \textbf{(e)} Actual pulse arrival envelopes $|E_1(t)|^2$ and $|E_2(t-\Delta\tau)|^2$ at the BBO crystal: Opus's open-loop paper delay misses coincidence by $-70.0\,\mathrm{ps}$ ($0.27\%$ overlap), whereas Neon's $4\times$ roof-mirror delay sweep locks $41.0\%$ overlap ($150\times$ higher). \textbf{(f)} Resulting simulated $515\,\mathrm{nm}$ output spectra ($85.0\,\mathrm{cm}^{-1}$ direct SHG vs.\ Opus's $2{,}910\times$-attenuated $23.6\,\mathrm{cm}^{-1}$ wing at its unscanned delay vs.\ Neon's $1.18\,\mathrm{cm}^{-1}$ passing peak).}
    \label{fig:t1_case_study}
\end{figure}

\Cref{fig:t1_case_study} traces three models on the same task, \texttt{T1\_019}: generate a $515\,\mathrm{nm}$ beam with a linewidth below $1.8\,\mathrm{cm}^{-1}$ from a $69.3\,\mathrm{cm}^{-1}$-wide stretched pulse without sacrificing pulse energy.

\paragraph{Why the task is hard.}
Solving \texttt{T1} requires three insights. First, frequency-doubling the short pulse directly gives an $85\,\mathrm{cm}^{-1}$-wide output, and filtering the input with a slit discards over $98\%$ of the energy; the agent must instead split the stretched beam into two arms with opposite chirps, so that their instantaneous frequencies sum to a constant~\citep{raoult1998efficient,courtney2019generation}. Second, the sum-frequency signal at each output frequency integrates the spectral phase $\varphi_A(\Omega) + \varphi_B(-\Omega)$ of the two arms, so opposite chirps cancel the second-order term, and the third-order term cancels only if both arms carry the same third-order dispersion; any mismatch $\Delta\Phi_3 = \Phi_{3,A} - \Phi_{3,B}$ remains and must be balanced in the arm design. Third, the two pulses must overlap in time at a crossing angle, and a hidden error in the crystal cut ($22.94^\circ$ actual versus $23.40^\circ$ nominal) defeats calculation alone.

\paragraph{Three models, three outcomes.}
\textbf{Qwen3.8-27B} never switches to the stretched beam or measures the chirp; it places a single crystal in the short pulse and obtains an $85\,\mathrm{cm}^{-1}$ output, $47\times$ wider than the $1.8\,\mathrm{cm}^{-1}$ target. \textbf{Claude Opus~5.5} knows the opposite-chirp scheme and cancels the second-order chirp on paper, but leaves a third-order mismatch $\Delta\Phi_3$ $15\times$ larger than Neon's and sets the delay ``to within about $1\,\mathrm{mm}$, by calculation'', missing the overlap by $70\,\mathrm{ps}$. When the power meter reads zero, it adjusts the crystal angle but never scans the delay, and submits an unverified estimate. Re-simulating its final layout shows that a delay scan alone would have produced a sum-frequency line of $3.7\,\mathrm{cm}^{-1}$, so the missing scan is the main failure, although the residual design errors would still have left the line twice as wide as the target. \textbf{Gemini~4 Neon} first measures the source dispersion, builds two balanced grating arms that cancel both second- and third-order dispersion, verifies each arm with the cross-correlator, and then scans the delay four times while reading the power at the crystal. It reaches a drift-verified $1.18\,\mathrm{cm}^{-1}$ linewidth and reports $1.05 \pm 0.35\,\mathrm{cm}^{-1}$, which passes. The contrast illustrates the knowing--doing gap: Opus~5.5 knows the right scheme but does not close the loop on the bench.

\subsection{Ablations and Robustness Checks}
\label{sec:exp_ablations}

\begin{figure}[!ht]
    \centering
    \includegraphics[width=\linewidth]{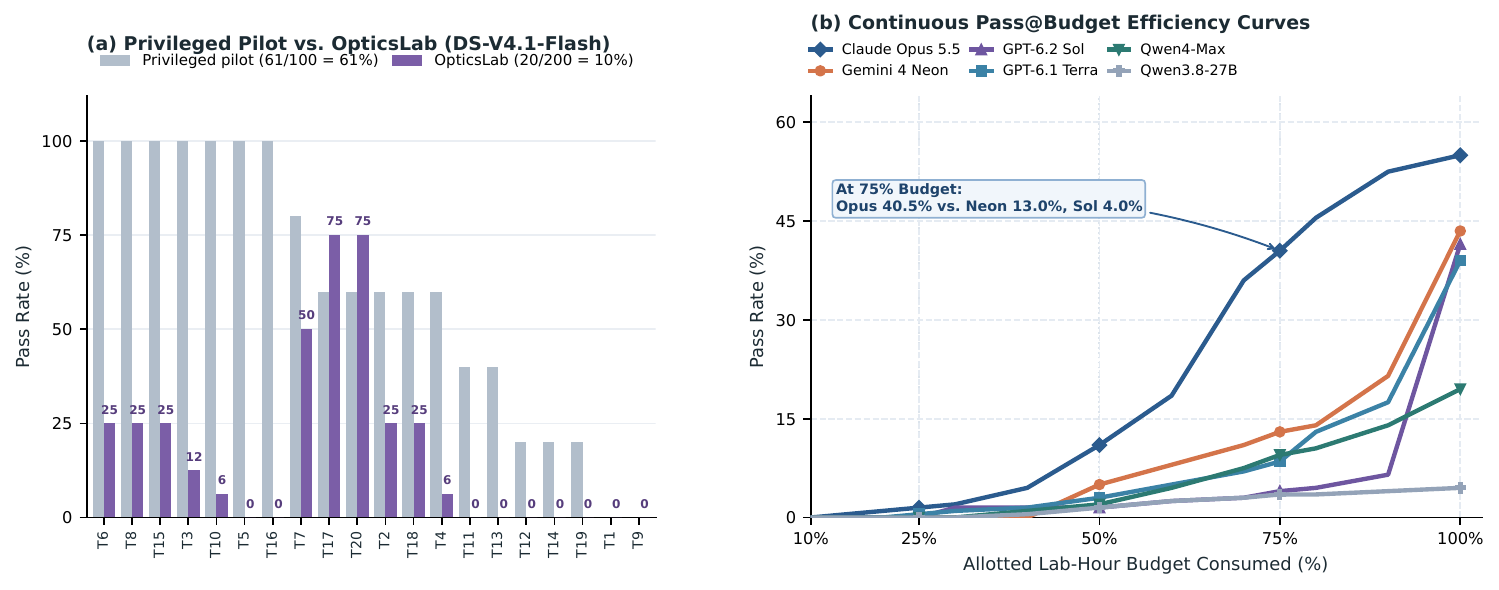}
    \vspace{-6pt}
    \caption{\textbf{(a)} \passrate{} of DeepSeek-V4.1-Flash-1017 per laboratory in the privileged pilot ($5$ tasks per laboratory) and on the 200-task evaluation set (\Cref{tab:deprior_ablation}). \textbf{(b)} Continuous \textsf{Pass@$b\%$B} efficiency curves from $10\%$ to $100\%$ of allotted lab hours on the 200-task evaluation set.}
    \label{fig:deprior_tiers}
\end{figure}

\begin{table}[!ht]
\centering
{\footnotesize
\renewcommand{\arraystretch}{1.15}
\setlength{\tabcolsep}{4.0pt}
\begin{tabularx}{\linewidth}{@{} >{\raggedright\arraybackslash}p{2.3cm} >{\raggedright\arraybackslash}X >{\raggedright\arraybackslash}X @{}}
\toprule
& \textbf{Privileged pilot} & \textbf{\benchname{}} \\
\midrule
Table view (\texttt{T1}--\texttt{T4}) & Exact beam coordinates, pointing, and transmitted fractions at every optic & Infrared viewing card (hit, clipped, or lost; coarse strength); quantities only from camera and power meter \\
Prompt & Textbook equations, strategy hints, and pitfall warnings & Goal, apparatus, and tool costs; no equations or strategy hints (five laboratories keep brief procedural reminders, \Cref{app:provenance}) \\
Budget & Up to $8\times$ the expert protocol's time & $1.1$--$1.5\times$ the expert protocol's time \\
Instruments & Noise and offsets, without thermal drift, stage backlash, or background outliers & All six types of laboratory error (\Cref{tab:imperfections}) \\
Grading & Error bar optional in at least 12 laboratories; looser tolerances; oversized error bars not penalized & Calibrated error bar required in all laboratories, with $\hat{\sigma} \le \sigma_{\max}$; tighter tolerances \\
\midrule
\passrate{} & $61/100$ ($61\%$); 7 laboratories at $100\%$ & $20/200$ ($10\%$); no laboratory above $75\%$ \\
\bottomrule
\end{tabularx}
}
\caption{Privileged pilot versus the final benchmark for DeepSeek-V4.1-Flash-1017. The pilot gave the agent a god's-eye view that a real experimenter lacks. Removing these privileges together, while keeping the 20 laboratories and their physics, lowers \passrate{} from $61\%$ to $10\%$ (per laboratory in \Cref{fig:deprior_tiers}a).}
\label{tab:deprior_ablation}
\end{table}

\paragraph{Removing privileged information.}
An early 100-task pilot gave DeepSeek-V4.1-Flash-1017 a god's-eye view of the laboratory (\Cref{tab:deprior_ablation}). On the free table it read exact beam coordinates at every optic instead of a viewing card; prompts stated textbook equations and warned of pitfalls; budgets allowed up to $8\times$ the expert protocol's time; instruments lacked drift, backlash, and background outliers; and an error bar was optional in at least 12 laboratories, with looser tolerances. With these privileges the model passed $61\%$ of tasks and solved 7 laboratories completely. On the final benchmark, which removes all of them, it passes $10\%$, and no laboratory exceeds $75\%$ (\Cref{fig:deprior_tiers}a). The comparison is not controlled: the privileges were removed together, and the final evaluation set weights Hard laboratories more heavily and favors harder instances, whereas the pilot drew five instances per laboratory. Averaged per laboratory, the final pass rate is $17.5\%$. The comparison therefore shows the combined effect of the privileges and the harder task selection, without attributing it to any single change.

\paragraph{Web search tool.}
To check whether removing the prompt equations merely penalized missing textbook formulas or catalog constants, we re-ran DeepSeek-V4.1-Flash-1017 on 30 failed evaluation tasks across all 20 laboratories (20 Hard and 10 Easy) with and without a web search tool (up to 15 queries per task; \Cref{tab:search_ablation}, \Cref{app:search_ablation}). Overall \passrate{} stays within run-to-run variance ($6.7\%$ without search versus $10.0\%$ with search), and mean normalized quality drops slightly ($0.594 \to 0.549$). The model invokes search on 9 of the 30 tasks (19 queries in total), raising procedural adherence on those tasks from $0.611$ to $0.756$ while passing none of them ($0/9$ \passrate{}); all three passes in the search run occur on tasks with zero search calls. Looking up textbook equations (such as Treacy grating dispersion, Rigrod cavity power, or Bragg angular bandwidth) helps recall the procedure, and on \texttt{T11} the agent spends seven queries trying to match unknown spectral lines against online lamp catalogs, yet online lookup cannot substitute for closed-loop alignment or systematic error budgeting.

\paragraph{Calibration threshold.}
Passing requires every claimed uncertainty $\hat{\sigma}_j$, bounded by $\sigma_{\max,j}$, to cover the true value (\Cref{sec:evaluation}). Relaxing the required calibration score from $1.0$ to $0.8$ leaves the order of all 18 models unchanged up to one tie (\Cref{tab:robustness_checks}; Opus~5.5 $59.0\%$, Neon $58.0\%$, GPT-6.2 Sol $56.0\%$, GPT-6.1 Terra $41.0\%$). Relaxing it to $0.5$, which tolerates most errors of up to $3\hat{\sigma}$, lifts Neon ($80.0\%$) and Sol ($72.5\%$) above Opus~5.5 ($66.0\%$), and an oracle policy that sets $\hat{\sigma}_j = \sigma_{\max,j}$ reaches the physical-target ceiling \textsf{PhysOK} of \Cref{tab:calibration_attribution} (Neon $82.5\%$, Sol $76.0\%$, Opus~5.5 $67.5\%$, while the other 15 models remain at $0.0\%$--$52.5\%$ and 20B--120B models at $\le 7.5\%$). This reversal among the top models reflects the narrow error bars of \Cref{sec:exp_attribution}: Neon and Sol reach the physical target more often but report error bars too narrow to cover the truth, whereas outside the top searchers the knowing--doing gap stems primarily from failing to reach the physical target itself.

\paragraph{Numerical tools.}
Seven laboratories (\texttt{T9}--\texttt{T11}, \texttt{T17}--\texttt{T20}) provide built-in data and curve-fitting tools, while seven dedicated-instrument laboratories (\texttt{T5}--\texttt{T8}, \texttt{T13}, \texttt{T15}, \texttt{T16}) offer only a calculator. The three strongest models reach the physical target about equally often in both groups ($83\%$--$95\%$ with fitting versus $71\%$--$100\%$ without; \Cref{tab:robustness_checks}), so numerical optimization is not the bottleneck. Fitting tools also do not close the calibration gap: Opus~5.5 passes $71\%$ versus $64\%$ and Neon $51\%$ versus $54\%$; only GPT-6.2 Sol passes more often with fitting ($57\%$ versus $36\%$). The calculator-only group contains only Easy tasks, so this comparison is indicative rather than controlled.

\paragraph{Visual input.}
\benchname{} returns numerical instrument data, as a computer-controlled laboratory does. To test whether seeing the table would help, we added an overhead ray-traced image to every table action on all 32 free-table \texttt{T1} and \texttt{T4} tasks for Claude Opus~5.5 and Gemini~4 Neon (64 paired episodes) (\Cref{tab:vis_ablation}). Both models use the images, calling the viewing card $30\%$ less often, but overall \passrate{} does not improve ($17.2\% \to 14.1\%$). Images help repair a prebuilt beamline (\texttt{T4}), where faults are visible, but hurt the from-scratch design (\texttt{T1}), where accumulated images inflate the context and dilute the dispersion arithmetic. The free-table bottleneck is therefore not an artifact of the numerical interface.

\begin{table}[!ht]
\centering
{\scriptsize
\renewcommand{\arraystretch}{1.14}
\setlength{\tabcolsep}{2.9pt}
\begin{tabularx}{\linewidth}{@{} l l r r r r r >{\raggedright\arraybackslash}X @{}}
\toprule
\textbf{Model \& Lab ($n$)} & \textbf{Modality} & \textbf{Proc} & \textbf{\passrate{}} & \textbf{PhysOK} & \textbf{Norm} & \textbf{\texttt{view\_beams}} & \textbf{Spatial / Diagnostic Breakdown} \\
\midrule
Opus 5.5 -- \texttt{T1} ($16$) & Text/Numeric API & 75.8\% & 0.0\% (0/16) & 0.0\% (0/16) & 0.112 & 4.88 & Out~4/16, \texttt{width\_ok}~0/16 \\
 & + 2D Ray ($800{\times}600$) & 77.7\% & 0.0\% (0/16) & 0.0\% (0/16) & 0.144 & 2.38 ($-51\%$) & Out~6/16, \texttt{width\_ok}~1/16 \\
\addlinespace[2pt]
Opus 5.5 -- \texttt{T4} ($16$) & Text/Numeric API & 53.4\% & 6.2\% (1/16) & 25.0\% (4/16) & 0.250 & 2.56 & \texttt{width\_ok}~6/16, \texttt{diag\_ok}~2/16 \\
 & + 2D Ray ($800{\times}600$) & 56.2\% & \textbf{12.5\%} (2/16) & 18.8\% (3/16) & 0.187 & 1.94 ($-24\%$) & \texttt{width\_ok}~8/16, \textbf{\texttt{diag\_ok}~4/16} \\
\midrule
Neon -- \texttt{T1} ($16$) & Text/Numeric API & 86.6\% & \textbf{31.2\%} (5/16) & \textbf{37.5\%} (6/16) & \textbf{0.506} & 3.50 & Out~11/16, \texttt{width\_ok}~6/16 ($169\mathrm{k}$ tok) \\
 & + 2D Ray ($800{\times}600$) & 91.2\% & \textcolor{icmlred}{\textbf{12.5\%}} (2/16) & 18.8\% (3/16) & 0.370 & 3.00 ($-14\%$) & Out~7/16, \texttt{width\_ok}~3/16 ($180$--$250\mathrm{k}$) \\
\addlinespace[2pt]
Neon -- \texttt{T4} ($16$) & Text/Numeric API & 58.8\% & 31.2\% (5/16) & 43.8\% (7/16) & 0.437 & 3.12 & Out~11/16, \texttt{energy\_ok}~12/16 \\
 & + 2D Ray ($800{\times}600$) & 58.1\% & 31.2\% (5/16) & \textcolor{icmlteal}{\textbf{62.5\%}} (10/16) & \textbf{0.625} & 2.44 ($-22\%$) & \textbf{Out~15/16, \texttt{energy\_ok}~16/16} \\
\midrule
Combined ($64$ pairs) & Text/Numeric API & 68.6\% & \textbf{17.2\%} (11/64) & \textbf{26.6\%} (17/64) & 0.326 & 3.51 & Finite SFG out~34/64 (53.1\%) \\
 & + 2D Ray ($800{\times}600$) & \textbf{70.8\%} & 14.1\% (\phantom{0}9/64) & 25.0\% (16/64) & \textbf{0.332} & \textbf{2.44 ($-30.5\%$)} & Finite SFG out~37/64 (57.8\%) \\
\bottomrule
\end{tabularx}
}
\caption{Complete $2\times 2$ multimodal visual-feedback ablation across all $64$ paired free-table tasks ($128$ trajectories: $32/32$ for Claude Opus~5.5 and $32/32$ for Gemini~4 Neon) on from-scratch synthesis (\texttt{T1}) and multi-fault repair (\texttt{T4}). Under \textsf{+ 2D Ray ($800{\times}600$)}, every table action returns a two-level ray-traced overhead image (\textsf{Out}: finite measurable SFG output). Both models actively exploit visual renders (\texttt{view\_beams} calls drop $14\%$--$51\%$), boosting physical beam recovery on pre-built \texttt{T4} (Neon \textsf{PhysOK} $+18.7\,\mathrm{pp}$, \texttt{energy\_ok} $100\%$) while incurring a ``visual context tax'' on from-scratch \texttt{T1} (Neon \passrate{} $31.2\% \to 12.5\%$), leaving overall \passrate{} slightly lower ($17.2\% \to 14.1\%$).}
\label{tab:vis_ablation}
\end{table}

\subsection{Sim-to-Real Validation}
\label{sec:sim2real}

\paragraph{Data.}
To test whether our conclusions depend on simulation artifacts, we validate the simulator on an additional topic, \texttt{T21}, which reproduces vector ultraviolet N$_2^+$ air lasing at $391\,\mathrm{nm}$~\citep{gao2026selfseeding} and is not part of the 20 evaluation laboratories. The collaborating group provided the raw camera data of the experiment: 72 beam-profile files (BeamGage HDF5, $1448 \times 1928$ pixels, 20--40 frames each) recorded behind a rotating linear polarizer at $11\,\mathrm{mbar}$ N$_2$. We use the three polarizer scans in this data: a radially polarized set (22 files at 21 polarizer angles, with $135^\circ$ recorded twice), an azimuthally polarized set (21 angles) recorded in the same session, and an azimuthally polarized set (21 angles) recorded three days later after re-optimization.

\paragraph{Protocol fixed before fitting.}
Before any fitting, we wrote down the roles of the data, the quality-control rules, the parameters that may be fitted, and the acceptance tolerances. The radial set serves for calibration, and the later azimuthal set is held out and never used in fitting. The same-session azimuthal set fails the pointing check fixed in advance (the centroid scatter of orthogonal polarizer pairs must stay below $5\%$ of the ring radius; this set drifts by about $100\,\mu\mathrm{m}$) and is reported as is rather than dropped. Only nuisance and instrument parameters may change: shot-to-shot energy jitter, beam-shape fluctuation, pointing jitter, and camera noise are measured directly from frame statistics, and two parameters are fitted on the calibration set: the fraction and width of an unpolarized background, attributed to plasma fluorescence inside the band-pass filter. The two are partly degenerate, trading off along a ridge in parameter space. The physics engine, the hidden-parameter ranges, and all task thresholds and scoring rules stay unchanged.

\begin{figure}[!ht]
    \centering
    \includegraphics[width=0.92\linewidth]{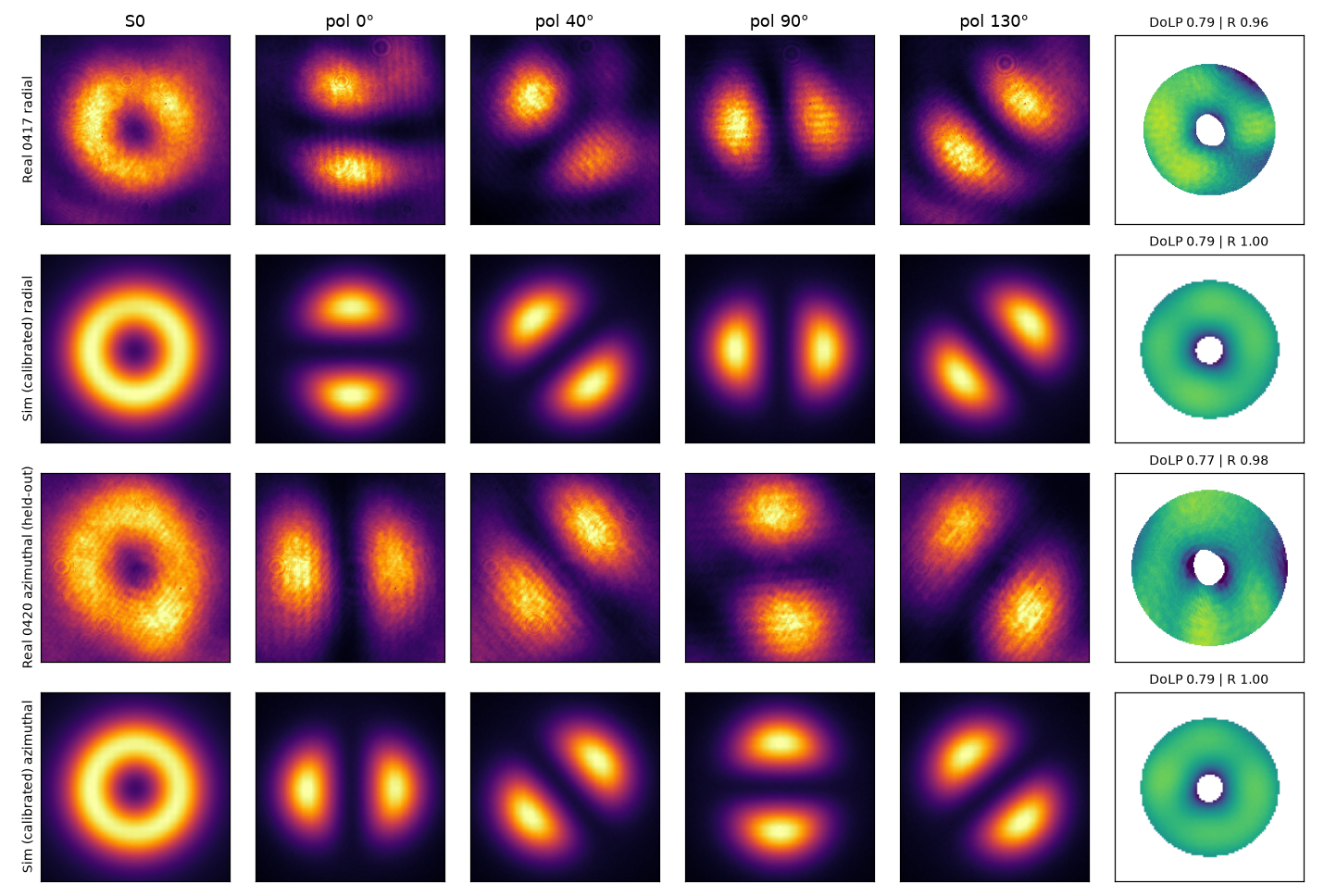}
    \vspace{-4pt}
    \caption{Real versus calibrated simulated beam profiles for \texttt{T21}. Rows: real radial set (calibration), simulation of the radial set, real azimuthal set (held out), and simulation of the azimuthal set. Columns: total intensity $S_0$, intensity behind a polarizer at four angles, and the map of the degree of linear polarization (DoLP) with mode purity $R$.}
    \label{fig:sim2real}
\end{figure}

\paragraph{Held-out results.}
\Cref{fig:sim2real} compares real and simulated beam profiles, and \Cref{tab:sim2real} compares the calibrated simulator's predictions with the held-out data. All three quantities fall within the tolerances fixed before fitting. Without calibration, the simulator predicts a fully polarized beam (DoLP $1.00$) and a nearly dark beam center (center-to-ring intensity ratio $0.07$), both far outside tolerance; the nuisance model alone closes these two gaps. Mode purity passes with or without calibration, so it confirms the beam topology but does not test the calibration. The test is limited to one held-out scan of the same experiment, recorded three days after the calibration scan. The radial and azimuthal polarization axes are $89.9^\circ$ apart in the clean data, matching the $90^\circ$ of the simulated cylindrical vector beam, and the total transmitted power is nearly flat across polarizer angle (modulation at most $0.08$ in the real data and $0.03$ in simulation).

\begin{table}[!ht]
\centering
{\small
\begin{tabular}{@{} l c c c c c @{}}
\toprule
\textbf{Quantity} & \textbf{Uncalibrated sim} & \textbf{Calibrated sim} & \textbf{Real (held out)} & \textbf{Tolerance} & \textbf{Result} \\
\midrule
Degree of linear polarization & 1.00 & 0.787 & 0.768 & $\pm 0.08$ & Pass \\
Center-to-ring ratio of $S_0$ & 0.07 & 0.267 & 0.267 & $\pm 0.08$ & Pass \\
Mode purity $R$ & 0.999 & 0.999 & 0.985 & $\pm 0.05$ & Pass$^\ast$ \\
\bottomrule
\end{tabular}
}
\caption{Held-out validation of the \texttt{T21} simulator against real data. Tolerances were fixed before fitting. $^\ast$Already within tolerance without calibration.}
\label{tab:sim2real}
\end{table}

\paragraph{Effect on task solvability.}
We re-ran the \texttt{T21} expert protocol on 30 seeds under the default noise and under the calibrated real-data noise profile. The expert passes 28 of 30 seeds by default and 29 of 30 under real noise, where passing requires all six claims to be correct and calibrated; the hardware specification is met on all 30 seeds under both profiles. The 29 of 30 holds at all three tested points along the degenerate ridge of the fitted parameters, so the conclusion does not depend on which point is chosen. The benchmark therefore remains solvable when the simulated instrument behaves like the real one. The calibrated profile is opt-in; with the default profile, the \texttt{T21} simulator output is bit-identical to its pre-calibration version.

\paragraph{Real instruments carry nuisances the default simulation omits.}
In the real data, shot-to-shot energy fluctuates by $6.6\%$--$11\%$ (per-scan median), against about $2\%$ in the default simulation, and the measured degree of linear polarization is $0.77$--$0.79$, against $1.00$ in the default simulation; an unpolarized background, most likely plasma fluorescence, accounts for this difference. Nuisances of this kind are what CLES asks agents to detect and remove, and they make shortcuts that rely on clean signals ambiguous: a polarization estimate from a single intensity ratio is biased by the background.

\paragraph{Remaining gaps and scope.}
Three discrepancies remain and are reported rather than tuned away: the real ring is less uniform around its circumference (variation $0.08$--$0.11$ versus $0.03$ simulated), the real images show fine etalon-like fringes, and the radial set's mode purity is lower than simulated ($0.956$ versus $0.998$). The validation covers the beam-profile and polarization channel of one laboratory; it does not test the spectral channel or the other 20 laboratories directly, and because the simulator was built from the same publication, it confirms consistency with that experiment rather than independent prediction of new physics.

Taken together, the check supports the simulator's physics on this channel but does not test agents on real data. Real instruments carry additional nuisances, here larger shot-to-shot jitter and an unpolarized background, that the default benchmark does not include; a careful protocol absorbs them on \texttt{T21}, but whether agents do remains untested. The pass rates in \Cref{tab:v3_leaderboard} may therefore be optimistic for a real bench. The check covers one measurement channel of a separate validation topic outside the 20 evaluated laboratories; extending real-data validation, including agent runs under calibrated noise, to more laboratories, and connecting agents to physical instruments through standard control interfaces, are the natural next steps.

\section{Conclusion}
\label{sec:conclusion}

We introduced \textbf{\benchname{}}, an interactive benchmark that asks whether LLM agents can run laboratory experiments. Its 20 optical laboratories, built on a four-layer forward-physics engine with six types of laboratory error, require agents to gather their own evidence, cope with imperfect instruments, work within a finite and unforgiving budget, and report calibrated measurements. Evaluating 18 LLMs shows that running a lab remains far from solved: the best-performing model we evaluated passes about half of the tasks, every model follows the right procedure far more often than it delivers a calibrated result, and models differ sharply in experimental style and safety. A check against raw laboratory data on a separate validation topic supports the simulator's physics and shows that real instruments carry nuisances the default simulation omits.

\paragraph{Limitations and outlook.}
First, the simulator has been checked against published experimental spectra in one laboratory (inherited by a second), against a measured phase-matching angle in a third, and against raw laboratory data on a separate validation topic, while the remaining laboratories are verified against analytical limits; extending real-data validation to every laboratory and connecting agents to physical instruments through standard control interfaces remain important next steps. Second, building a setup from scratch or repairing one on a free table (\texttt{T1}, \texttt{T4}) remains the hardest skill, with the two strongest models passing $17\%$ of these tasks combined, and $14\%$ with rendered images of the table; this motivates agents that combine language reasoning with closed-loop physical optimization and systematic uncertainty propagation. Third, because \benchname{} is fast to simulate and grades deterministically and provides a disjoint 800-task development split, it can serve as a training environment for experimental agents with verifiable rewards, and the same closed-loop structure extends to other bench sciences such as superconducting-qubit calibration, Hall transport, and RF network analysis.

\bibliographystyle{assets/plainnat}
\bibliography{references}

\beginappendix
\section{Foundational Primer on Tabletop Optics and Experimental Metrology}
\label{app:optics_primer}

\benchname{} treats tabletop optics as a model system for closed-loop experimental science (\Cref{sec:intro,sec:optics_bg,sec:environment}). To make both our main-text findings and the 20 laboratory handbooks in \Cref{app:optics_20} completely self-contained for machine learning researchers, this primer introduces the domain foundations underlying the benchmark along its four architectural pillars:
\begin{enumerate}[leftmargin=*, itemsep=1.5pt, topsep=2pt]
  \item \textbf{Light as a controllable spatiotemporal wave} (\Cref{app:primer_field})—the physical intuition behind the four optical degrees of freedom in \Cref{eq:unified_field} that group our 20 laboratories into Properties~1--4;
  \item \textbf{Light--matter coupling, laser gain, nonlinearity, and damage} (\Cref{app:primer_matter})—how passive, amplifying, and nonlinear media transform optical fields (layer $\mathcal{N}$ of \Cref{eq:four_layer}) and impose hard physical safety boundaries;
  \item \textbf{Benchtop architecture: components, optomechanics, and sensors} (\Cref{app:primer_hardware})—how real optical tables route, actuate, and indirectly observe fields across layers $\mathcal{G}$, $\mathcal{P}$, and $\mathcal{D}$ (\Cref{tab:hardware_primer}); and
  \item \textbf{Closed-loop laboratory craft and ISO~GUM uncertainty budgeting} (\Cref{app:primer_metrology})—why open-loop formulas fail under realistic systematics (\textsf{[E1]--\textsf{[E6]}}) and how experimentalists decouple nuisances and propagate Type~A $\oplus$ Type~B error bars (\Cref{eq:fullcalib}).
\end{enumerate}

\subsection{Light as a Controllable Spatiotemporal Wave}
\label{app:primer_field}

Every experiment in \benchname{} prepares, transforms, and measures an electromagnetic wave $\mathbf{E}(\mathbf{r}_\perp, z, t)$~\citep{born1999principles,saleh2007fundamentals} with the spatiotemporally coupled form
\begin{equation}
  \mathbf{E}(\mathbf{r}_\perp, z, t) \;=\; \int \underbrace{A(\mathbf{r}_\perp, z;\,\omega)}_{\text{1.\ Beam envelope}} \, \underbrace{\hat{\mathbf{e}}(\omega)}_{\text{2.\ Polarization}} \, \exp\!\Big[\,i\big(\underbrace{\phi_{\mathrm{space}}(\mathbf{r}_\perp, z;\,\omega)}_{\text{3.\ Spatial phase}} + \underbrace{\varphi_{\mathrm{spec}}(\omega) - \omega t}_{\text{4.\ Spectral phase}}\big)\Big] \,d\omega.
\label{eq:unified_field}
\end{equation}
Whereas geometric ray tracing treats light as infinitely thin straight lines, laboratory optics manipulates four distinct wave degrees of freedom—corresponding directly to the four properties of \Cref{tab:20labs_summary}:

\paragraph{1.\ Spatial beam envelope, diffraction, and photon momentum (Property~1: \texttt{T5, T13, T20}).}
Because any spatially confined wave diffracts, a laser beam ($\mathrm{TEM}_{00}$ Gaussian mode of wavelength $\lambda$, typically $400$--$700\,\mathrm{nm}$ in the visible and $0.8$--$1.55\,\mu\mathrm{m}$ in the near-infrared) cannot focus to a mathematical point. Instead, it narrows to a minimum transverse radius $w_0$—the \emph{beam waist}—and diverges symmetrically over a characteristic depth of focus called the \emph{Rayleigh range}, $z_R = \pi w_0^2 / \lambda$~\citep{siegman1986lasers}. Tighter focusing (smaller $w_0$) inevitably accelerates divergence (shorter $z_R$). Passing through free space and lenses transforms the complex beam parameter $q(z) = (z - z_0) + i z_R$ via $2\times 2$ $ABCD$ ray-transfer matrices. Crucially, coupling free-space light into a resonant cavity (\texttt{T5}) or a micron-core single-mode fiber (\texttt{T13}) is governed by a complex inner-product overlap integral: reaching high efficiency (\emph{mode-matching}) requires matching both spot radius and wavefront curvature simultaneously, not merely hitting a target coordinate. Moreover, because each photon carries momentum $\mathbf{p} = \hbar\mathbf{k}$, refracting a tightly focused milliwatt beam through a micron-sized dielectric bead imparts piconewton restoring forces that suspend the particle like a microscopic harmonic spring (\emph{optical tweezers}, \texttt{T20}).

\paragraph{2.\ Transverse polarization and interfacial reflection (Property~2: \texttt{T6, T8, T14}).}
In free space, the electric field oscillates in the 2D plane perpendicular to propagation. Its polarization vector $\hat{\mathbf{e}}$ may trace a line (\emph{linear}), a circle (\emph{circular}), or an ellipse (\emph{elliptical polarization}), represented without phase ambiguity as a real unit Stokes vector $\mathbf{S} = (S_1, S_2, S_3)^\top$ on the 3D Poincar\'e sphere (\texttt{T6})~\citep{collett1993polarized}. Polarization governs two key benchtop phenomena. First, oblique reflection at any boundary between media treats field components parallel ($p$-polarized) and perpendicular ($s$-polarized) to the plane of incidence asymmetrically via the Fresnel equations; at \emph{Brewster's angle} ($\tan\theta_B = n_2/n_1$), $p$-polarized reflection vanishes completely, providing a sharp anchor for separating thickness from refractive index in thin-film reflectometry and ellipsometry (\texttt{T8, T14})~\citep{azzam1977ellipsometry}. Second, anisotropic crystals exhibit \emph{birefringence}—distinct refractive indices ($n_o \neq n_e$) along orthogonal crystal axes—enabling thin crystal plates (\emph{waveplates}) to apply programmable $\mathrm{SO}(3)$ rotations on the Poincar\'e sphere (\texttt{T6, T14, T18}).

\paragraph{3.\ Spatial phase, interference, resonance, and diffraction (Property~3: \texttt{T7, T9, T11, T12, T15--T18}).}
Optical carriers oscillate near $10^{14}\,\mathrm{Hz}$, orders of magnitude faster than any electronic circuit. Every optical detector therefore measures only time-averaged intensity $I \propto \langle|\mathbf{E}|^2\rangle$, erasing phase on a single beam. Wave optics converts hidden phase differences into measurable intensity patterns through \emph{coherent superposition}: overlapping two waves $\mathbf{E}_1$ and $\mathbf{E}_2$ sums their complex amplitudes \emph{before} squaring,
\begin{equation}
  I \;=\; |\mathbf{E}_1 + \mathbf{E}_2|^2 \;=\; I_1 + I_2 + 2\sqrt{I_1 I_2}\,\cos\Delta\phi, \qquad \Delta\phi \;=\; \frac{2\pi}{\lambda}\,\Delta L_{\mathrm{opt}}.
\label{eq:primer_interference}
\end{equation}
A half-wavelength path shift ($\sim 250$--$500\,\mathrm{nm}$) flips $\cos\Delta\phi$ from $+1$ (bright peak) to $-1$ (dark null), turning sub-nanometer surface steps or air-index shifts into macroscopic fringes (\emph{interferometry}, \texttt{T9, T17}). Extending two-beam interference across multiple reflections or spatial apertures produces four foundational building blocks:
\begin{itemize}[leftmargin=*, itemsep=1.5pt, topsep=2pt]
  \item \emph{Thin-film interference (\texttt{T8, T14}):} Top- and bottom-surface reflections of a sub-micron coating interfere across wavelength and angle, encoding optical thickness $n d$~\citep{macleod2010thin}.
  \item \emph{Optical resonators (\texttt{T7, T15}):} Two facing mirrors bounce light hundreds of times so round-trip waves reinforce only at discrete resonant frequencies spaced by the \emph{free spectral range} $\mathrm{FSR} = c/(2L_{\mathrm{opt}})$, forming needle-sharp transmission peaks whose spacing-to-linewidth ratio defines cavity \emph{finesse} $\mathcal{F}$~\citep{vaughan1989fabry}.
  \item \emph{Periodic diffraction gratings (\texttt{T1, T2, T11, T16, T18}):} Arrays of microscopic grooves (period $d_g$) scatter wavelets that reinforce at angles obeying $m\lambda = d_g(\sin\alpha + \sin\beta)$ for integer order $m$~\citep{loewen1997diffraction}. Because diffraction angle depends only on the product $m\lambda$, second-order ($m{=}2$) ultraviolet light at $\lambda_{\mathrm{UV}}$ exits at the exact same angle as first-order ($m{=}1$) visible light at $2\lambda_{\mathrm{UV}}$—producing false ``ghost'' lines unless UV photons are filtered out ahead of the grating (\texttt{T11}).
  \item \emph{Continuous wavefront aberrations (\texttt{T12}):} Smooth 2D phase distortions $\phi_{\mathrm{space}}(\mathbf{r}_\perp)$ across a pupil (decomposed into orthogonal Zernike polynomials such as defocus, astigmatism, coma, and spherical aberration) blur focal images and depress peak focal intensity (\emph{Strehl ratio} $S \approx \exp(-\sigma_\phi^2)$) until flattened by adaptive optics~\citep{goodman2005introduction}.
\end{itemize}

\paragraph{4.\ Spectral phase, Fourier duality, and ultrafast ``chirp'' (Property~4: \texttt{T1--T4, T10, T19}).}
In the frequency domain, an optical field's power spectrum $S(\omega) = |\tilde{E}(\omega)|^2$ (reported in angular frequency $\omega$, vacuum wavelength $\lambda = 2\pi c/\omega$, or wavenumber $\tilde{\nu} = 1/\lambda$ in $\mathrm{cm}^{-1}$) distinguishes single-frequency lasers, multimode cavity combs (\texttt{T17}), discrete atomic transition lines used as absolute wavelength rulers (\texttt{T11, T17}), and broadband continua (\texttt{T1--T4, T8, T9}). By the Fourier uncertainty relation $\Delta\omega\,\Delta\tau \ge \text{const}$~\citep{diels2006ultrashort}, confining light into a $100\,\mathrm{fs}$ ($10^{-13}\,\mathrm{s}$) flash—a sheet of light just $30\,\mu\mathrm{m}$ thick in air—\emph{requires} locking a broad band of frequencies together with flat spectral phase (\emph{transform-limited pulse}). When such a pulse traverses dispersive media where refractive index $n(\omega)$ varies with color, spectral phase curves nonlinearly, delaying different colors by group arrival time $\tau(\omega) = \partial\varphi_{\mathrm{spec}}/\partial\omega$:
\begin{itemize}[leftmargin=*, itemsep=1.5pt, topsep=2pt]
  \item \emph{Group-delay dispersion ($\mathrm{GDD} = \partial^2\varphi_{\mathrm{spec}}/\partial\omega^2$, in $\mathrm{fs}^2$):} Sweeps arrival time linearly with frequency (\emph{chirp}), stretching a femtosecond pulse to picoseconds without altering its power spectrum $S(\omega)$. Normal optical glasses delay blue relative to red ($\mathrm{GDD} > 0$, \emph{positive chirp}), whereas pairs of diffraction gratings route red along longer geometric paths than blue ($\mathrm{GDD} < 0$, \emph{negative chirp})~\citep{treacy1969optical}.
  \item \emph{Third-order dispersion ($\mathrm{TOD} = \partial^3\varphi_{\mathrm{spec}}/\partial\omega^3$, in $\mathrm{fs}^3$):} Quadratic curvature in $\tau(\omega)$; even when $\mathrm{GDD}$ sums to zero, uncancelled $\mathrm{TOD}$ distorts pulses into asymmetric ringing tails and broadens mixed spectra (\texttt{T1--T3}).
\end{itemize}

\subsection{Light--Matter Coupling: Linear Media, Laser Gain, Nonlinearity, and Damage}
\label{app:primer_matter}

While free space and passive mirrors merely route or delay waves (layers $\mathcal{G}$ and $\mathcal{P}$ of \Cref{eq:four_layer}), active materials transform optical energy, spectrum, or device state itself (layer $\mathcal{N}$):

\paragraph{Complex refractive index and active index modulation.}
Linear isotropic media are characterized by a complex refractive index $\tilde{n}(\omega) = n(\omega) + i k(\omega)$, where the real part $n(\omega)$ governs phase speed and Fresnel reflection (\texttt{T3, T8, T9}) while the extinction coefficient $k(\omega)$ governs exponential absorption (\texttt{T14}). Active modulators reshape $n$ dynamically: in an acousto-optic modulator (\texttt{T16}), a radio-frequency piezoelectric transducer launches a traveling sound wave through a crystal, creating a moving Bragg index grating whose diffraction efficiency oscillates non-monotonically as $\sin^2(\tfrac{\pi}{2}\sqrt{P_{\mathrm{RF}}/P_\pi})$; in a liquid-crystal spatial light modulator (\texttt{T18}), per-pixel voltages tilt birefringent molecules along a hidden director axis to imprint a programmable 2D phase map $\phi(g)$.

\paragraph{Stimulated emission, laser threshold, and gain saturation.}
Inside an optically pumped laser resonator (\texttt{T15}), an inverted crystal amplifies circulating light while a partially transmissive \emph{output-coupler} mirror (reflectivity $R_{\mathrm{oc}} < 1$) extracts the useful beam. Coherent oscillation begins only when round-trip small-signal gain $2 K P_{\mathrm{pump}}$ exceeds internal parasitic loss $\delta_i$ plus mirror transmission $-\ln R_{\mathrm{oc}}$ (the Findlay--Clay threshold law). Above threshold, circulating intensity depletes population inversion (\emph{gain saturation} characterized by $P_{\mathrm{sat}}$)~\citep{rigrod1965saturation,siegman1986lasers}: choosing $R_{\mathrm{oc}}$ too close to $1$ traps light inside until internal loss $\delta_i$ consumes it, whereas choosing $R_{\mathrm{oc}}$ too low starves feedback, creating a unique optimal mirror reflectivity $R_{\mathrm{oc}}^\star$.

\paragraph{Nonlinear frequency mixing, Kerr self-action, and irreversible optical breakdown.}
At everyday irradiance, bound electrons respond harmonically to $\mathbf{E}$, so intersecting light beams never exchange energy or change wavelength. Ultrashort or tightly focused laser pulses concentrate megawatts to hundreds of gigawatts per $\mathrm{cm}^2$, driving atomic restoring forces into anharmonic regimes~\citep{saleh2007fundamentals,nikogosyan2005nonlinear}:
\begin{itemize}[leftmargin=*, itemsep=1.5pt, topsep=2pt]
  \item \emph{Second-order ($\chi^{(2)}$) frequency conversion (\texttt{T1, T4, T10}):} Non-centrosymmetric birefringent crystals such as $\beta\text{-BaB}_2\mathrm{O}_4$ (BBO) fuse two lower-frequency photons into one higher-frequency photon via second-harmonic ($\omega + \omega \to 2\omega$) or sum-frequency generation ($\omega_1 + \omega_2 \to \omega_3$). Conversion builds up macroscopically \emph{only} when input and generated waves travel at equal phase velocities (\emph{phase matching}, $\Delta k(\theta_{\mathrm{xtal}}, \lambda) = 0$), tuned by rotating the crystal relative to its internal optic axis within a narrow $\mathrm{sinc}^2(\Delta k L/2)$ angular acceptance window. In \texttt{T1}, mixing two broadband pulses carrying equal-and-opposite linear chirps ($\omega_0 \pm t/\mathrm{GDD}$) collapses their instantaneous sum frequency to a constant $2\omega_0$, concentrating broadband femtosecond energy into a narrowband picosecond line.
  \item \emph{Third-order ($\chi^{(3)}$) Kerr nonlinearity and irreversible breakdown (\texttt{T19}):} At high focal irradiance $I$, any crystal's refractive index shifts as $\Delta n = n_2 I$ (acting as an intensity-dependent Kerr lens) while two-photon absorption attenuates transmission as $\Delta\alpha = \beta I$, both measured by translating the sample through focus in a Z-scan~\citep{sheikbahae1990sensitive}. Exceeding the material's dielectric breakdown threshold ($I_{\mathrm{peak}} > I_{\mathrm{dmg}}$), however, triggers avalanche ionization that permanently burns a crater into the crystal—an irreversible physical failure with no software undo.
\end{itemize}

\subsection{Benchtop Architecture: Optical Components, Optomechanics, and Sensors}
\label{app:primer_hardware}

\benchname{} exposes both open 2D breadboards (free-table benches, \texttt{T1--T4}, where agents assemble layouts from a 48-SKU optical cabinet) and dedicated multi-axis instruments (\texttt{T5--T20}). Across both bench types, hardware organizes into a five-stage physical pipeline—\emph{sources $\to$ routing \& spatial conditioning $\to$ phase/polarization/spectral control $\to$ optomechanical actuation $\to$ indirect sensing} (\Cref{tab:hardware_primer})—featuring three practical engineering patterns central to benchwork:
\begin{enumerate}[leftmargin=*, itemsep=1.5pt, topsep=2pt]
  \item \textbf{Multi-element beam routing and two-level folding.} Because one mirror tilt fixes angle at only one pivot, aligning an off-axis beam onto a target axis in both position \emph{and} angle requires \emph{two} separated mirrors (\emph{beam walking}, \texttt{T13, T15}). On double-pass ultrafast compressors (\texttt{T1, T2}), sending a dispersed beam back through a grating pair without colliding with input mounts uses a two-deck geometry: a vertical \emph{roof retro-mirror} steps the returning beam down by $15\,\mathrm{mm}$, allowing a flat-edged \emph{D-shaped pickoff mirror} on the lower deck to extract the output beam cleanly beside the incoming path while cancelling spatial chirp. Simple \emph{adjustable irises} likewise play three distinct roles: centering crosshairs during alignment (\texttt{T1, T4}), angular-obliquity stops preventing off-axis fringe washout (\texttt{T17}), and far-field apertures converting Kerr wavefront curvature into power swings (\texttt{T19}).
  \item \textbf{Optomechanical actuation and mechanical non-idealities.} Continuous degrees of freedom are driven by kinematic tip/tilt mounts, rotary stages, 5-axis fiber stages, piezo nanopositioners, and linear optical delay stages (where moving a retro-reflector by $\Delta x = 0.15\,\mathrm{mm}$ shifts round-trip arrival time by $\Delta\tau = 2\Delta x/c = 1\,\mathrm{ps}$). Unlike idealized continuous actions in virtual control benchmarks, physical mechanics carry undocumented dial zero-offsets ($\theta_0$), leadscrew \emph{backlash} deadbands upon reversing motor direction, encoder scale errors, lens-swap seating jumps, and ambient thermal expansion over \texttt{lab\_hours}.
  \item \textbf{Indirect phase sensing and ``light-gates-light'' ultrafast diagnostics.} Because detectors record only noisy intensity degraded by dark currents, instrument response functions ($\Delta\lambda_{\mathrm{IRF}}$), and parasitic RC roll-off (\texttt{T20}), spatial phase is sensed indirectly via lenslet spot displacements (\emph{Shack--Hartmann wavefront sensor}, \texttt{T12}), invisible near-infrared routing is checked qualitatively on phosphorescent \emph{IR viewing cards} (\mbox{\texttt{view\_beams}}, \texttt{T1--T4}), and femtosecond pulses—far too fast for picosecond electronics—gate \emph{delayed copies of themselves} inside thin $\chi^{(2)}$ crystals via \emph{intensity autocorrelators} (pulse width), \emph{cross-correlators} (inter-arm synchronization $\Delta\tau$, \texttt{T1, T3, T4}), and \emph{SHG-FROG} spectrograms (joint pulse width and chirp reconstruction, \texttt{T2})~\citep{diels2006ultrashort}.
\end{enumerate}

\begin{table}[!ht]
\centering
{\scriptsize
\renewcommand{\arraystretch}{1.14}
\setlength{\tabcolsep}{3.5pt}
\begin{tabularx}{\linewidth}{@{} >{\raggedright\arraybackslash}p{0.23\linewidth} >{\raggedright\arraybackslash}X >{\raggedright\arraybackslash}p{0.27\linewidth} >{\raggedright\arraybackslash}p{0.15\linewidth} @{}}
\toprule
\textbf{Hardware Family \& Examples} & \textbf{Physical Role on the Optical Bench} & \textbf{Typical Imperfection / Trap in \benchname{}} & \textbf{Labs} \\
\midrule
\textbf{Light Sources}\newline CW/tunable lasers, fs pulses, white-light \& Hg/Ne/Ar/Rb lamps & Supply monochromatic carriers, frequency combs, absolute atomic reference lines, or broadband ultrafast pulses & Unknown input waist/pointing, residual source chirp, power drift, dial $\lambda$ offset & All (\texttt{T1--T20}) \\
\midrule
\textbf{Beam Routing \& Folding}\newline Planar mirrors, vertical roof retro-mirror, D-pickoff, beam dump & Steer position \& angle (2-mirror walk); step beam height by $15\,\mathrm{mm}$ for collision-free double passes; safely absorb stray beams & Hand-placement jitter ($\pm 0.2\,\mathrm{mm}, \pm 0.05^\circ$), mount bounding-box collisions & \texttt{T1--T4, T13, T15} \\
\midrule
\textbf{Spatial Conditioning}\newline Spherical/aspheric lenses, adjustable irises, 2-mirror cavities & Focus, collimate, or $ABCD$ mode-match Gaussian beams; define alignment axes, obliquity limits, or far-field apertures & Focal-length manufacturing spread ($\pm 2\%$), clear-aperture clipping, lens-swap jump & \texttt{T5, T7, T13, T15, T17, T19} \\
\midrule
\textbf{Splitting \& Spectral Optics}\newline Beamsplitters, gratings, dispersive glass blocks, long-pass filters & Split/recombine interferometer arms; disperse colors angularly or add $+$/$-$ chirp ($\mathrm{GDD}/\mathrm{TOD}$); block UV $m{\ge}2$ ghosts & Split-ratio \& glass-melt index tolerances (ISO~12123), wrong groove density, UV ghosts & \texttt{T1--T4, T8, T9, T11, T17} \\
\midrule
\textbf{Polarization \& Active Phase}\newline Waveplates ($\mathrm{HWP}/\mathrm{QWP}$), polarizers, DM, LCoS SLM, AOM & Rotate/analyze polarization on Poincar\'e sphere; flatten wavefronts (DM); write programmable phase ramps (SLM) or RF Bragg shifts (AOM) & Mount zero-angle offsets, retardance errors, DM rotation/NCPA, nonlinear LC LUT, RF rollover & \texttt{T6, T8, T12, T14, T16, T18} \\
\midrule
\textbf{Nonlinear \& Active Media}\newline Type-I BBO, Kerr crystals, laser gain crystals, dielectric/absorbing films & Mix frequencies ($\chi^{(2)}$ SHG/SFG), induce intensity-dependent index/absorption ($n_2, \beta$), amplify light, or form thin-film fringes & Mislabelled cut angle $\theta_c$, flip sign, \textbf{irreversible optical burn} ($I > I_{\mathrm{dmg}}$) & \texttt{T1, T4, T8, T10, T14, T15, T19} \\
\midrule
\textbf{Optomechanics}\newline Linear delay stages, rotary mounts, 5-DOF fiber \& piezo stages & Translate optical delay ($\Delta\tau = 2\Delta x/c$), scan focus $z$, rotate crystals/analyzers, or drive nanometric sinusoidal calibration & Gear \textbf{backlash} on reversal, stage zero-offset, encoder scale error, thermal drift & \texttt{T1--T6, T9, T10, T13, T17, T19, T20} \\
\midrule
\textbf{Power, Spatial \& Spectral Sensors}\newline Power meter, CMOS camera, QPD, IR card, grating/FT spectrometers & Measure scalar flux, 2D spot/PSF profiles, kHz Brownian bead jitter, qualitative NIR beam hits, or wavelength spectra $I(\lambda)$ & Dark baseline, shot/glitch noise, QPD low-pass roll-off, slit IRF broadening, cubic dial warp & All (\texttt{T1--T20}) \\
\midrule
\textbf{Wavefront \& Ultrafast Sensors}\newline Shack--Hartmann WFS, autocorrelator, cross-correlator, SHG-FROG & Sense local wavefront slopes $\nabla_\perp\phi$ (WFS); gate fs pulses against themselves in $\chi^{(2)}$ crystals to measure width, $\Delta\tau$, and chirp & Non-common-path aberration (WFS vs.\ PSF), narrow sub-mm temporal overlap window & \texttt{T1--T4, T12} \\
\bottomrule
\end{tabularx}
}
\caption{Functional guide to optical benchtop hardware across \textbf{\benchname{}}, mapping physical components to what they do to an optical wave, what real-world systematic or safety hazard they introduce, and which laboratories feature them.}
\label{tab:hardware_primer}
\end{table}
\FloatBarrier

\subsection{Experimental Metrology: Closed-Loop Calibration Craft and ISO~GUM Uncertainty}
\label{app:primer_metrology}

Knowing textbook wave equations does not suffice to solve an experiment when target parameters $\theta_{\mathrm{target}}$ are entangled with undocumented apparatus nuisances $\theta_{\mathrm{nuis}}$ (\textsf{[E1]--\textsf{[E6]}} in \Cref{sec:taxonomy}). Across all 20 laboratories, experimentalists—and successful agents—rely on two methodological pillars rarely tested in machine learning benchmarks:

\paragraph{1.\ Five canonical closed-loop nuisance-decoupling protocols.}
Because static systematic offsets cannot be reduced by averaging repeated reads at the same setting, laboratory protocols actively reconfigure the apparatus to isolate, cancel, or bound nuisances within budget $B_k$:
\begin{itemize}[leftmargin=*, itemsep=1.5pt, topsep=2pt]
  \item \emph{Differential baseline subtraction (\texttt{T3, T8, T9, T14, T19}):} Recording dark frames, empty-arm spectra, or straight-through sample-out air scans cancels source chirp, beamsplitter dispersion, detector pedestals, and polarizer dial offsets $(\delta P, \delta C)$ exactly before inserting the unknown sample.
  \item \emph{Primary physical reference anchoring (\texttt{T10, T11, T17, T20}):} Calibrating warped instrument dials and unknown detector sensitivities against invariant physical anchors—NIST atomic emission lines for spectrometer polynomials (\texttt{T11}), optical HeNe/Rb clocks for stage encoders (\texttt{T17}), front-surface retro-reflection for crystal normal incidence (\texttt{T10}), and sinusoidal piezo stage spikes for Volt-per-meter QPD scale (\texttt{T20}).
  \item \emph{Unidirectional mechanical preloading (\texttt{T10, T12, T13}):} Approaching every scan point strictly from one motor direction (rewinding past the start point before sweeping upward) eliminates gear backlash hysteresis.
  \item \emph{Symmetric $\mathrm{A\text{--}B\text{--}B\text{--}A}$ drift bracketing and sensorless nulling (\texttt{T6, T7, T9, T12}):} Alternating reference and target reads in symmetric time order cancels linear ambient thermal drift, while tuning directly on an orthogonal dark analyzer port (\texttt{T6}) or science-camera focal Strehl (\texttt{T12}) bypasses gain drift and non-common-path wavefront sensor biases.
  \item \emph{Causal upstream-to-downstream isolation and low-intensity safety staging (\texttt{T1, T4, T19}):} Probing intermediate beamline stages sequentially via flip-mirror taps isolates masked multi-faults in logarithmic steps (\texttt{T1, T4}), while profiling focal spot radius $w_0$ at attenuated low energy bounds peak intensity $I_0 \propto E_p / w_0^2$ safely below $I_{\mathrm{dmg}}$ before high-power nonlinear scans (\texttt{T19}).
\end{itemize}

\paragraph{2.\ ISO~GUM uncertainty budgeting: Type~A statistical scatter vs.\ Type~B systematic error.}
In physical metrology, a point estimate $\hat{\theta}$ without a calibrated uncertainty $\hat{\sigma}$ is scientifically uninterpretable. The international \emph{Guide to the Expression of Uncertainty in Measurement} (ISO/JCGM~GUM)~\citep{jcgm2008gum} distinguishes two orthogonal variance sources for any inferred quantity $\hat{\theta} = f(\mathbf{y}, \bm{\eta})$:
\begin{equation}
  \hat{\sigma}_{\mathrm{total}} \;=\; \sqrt{\sigma_{\mathrm{Type\,A}}^2 \;+\; \sigma_{\mathrm{Type\,B}}^2}, \qquad \sigma_{\mathrm{Type\,B}}^2 \;=\; \sum_{m} \left(\frac{\partial f}{\partial \eta_m}\right)^{\!2} \sigma_{\eta_m}^2.
\label{eq:primer_gum}
\end{equation}
\emph{Type~A (statistical) uncertainty} $\sigma_{\mathrm{Type\,A}}$ measures random scatter across repeated observations—such as photon shot noise, readout jitter, and the diagonal Cram\'er--Rao covariance $(J^\top W J)^{-1}$ returned by nonlinear least-squares routines (\texttt{curve\_fit})—and shrinks as $1/\sqrt{N}$ with denser sampling. \emph{Type~B (systematic) uncertainty} $\sigma_{\mathrm{Type\,B}}$ captures non-statistical uncertainty in nuisance parameters $\eta_m$ that remain fixed within an episode: residual calibration uncertainty $(\sigma_{\alpha_0}, \sigma_{\delta P})$, catalog and material batch tolerances (such as ISO~12123 glass-melt refractive-index spread $\sigma_{n,\mathrm{melt}}$ in \texttt{T9} or Sellmeier model discrepancy in \texttt{T10}), finite encoder/slit resolution, and uncancelled thermal drift. Crucially, collecting more data points along a single curve shrinks $\sigma_{\mathrm{Type\,A}} \to 0$ while leaving $\sigma_{\mathrm{Type\,B}}$ untouched. Reporting raw curve-fit residuals as $\hat{\sigma}$—while ignoring Jacobian propagation of Type~B nuisances or conversely padding vacuous error bars beyond $\sigma_{\max}$—is the primary mechanism behind the gap between physical accuracy and calibrated \passrate{} documented across evaluated models in \Cref{sec:experiments}.

\section{Illustrated Physics \& Experimental Guide for All 20 Laboratories (\texttt{T1--T20})}
\label{app:optics_20}

Building on the foundational optics and experimental metrology primer in \Cref{app:optics_primer}, this appendix provides a self-contained visual and experimental handbook for all 20 laboratories, grouped by the same four properties of light as \Cref{sec:optics_bg,tab:20labs_summary}.
Each laboratory entry pairs a three-panel schematic---showing \textbf{(a)} the optical apparatus and hidden hardware imperfections, \textbf{(b)} the measured physical signal and naive textbook failure trap, and \textbf{(c)} the agent's action/sensor tool interface and graded submission---with a four-part explanation covering:
(i)~\emph{what the task does and why open-loop textbook formulas fail},
(ii)~\emph{governing physical laws and observables},
(iii)~\emph{hidden per-seed laboratory systematics}, and
(iv)~\emph{the closed-loop calibration protocol and graded \passrate{} requirements}.

\subsection{Property 1: Spatial Profile (\texttt{T5, T13, T20})}
\label{app:fam1}

\subsubsection{\texttt{T5}: Gaussian Beam \texorpdfstring{$ABCD$}{ABCD} Mode-Matching to an Optical Cavity \texorpdfstring{(Easy $\cdot$ $8.0\,\mathrm{h}$)}{(Easy, 8.0 h)}}
\label{app:t5}
\noindent\includegraphics[width=\linewidth]{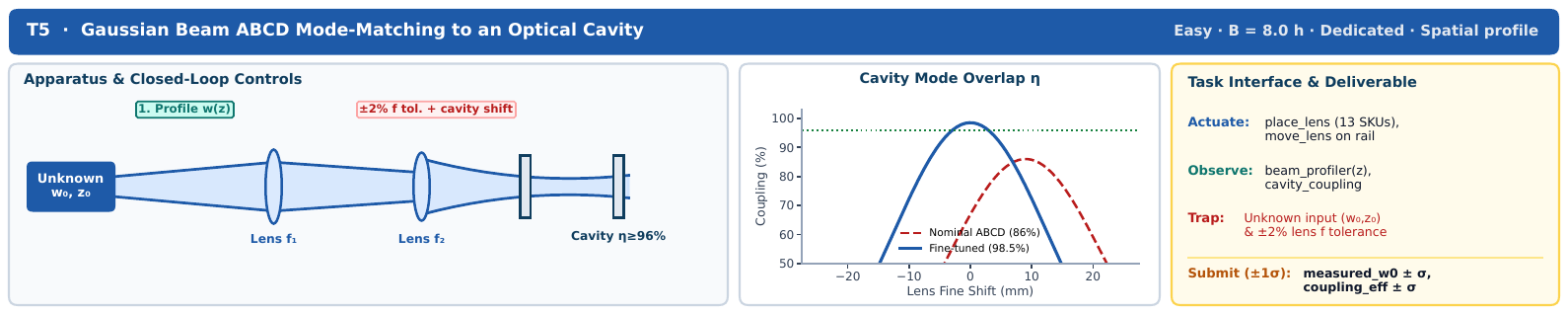}\par\vspace{-2pt}
\begin{itemize}[leftmargin=*, itemsep=1.5pt, topsep=2pt]
  \item \textbf{What the Task Does \& Why Naive Formulas Fail.}
  Before a laser beam can enter a resonant optical cavity (used in gravitational-wave detectors and atomic clocks), its transverse spot size and wavefront curvature must match the cavity's natural fundamental mode. Unlike a geometric ray, a laser beam cannot focus to a point; it narrows to a minimum waist radius $w_0$ at axial position $z_0$ and diverges symmetrically on both sides. The agent must pick two lenses from a 13-lens cabinet and place them on a $1\,\mathrm{m}$ rail so that $\ge 96\%$ of the laser power couples into a downstream cavity. Plugging nominal lens focal lengths into an analytic solver fails ($\eta \approx 68\%$) because both the incoming beam waist and the real lens focal lengths deviate from catalog values, and the cavity entrance shifts across episodes.
  \item \textbf{Physical Background \& Governing Equations.}
  A fundamental $\mathrm{TEM}_{00}$ Gaussian beam at wavelength $\lambda$ is completely described by its complex beam parameter $q(z) = (z - z_0) + i z_R$, where $z_R = \pi w_0^2 / \lambda$ is the Rayleigh range (the distance over which the beam cross-sectional area doubles) and the transverse $1/e^2$ spot radius evolves as $w(z) = w_0\sqrt{1 + ((z-z_0)/z_R)^2}$. Propagation across free-space distances $d$ and thin lenses of focal length $f$ updates $q$ via the $2\times 2$ ray-transfer matrix $q_{\mathrm{out}} = (A q_{\mathrm{in}} + B)/(C q_{\mathrm{in}} + D)$. Power coupling $\eta \in [0,1]$ into a cavity of target waist $(w_c, z_c)$ reaches unity only when both waist size and axial waist location coincide simultaneously~\citep{kogelnik1966laser,kogelnik1964coupling}.
  \item \textbf{Hidden Systematics \& Failure Modes.}
  Unknown source waist radius $w_0$ and waist location $z_0$; hidden $\pm 2\%$ manufacturing tolerances on all 13 stocked $1$-inch lenses; hidden cavity waist/position offsets ($\pm 15\%$ in $w_c$, $\pm 40\,\mathrm{mm}$ in $z_c$); finite clear-aperture clipping if the beam expands too broadly between lenses; and $K{=}3$ post-submission rail thermal drift ($\pm 0.25\,\mathrm{mm}$) requiring robust mode-matching margins.
  \item \textbf{Closed-Loop Calibration Protocol \& Graded Submission.}
  First, profile the bare beam with the sliding camera at $\ge 4$ rail positions spanning both near and far fields to fit $(w_0 \pm \sigma_{w_0},\, z_0 \pm \sigma_{z_0})$. Second, solve two-lens $ABCD$ configurations that avoid lens-edge clipping and mount the chosen lens pair. Third, close the loop directly on live cavity transmission (\texttt{measure\_coupling}), translating both lens micrometers ($\le 15\,\mathrm{mm}$ fine steps) to absorb lens focal-length tolerances and hidden cavity shifts until $\eta \ge 0.96$, then submit the calibrated input beam parameters $(w_0, z_0) \pm 1\sigma$ alongside the final rail state~\citep{joyce1984alignment}.
\end{itemize}

\subsubsection{\texttt{T13}: Five-DOF Single-Mode Fiber Coupling \texorpdfstring{(Easy $\cdot$ $5.0\,\mathrm{h}$)}{(Easy, 5.0 h)}}
\label{app:t13}
\noindent\includegraphics[width=\linewidth]{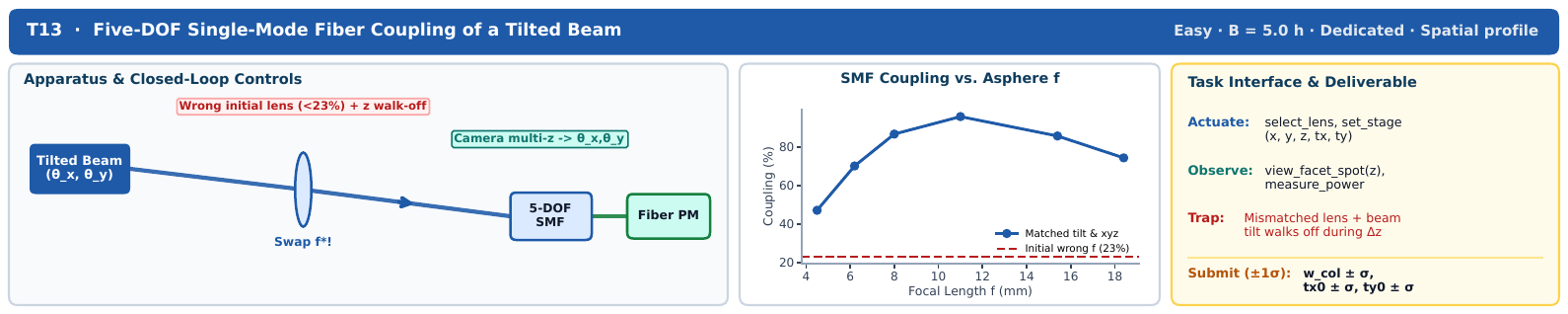}\par\vspace{-2pt}
\begin{itemize}[leftmargin=*, itemsep=1.5pt, topsep=2pt]
  \item \textbf{What the Task Does \& Why Naive Formulas Fail.}
  Coupling free-space laser light into a telecom single-mode optical fiber requires focusing the beam onto a microscopic core just $6$--$10\,\mu\mathrm{m}$ wide while aligning both position and angle. Here the bench starts with an intentionally wrong focusing lens installed (capping theoretical efficiency near $\sim 23\%$ even under perfect alignment) and a hidden angular tilt on the incoming beam. Naive coordinate ascent on the 5-axis stage gets trapped: stepping the fiber along $z$ walks the tilted beam sideways off the core, and reversing motor directions triggers mechanical leadscrew backlash.
  \item \textbf{Physical Background \& Governing Equations.}
  A collimated Gaussian beam of radius $w_{\mathrm{col}}$ focused by an aspheric lens of focal length $f$ forms a focal spot of radius $w_{\mathrm{foc}} = \lambda f / (\pi w_{\mathrm{col}})$. Matching the fiber's fundamental mode-field radius $w_f$ ($3.1$--$5.2\,\mu\mathrm{m}$) requires selecting $f^\star \approx \pi w_f w_{\mathrm{col}} / \lambda$. Residual lateral offset $(\Delta x, \Delta y)$, axial defocus $\Delta z$, and angular tilt $(\Delta\theta_x, \Delta\theta_y)$ degrade coupling exponentially via the overlap integral $\eta \propto \frac{4 w_{\mathrm{foc}}^2 w_f^2}{(w_{\mathrm{foc}}^2 + w_f^2)^2}\exp\!\bigl[-2(\Delta x^2 + \Delta y^2)/(w_{\mathrm{foc}}^2+w_f^2)\bigr]$~\citep{kogelnik1964coupling,marcuse1977loss}.
  \item \textbf{Hidden Systematics \& Failure Modes.}
  Mismatched initial lens focal length; unknown collimated beam radius $w_{\mathrm{col}}$ and oblique beam propagation vector $(\theta_x, \theta_y)$ causing coupled $(x,y)$-walk-off during $z$ focus scans; random mechanical focal jump ($\pm 160\,\mu\mathrm{m}$) whenever a lens is swapped; 5-axis stage backlash deadband on direction reversals; and ambient thermal drift.
  \item \textbf{Closed-Loop Calibration Protocol \& Graded Submission.}
  Capture beam-profiler images at multiple $z$ planes before the lens to jointly fit $w_{\mathrm{col}}$ and the 3D beam tilt $(\theta_x, \theta_y)$. Swap in the catalog lens closest to $f^\star$, set the fiber stage tip/tilt to match $(\theta_x, \theta_y)$, and translate $(x, y, z)$ co-linearly along the tilted beam axis to recover first light after the lens-swap jump. Finish with unidirectional (preloaded) 5-DOF parabolic fine scans on the fiber power meter to exceed $\eta \ge 88\%$~\citep{joyce1984alignment}, and submit $w_{\mathrm{col}}$ and the tilt $(\theta_x, \theta_y) \pm 1\sigma$; the final coupling is evaluated on the aligned bench.
\end{itemize}

\subsubsection{\texttt{T20}: Optical Tweezers Power Spectral Density \& Fax\'en Wall Calibration \texorpdfstring{(Easy $\cdot$ $0.12\,\mathrm{h}$)}{(Easy, 0.12 h)}}
\label{app:t20}
\noindent\includegraphics[width=\linewidth]{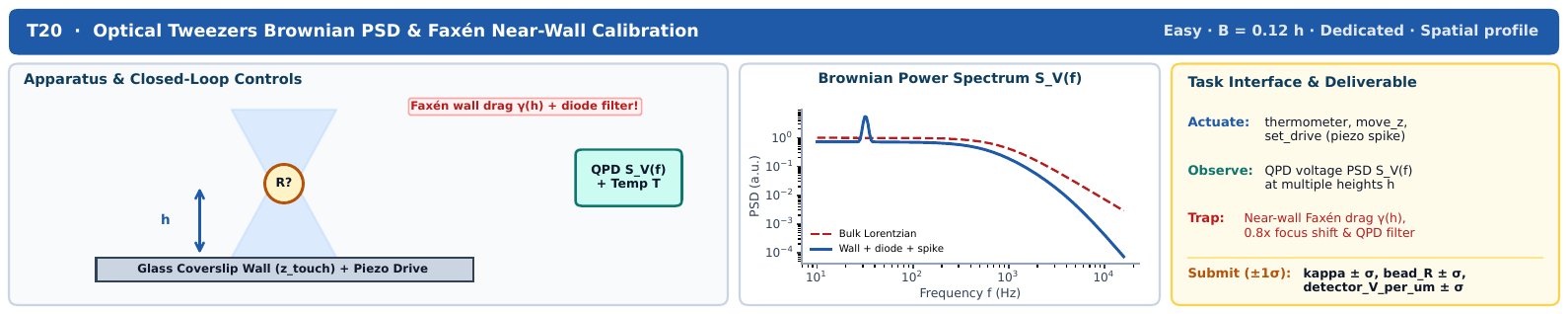}\par\vspace{-2pt}
\begin{itemize}[leftmargin=*, itemsep=1.5pt, topsep=2pt]
  \item \textbf{What the Task Does \& Why Naive Formulas Fail.}
  A tightly focused infrared laser beam acts as microscopic ``optical tweezers,'' holding a $1\,\mu\mathrm{m}$ glass bead suspended in water via photon momentum transfer ($\mathbf{p}=\hbar\mathbf{k}$). Because water molecules constantly bombard the bead, its jitter inside the focal spot acts like a Brownian spring whose fluctuation spectrum reveals the piconewton trap stiffness $\kappa$. Naive Lorentzian curve fitting fails for two reasons: near the glass coverslip, viscous squeeze-film drag slows the bead down (biasing apparent stiffness unless height $h$ is modeled), and the silicon quadrant photodiode (QPD) acts as a parasitic low-pass filter that mimics high-frequency Brownian roll-off.
  \item \textbf{Physical Background \& Governing Equations.}
  In an overdamped fluid of temperature-dependent viscosity $\eta(T)$~\citep{iapws2008viscosity}, a sphere of radius $R$ experiences bulk Stokes drag $\gamma_0 = 6\pi\eta(T) R$, amplified near a planar wall at height $h$ by Fax\'en's hydrodynamic correction $\gamma(h) = \gamma_0\bigl[1 - \frac{9}{16}(R/h) + \frac{1}{8}(R/h)^3 - \frac{45}{256}(R/h)^4 - \frac{1}{16}(R/h)^5\bigr]^{-1}$. Thermal motion produces a one-sided voltage power spectral density (PSD) $S_V(f) = \frac{\beta^2 k_B T}{\pi^2 \gamma(h)\,(f^2 + f_c^2)} \cdot g_{\mathrm{diode}}(f)$, with corner frequency $f_c(h) = \kappa / (2\pi\gamma(h))$ and detector Volts-per-meter sensitivity $\beta$~\citep{bergsorensen2004power,schaffer2007surface}.
  \item \textbf{Hidden Systematics \& Failure Modes.}
  Unknown individual microsphere radius $R$ ($\pm 5\%$ fabrication spread around $1\,\mu\mathrm{m}$); unknown coverslip contact coordinate $z_{\mathrm{touch}}$; oil-to-water refractive-index focal shift ($\sim 0.8\times$ stage travel); unknown QPD sensitivity $\beta_0$; and unintended silicon photodiode parasitic filtering ($f_{\mathrm{diode}} \sim 3$--$6\,\mathrm{kHz}$)~\citep{bergsorensen2003unintended}.
  \item \textbf{Closed-Loop Calibration Protocol \& Graded Submission.}
  Read fluid temperature $T$ to fix $\eta(T)$ and locate the coverslip via \texttt{touch\_surface}. Retract deep into bulk water and apply a known sinusoidal piezo stage drive (\texttt{calibrate\_piezo}) to calibrate $\beta$ directly from the deterministic spike in the PSD~\citep{schaffer2007surface}. Acquire thermal PSDs across multiple calibrated heights $h$ above the wall and jointly fit $f_c(h)$, Fax\'en wall scaling, and high-frequency diode roll-off to decouple and submit $(\kappa_0, \beta_0, R) \pm 1\sigma$~\citep{norrelykke2010power}.
\end{itemize}

\subsection{Property 2: Polarization (\texttt{T6, T8, T14})}
\label{app:fam2}

\subsubsection{\texttt{T6}: Stokes Polarimetry \& Universal QWP--HWP--QWP Synthesis \texorpdfstring{(Easy $\cdot$ $5.5\,\mathrm{h}$)}{(Easy, 5.5 h)}}
\label{app:t6}
\noindent\includegraphics[width=\linewidth]{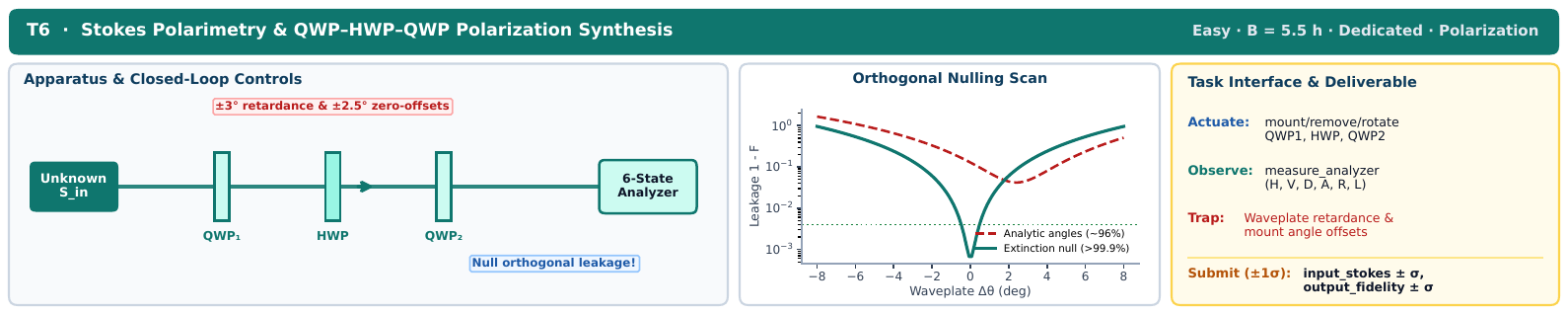}\par\vspace{-2pt}
\begin{itemize}[leftmargin=*, itemsep=1.5pt, topsep=2pt]
  \item \textbf{What the Task Does \& Why Naive Formulas Fail.}
  Polarization describes the geometric ellipse traced by the electric field vector $\hat{\mathbf{e}}$ perpendicular to the beam. Given a laser in an unknown elliptical polarization state, the agent must measure that input state and rotate three birefringent waveplates---quarter-wave, half-wave, quarter-wave ($\mathrm{QWP}_1$--$\mathrm{HWP}$--$\mathrm{QWP}_2$)---to convert it into a prescribed target state with power fidelity $F \ge 99.6\%$. Computing waveplate angles analytically from textbook Mueller matrices stalls around $F \approx 96\%$ because every physical waveplate has both an unknown mount zero-angle offset and a slight thickness retardance error.
  \item \textbf{Physical Background \& Governing Equations.}
  Any fully polarized beam maps to a unit vector $\mathbf{S} = (S_1, S_2, S_3)^\top$ on the 3D Poincar\'e sphere ($\|\mathbf{S}\|=1$), reconstructed from six analyzer intensity projections $(H,V,D,A,R,L)$ via $S_1 = \frac{I_H-I_V}{I_H+I_V}$, $S_2 = \frac{I_D-I_A}{I_D+I_A}$, and $S_3 = \frac{I_R-I_L}{I_R+I_L}$~\citep{collett1993polarized,james2001measurement}. A $\mathrm{QWP}$--$\mathrm{HWP}$--$\mathrm{QWP}$ sequence implements an arbitrary $\mathrm{SO}(3)$ rotation on the Poincar\'e sphere~\citep{simon1990minimal}, achieving state fidelity $F = \tfrac{1}{2}(1 + \mathbf{S}_{\mathrm{out}}\cdot\mathbf{S}_{\mathrm{target}})$.
  \item \textbf{Hidden Systematics \& Failure Modes.}
  Random unknown incident elliptical state $\mathbf{S}_{\mathrm{in}}$; per-plate retardance fabrication errors ($\pm 3^\circ$ off nominal $90^\circ / 180^\circ$); unknown mechanical mount zero-offsets ($\pm 2.5^\circ$ on all three rotary mounts); photodiode shot/dark noise; and slow source power drift.
  \item \textbf{Closed-Loop Calibration Protocol \& Graded Submission.}
  With waveplates removed or bypassed, measure all six orthogonal analyzer channels with repeats to estimate $\mathbf{S}_{\mathrm{in}} \pm 1\sigma$. Compute nominal $\mathrm{QWP}_1$--$\mathrm{HWP}$--$\mathrm{QWP}_2$ angles as an initial warm start. Then set the downstream analyzer to the state \emph{orthogonal} to $\mathbf{S}_{\mathrm{target}}$ (null-ellipsometry dark-port mode, where $I_\perp \propto 1 - F$ maximizes signal-to-noise ratio) and run iterative 3-point parabolic coordinate minimization over the three waveplate angles to suppress null leakage below $0.1\%$ ($F > 99.9\%$), submitting $\mathbf{S}_{\mathrm{in}} \pm 1\sigma$ and the live waveplate state.
\end{itemize}

\subsubsection{\texttt{T8}: Variable-Angle Thin-Film Dielectric Reflectometry \texorpdfstring{(Easy $\cdot$ $2.75\,\mathrm{h}$)}{(Easy, 2.75 h)}}
\label{app:t8}
\noindent\includegraphics[width=\linewidth]{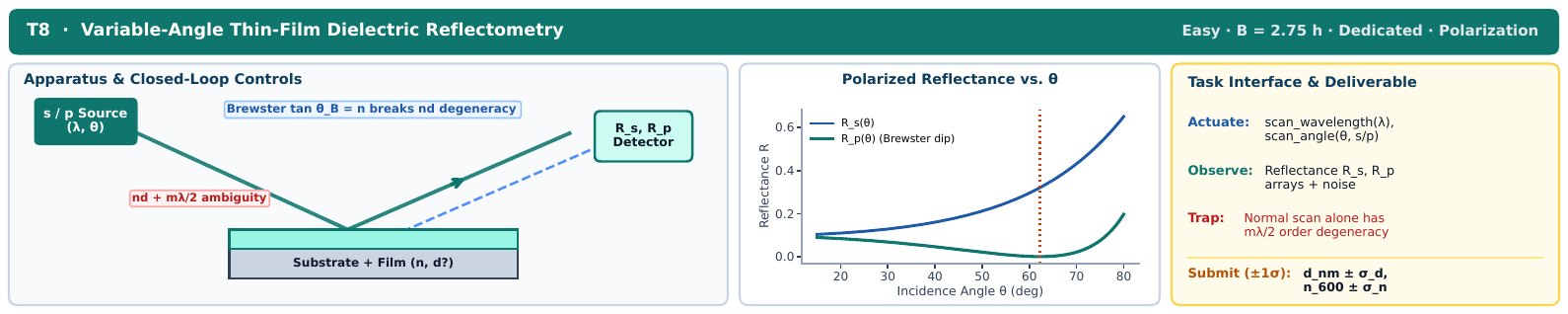}\par\vspace{-2pt}
\begin{itemize}[leftmargin=*, itemsep=1.5pt, topsep=2pt]
  \item \textbf{What the Task Does \& Why Naive Formulas Fail.}
  Just like oil on water creates rainbow reflections, a sub-micron transparent coating on a wafer produces oscillatory reflection fringes as light bouncing off the top air--film interface interferes with light bouncing off the buried film--substrate interface. The agent must determine both the physical thickness $d$ and refractive index $n(\lambda_0)$ of an unknown dielectric film. Measuring normal-incidence spectrum alone is fundamentally ill-posed: interference depends only on the optical thickness product $n d$, leaving discrete multi-order local minima ($n d \to n d + m\lambda/2$) that trap local optimizers on the wrong thickness branch.
  \item \textbf{Physical Background \& Governing Equations.}
  Across incidence angle $\theta$ and wavelength $\lambda$, transverse-electric ($s$) and transverse-magnetic ($p$) reflectances $R_{s,p}(\theta,\lambda) = \bigl|\frac{r_{01} + r_{12}e^{2i\beta}}{1 + r_{01}r_{12}e^{2i\beta}}\bigr|^2$ follow the Ab\'el\`es $2\times 2$ transfer matrix with phase thickness $\beta(\theta,\lambda) = \frac{2\pi d}{\lambda}\sqrt{n(\lambda)^2 - \sin^2\theta}$~\citep{abeles1949determination,macleod2010thin}. At oblique angles near Brewster's condition ($\tan\theta_B = n$), $p$-polarized top-surface reflection $r_{01,p}$ vanishes, directly exposing the film's refractive index $n$ independently of $d$~\citep{born1999principles}.
  \item \textbf{Hidden Systematics \& Failure Modes.}
  Discrete interference-order degeneracy $(n, d)$ across $100$--$900\,\mathrm{nm}$ films; Cauchy/Sellmeier chromatic dispersion $n(\lambda)$; detector dark-current offset and multiplicative baseline drift requiring reference normalization; and strict covariance propagation into $(\sigma_d, \sigma_n)$.
  \item \textbf{Closed-Loop Calibration Protocol \& Graded Submission.}
  Acquire a dark/reference baseline, run a broadband normal-incidence wavelength scan to measure fringe free spectral range (constraining candidate optical thicknesses $n d$), and supplement it with oblique-angle $R_s(\theta)$ and $R_p(\theta)$ scans spanning $45^\circ$--$75^\circ$ across Brewster's angle. Perform global grid search over candidate interference orders followed by joint nonlinear least-squares refinement and Jacobian covariance propagation to submit $(d,\, n(\lambda_0)) \pm 1\sigma$.
\end{itemize}

\subsubsection{\texttt{T14}: Rotating-Analyzer Spectroscopic Ellipsometry of Absorbing Films \texorpdfstring{(Hard $\cdot$ $3.5\,\mathrm{h}$)}{(Hard, 3.5 h)}}
\label{app:t14}
\noindent\includegraphics[width=\linewidth]{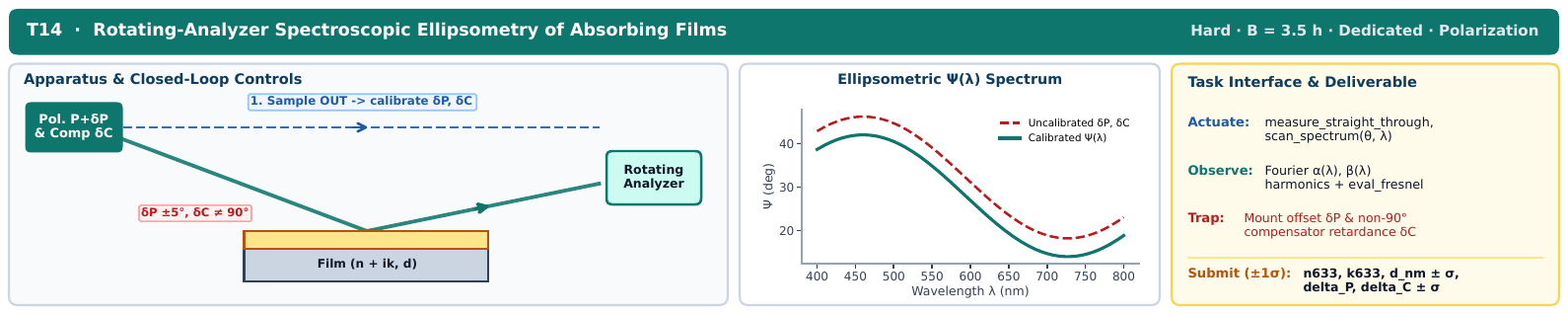}\par\vspace{-2pt}
\begin{itemize}[leftmargin=*, itemsep=1.5pt, topsep=2pt]
  \item \textbf{What the Task Does \& Why Naive Formulas Fail.}
  In semiconductor fabs, thin films such as nitrides or photoresists are partially \emph{absorbing}—characterized by a complex refractive index $\tilde{n}(\lambda) = n(\lambda) + i k(\lambda)$ alongside thickness $d$. Rotating-analyzer ellipsometry (RAE) shines obliquely polarized light onto the wafer and measures how reflection alters both the $p$-to-$s$ amplitude ratio and phase shift by spinning a downstream analyzer prism. Fitting wafer data directly with nominal instrument settings fails catastrophically: the input polarizer dial has a hidden zero-offset $\delta P$ and the optional waveplate compensator has a non-ideal retardance $\delta C \neq 90^\circ$, biasing $(n, k, d)$ by orders of magnitude beyond tolerance.
  \item \textbf{Physical Background \& Governing Equations.}
  Oblique reflection defines the fundamental ellipsometric ratio $\rho = r_p / r_s = \tan\Psi\,e^{i\Delta}$~\citep{azzam1977ellipsometry}. As the analyzer angle $A$ rotates continuously, transmitted intensity follows the second-harmonic Fourier series $I(A) = I_0(1 + \alpha\cos 2A + \beta\sin 2A)$; normalized Fourier coefficients $(\alpha, \beta)$ determine $(\Psi, \Delta)$, which invert through the absorbing thin-film Fresnel matrix onto known crystalline/fused-silica substrates~\citep{fujiwara2007spectroscopic,malitson1965interspecimen}.
  \item \textbf{Hidden Systematics \& Failure Modes.}
  Unknown polarizer mount zero-offset $\delta P \in [-5^\circ, +5^\circ]$; unknown compensator retardance deviation $\delta C$ ($\pm 10^\circ$ around quarter-wave); strong three-way parameter correlation among $(n, k, d)$ away from the pseudo-Brewster angle (where $\Delta$ crosses $90^\circ$); and high lab-time cost per spectral scan punishing brute-force sweeps.
  \item \textbf{Closed-Loop Calibration Protocol \& Graded Submission.}
  First retract the wafer (\texttt{remove\_sample}) for straight-through air calibration ($\rho = 1$, i.e., $\Psi=45^\circ, \Delta=0^\circ$) both without and with the compensator to solve exactly for hardware nuisances $(\delta P, \delta C)$ from the raw Fourier harmonics. Re-insert the wafer, run a coarse angle check to locate the pseudo-Brewster transition, acquire targeted multi-angle ($<\theta_B$ and $>\theta_B$) multi-wavelength RAE scans with compensator enabled (resolving $\sin\Delta$ sign ambiguity), and jointly invert $(n_{633}, k_{633}, d) \pm 1\sigma$ propagating $(\sigma_{\delta P}, \sigma_{\delta C})$.
\end{itemize}

\subsection{Property 3: Spatial Phase --- Cavities, Interferometers \& Diffractive Optics (\texttt{T7, T9, T11, T12, T15--T18})}
\label{app:fam3}

\subsubsection{\texttt{T7}: Fabry--P\'erot Cavity Finesse, Reflectivity \& Coupling Regime \texorpdfstring{(Easy $\cdot$ $4.8\,\mathrm{h}$)}{(Easy, 4.8 h)}}
\label{app:t7}
\noindent\includegraphics[width=\linewidth]{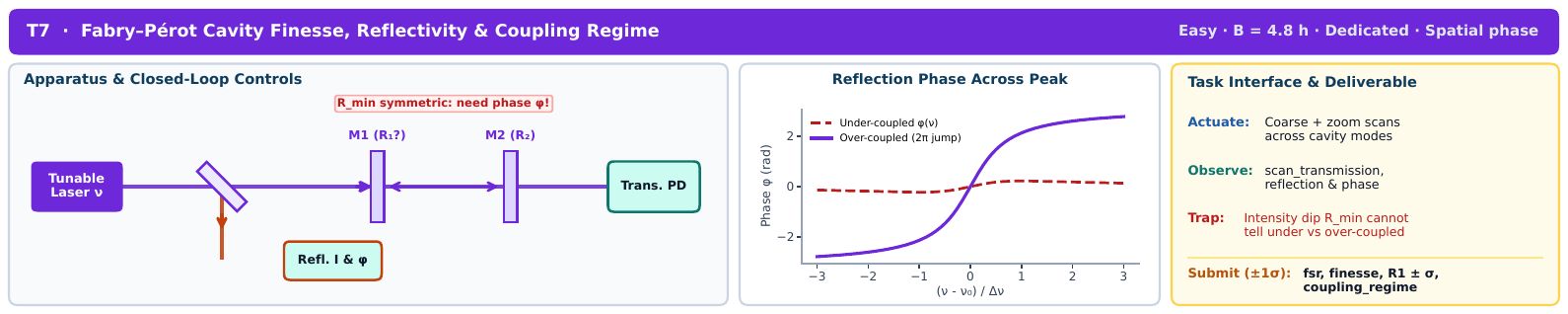}\par\vspace{-2pt}
\begin{itemize}[leftmargin=*, itemsep=1.5pt, topsep=2pt]
  \item \textbf{What the Task Does \& Why Naive Formulas Fail.}
  A Fabry--P\'erot resonator traps light bouncing back and forth between two parallel mirrors, transmitting light only at sharp resonant frequencies spaced like ruler ticks. The agent must determine the cavity's resonance sharpness (finesse $\mathcal{F}$), front-mirror reflectivity $R_1$, and whether the cavity is \emph{under-coupled}, \emph{critically coupled}, or \emph{over-coupled}. Two traps defeat naive scans: first, a coarse sweep across gigahertz completely skips needle-thin megahertz resonances; second, reflected \emph{intensity} $R_{\min}$ is mathematically identical when swapping input mirror loss and internal loss, making intensity-only measurements blind to the coupling regime.
  \item \textbf{Physical Background \& Governing Equations.}
  Longitudinal modes repeat every free spectral range $\mathrm{FSR} = c/(2 L_{\mathrm{opt}})$ with Lorentzian linewidth $\Delta\nu_{\mathrm{FWHM}} = \mathrm{FSR}/\mathcal{F}$~\citep{siegman1986lasers,vaughan1989fabry}. Near resonance, complex amplitude reflection $r(\Delta\nu) = \frac{\sqrt{R_1} - \sqrt{R_{\mathrm{eff}}}\,e^{i\phi(\Delta\nu)}}{1 - \sqrt{R_1 R_{\mathrm{eff}}}\,e^{i\phi(\Delta\nu)}}$ (where $R_{\mathrm{eff}} = R_2 e^{-2\alpha L}$ lumps rear mirror reflectivity and intracavity loss) yields identical intensity dips $R_{\min}$ for $R_1 > R_{\mathrm{eff}}$ (under-coupled) and $R_1 < R_{\mathrm{eff}}$ (over-coupled), whereas $\arg r(\Delta\nu)$ stays bounded in $(-\pi/2, \pi/2)$ when under-coupled but winds through a full $2\pi$ excursion when over-coupled~\citep{ismail2016fabry}.
  \item \textbf{Hidden Systematics \& Failure Modes.}
  High-finesse peaks ($\mathcal{F} \sim 10^2$--$10^3$) undersampled by wide frequency sweeps; exact intensity reflection symmetry between under- and over-coupled cavities; slow thermal cavity frequency drift between successive scans; and occasional detector glitch outliers.
  \item \textbf{Closed-Loop Calibration Protocol \& Graded Submission.}
  Execute a wide coarse transmission scan to bracket adjacent modes and measure $\mathrm{FSR}$; zoom narrowly ($\pm 3\,\Delta\nu_{\mathrm{FWHM}}$) onto multiple individual peaks to fit Lorentzian linewidths while tracking linear frequency drift; measure on-resonance reflection dip $R_{\min}$; and run zoomed reflection-phase scans (\texttt{scan\_reflection\_phase}) across resonance to inspect phase winding, break the $(R_1, R_{\mathrm{eff}})$ branch ambiguity, and submit $(\mathrm{FSR}, \mathcal{F}, R_1) \pm 1\sigma$ plus the discrete coupling regime.
\end{itemize}

\subsubsection{\texttt{T9}: White-Light Spectral Interferometry with ISO~12123 Melt Shifts \texorpdfstring{(Hard $\cdot$ $1.65\,\mathrm{h}$)}{(Hard, 1.65 h)}}
\label{app:t9}
\noindent\includegraphics[width=\linewidth]{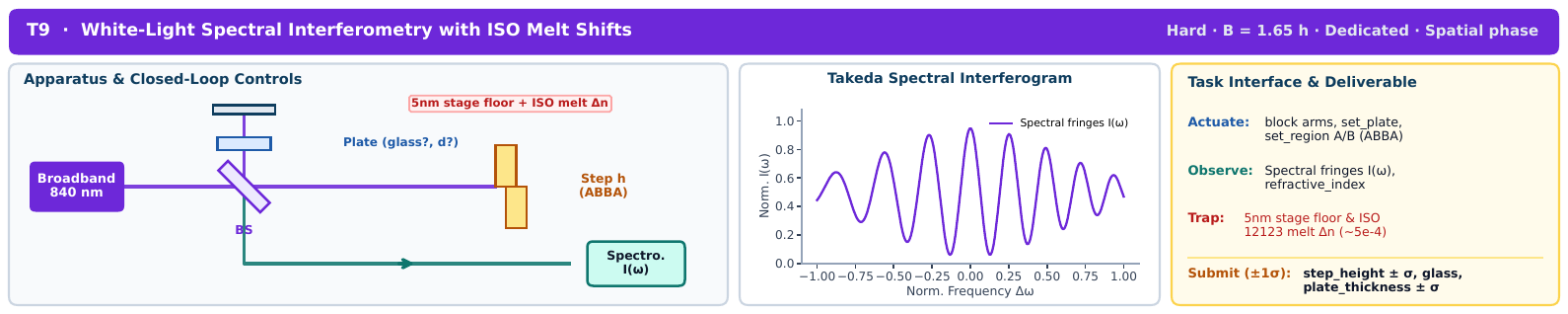}\par\vspace{-2pt}
\begin{itemize}[leftmargin=*, itemsep=1.5pt, topsep=2pt]
  \item \textbf{What the Task Does \& Why Naive Formulas Fail.}
  Splitting a broadband white-light beam into two arms of a Michelson interferometer and recombining them on a spectrometer creates sinusoidal ``channeled'' fringes across frequency $\omega$ whose phase encodes sub-nanometer path differences. The agent must measure a nanometer-scale step height $h_{\mathrm{step}}$ between zones A and B of a reflective sample, identify an unknown dispersive glass plate inserted into one arm, and measure its thickness $d_{\mathrm{plate}}$. Naive mechanical delay scanning hits a $5\,\mathrm{nm}$ stage repeatability wall, while textbook Sellmeier fitting underestimates $\sigma_{d_{\mathrm{plate}}}$ by $10\times$ if real batch-to-batch glass-melt index variations (ISO~12123) are ignored.
  \item \textbf{Physical Background \& Governing Equations.}
  Interference between reference and sample spectra produces $I(\omega) = I_{\mathrm{ref}}(\omega) + I_{\mathrm{sig}}(\omega) + 2\sqrt{I_{\mathrm{ref}}I_{\mathrm{sig}}}\cos\Phi(\omega)$. Isolating the AC sideband via Fourier-transform spectral interferometry~\citep{takeda1982fourier,diddams1996dispersion} unwraps $\Phi(\omega)$ at a \emph{fixed} stage position. Switching sample zones shifts phase by $\Delta\Phi_{AB}(\omega) = 2\omega h_{\mathrm{step}}/c$, whereas inserting a glass plate of thickness $d$ adds dispersive phase $\Delta\Phi_{\mathrm{plate}}(\omega) = \frac{2\omega}{c}(n_{\mathrm{melt}}(\omega) - n_{\mathrm{air}})\,d$, whose curvature $\partial^2\Phi/\partial\omega^2$ fingerprints the glass species~\citep{malitson1965interspecimen,schott2017catalog}.
  \item \textbf{Hidden Systematics \& Failure Modes.}
  Uncompensated beamsplitter dispersion skewing single-arm phases; $5\,\mathrm{nm}$ reference-stage positioning jitter (fatal if the stage is moved between A and B readings); $\sim 0.6\,\mathrm{nm}$ kinematic A/B sample-mount re-seat piston noise; and genuine ISO~12123 melt-to-melt refractive index offsets ($\Delta n_d \sim \pm 5\times 10^{-4}$ relative to nominal SCHOTT catalog curves).
  \item \textbf{Closed-Loop Calibration Protocol \& Graded Submission.}
  Block each arm separately to record $I_{\mathrm{ref}}(\omega)$ and $I_{\mathrm{sig}}(\omega)$ for clean fringe normalization. Lock the reference stage and alternate A--B--B--A zone spectra ($N \ge 4$ brackets) to cancel drift and average re-seat jitter down to sub-nm precision for $h_{\mathrm{step}}$. Record an empty-arm baseline phase, insert the glass plate, subtract baseline to cancel beamsplitter chirp, match dispersion curvature $\mathrm{GVD}$ to identify the glass catalog entry, and propagate the ISO~12123 melt tolerance $\sigma_{n,\mathrm{melt}}$ directly into $\sigma_{d_{\mathrm{plate}}}$.
\end{itemize}

\subsubsection{\texttt{T11}: Czerny--Turner Monochromator Calibration \& UV Ghost Rejection \texorpdfstring{(Hard $\cdot$ $2.5\,\mathrm{h}$)}{(Hard, 2.5 h)}}
\label{app:t11}
\noindent\includegraphics[width=\linewidth]{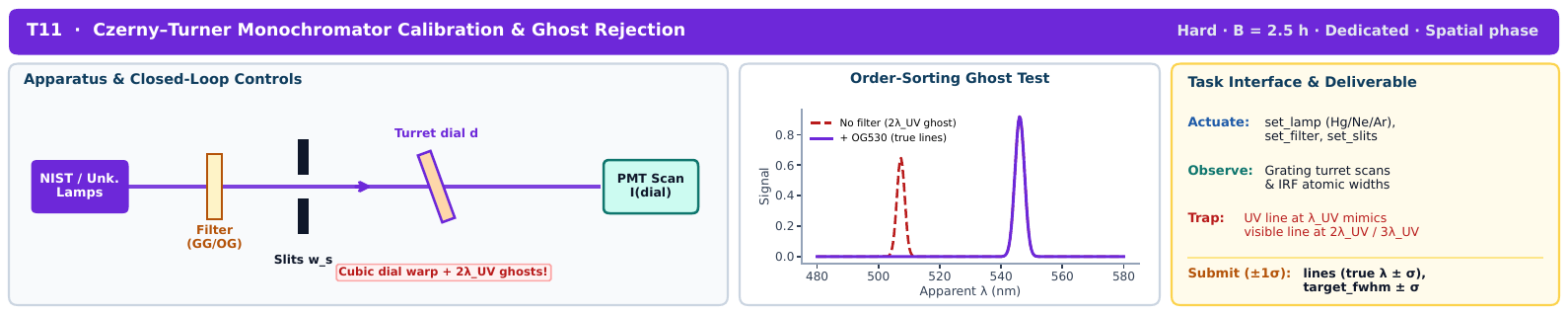}\par\vspace{-2pt}
\begin{itemize}[leftmargin=*, itemsep=1.5pt, topsep=2pt]
  \item \textbf{What the Task Does \& Why Naive Formulas Fail.}
  A grating monochromator rotates a grooved mirror so that selected wavelengths exit a narrow slit onto a detector. Given an unknown atomic/molecular discharge lamp, the agent must report its true visible emission wavelengths and intrinsic linewidth. Three classic spectroscopy traps await naive peak-pickers: (1)~the mechanical dial reading $\lambda_{\mathrm{dial}}$ has a nonlinear cubic calibration error, (2)~an invisible ultraviolet line at $\lambda_{\mathrm{UV}} = 253.65\,\mathrm{nm}$ diffracts in second order ($m=2$) right on top of $507.3\,\mathrm{nm}$ green—creating a fake visible ``ghost'' peak, and (3)~wide slits blur narrow lines with the instrument response function (IRF).
  \item \textbf{Physical Background \& Governing Equations.}
  The grating equation $m\lambda = d_g(\sin\alpha + \sin\beta)$ dictates that diffraction angle depends only on the product $m\lambda$: an $m{=}2$ UV photon at $\lambda_{\mathrm{UV}}$ and an $m{=}1$ visible photon at $2\lambda_{\mathrm{UV}}$ exit through the exact same slit~\citep{loewen1997diffraction}. Colored long-pass glass filters (\texttt{GG395}, \texttt{OG530}, \texttt{RG610}) absorb UV photons ahead of the grating, extinguishing $m \ge 2$ ghosts while passing true $m{=}1$ visible lines. Measured peak width obeys $\Delta\lambda_{\mathrm{obs}}^2 = \Delta\lambda_{\mathrm{true}}^2 + \Delta\lambda_{\mathrm{IRF}}(w_{\mathrm{slit}})^2$.
  \item \textbf{Hidden Systematics \& Failure Modes.}
  Nonlinear cubic dial-to-vacuum-wavelength distortion $\lambda_{\mathrm{true}} = \lambda_{\mathrm{dial}} + c_0 + c_1\lambda_{\mathrm{dial}} + c_2\lambda_{\mathrm{dial}}^2 + c_3\lambda_{\mathrm{dial}}^3$; hidden UV emission lines producing $2\lambda_{\mathrm{UV}}$ and $3\lambda_{\mathrm{UV}}$ ghosts across the visible dial; and slit-width-dependent triangular IRF broadening plus throughput loss at micron slits.
  \item \textbf{Closed-Loop Calibration Protocol \& Graded Submission.}
  Mount NIST Hg/Ne/Ar reference lamps~\citep{nist_atomic_handbook} at narrow slits to fit the cubic wavelength polynomial $\lambda(\lambda_{\mathrm{dial}})$ and measure $\Delta\lambda_{\mathrm{IRF}}(w_{\mathrm{slit}})$ on an intrinsically sharp atomic line. Switch to the unknown sample lamp, compare unfiltered scans against long-pass filtered scans (\texttt{GG395}/\texttt{OG530}) to eliminate higher-order ghosts (and divide ghost dial positions by $m$ if UV lines are queried), deconvolve $\Delta\lambda_{\mathrm{IRF}}$ from zoomed narrow-slit scans, and submit calibrated wavelengths and intrinsic linewidths $\pm 1\sigma$.
\end{itemize}

\subsubsection{\texttt{T12}: Adaptive Optics Wavefront Correction with Non-Common-Path Aberrations \texorpdfstring{(Hard $\cdot$ $10.0\,\mathrm{h}$)}{(Hard, 10.0 h)}}
\label{app:t12}
\noindent\includegraphics[width=\linewidth]{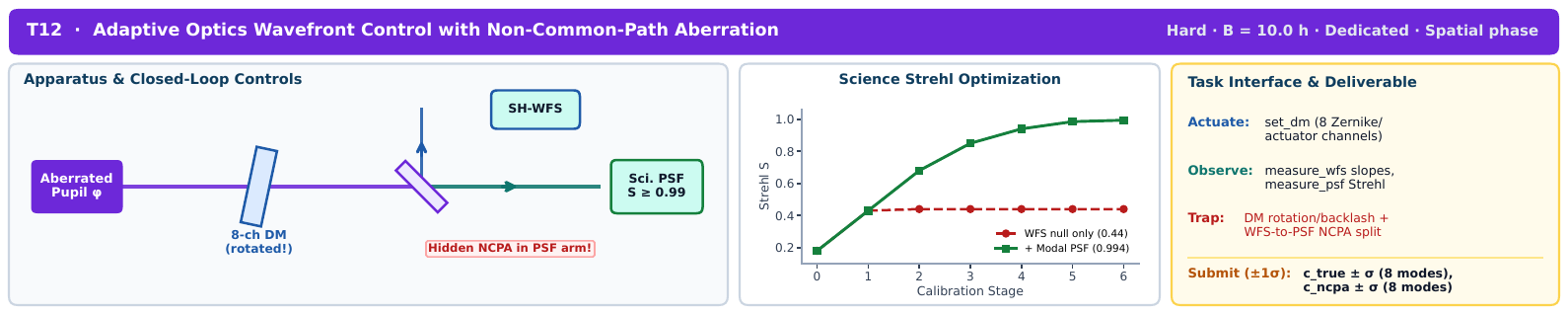}\par\vspace{-2pt}
\begin{itemize}[leftmargin=*, itemsep=1.5pt, topsep=2pt]
  \item \textbf{What the Task Does \& Why Naive Formulas Fail.}
  Atmospheric turbulence or imperfect optics wrinkle an incoming planar wavefront $\phi_{\mathrm{space}}(\mathbf{r}_\perp)$, smearing a telescope's focal spot (point-spread function, PSF). An adaptive optics (AO) bench reflects the beam off an 8-channel deformable mirror (one channel per Zernike mode) (DM), splits light between a Shack--Hartmann wavefront sensor (WFS) and a science PSF camera, and seeks a diffraction-limited image (Strehl ratio $S \ge 0.99$). Agents that simply drive the WFS residual to zero fall into a famous astronomical trap: downstream optics unique to the science camera introduce \emph{non-common-path aberrations} (NCPA), so nulling the WFS actually \emph{imprints} $-z_{\mathrm{NCPA}}$ onto the science image and stalls Strehl around $S \approx 0.44$.
  \item \textbf{Physical Background \& Governing Equations.}
  Pupil phase aberrations decompose into orthonormal Zernike modes $\phi(\rho,\theta) = \sum_j c_j Z_j(\rho,\theta)$ (astigmatism, coma, spherical, trefoil, etc.)~\citep{noll1976zernike,born1999principles}. For small RMS phase error $\sigma_\phi$, science focal peak intensity obeys Mar\'echal's Strehl law $S \approx \exp(-\sigma_{\phi,\mathrm{sci}}^2)$~\citep{goodman2005introduction}, where $\mathbf{c}_{\mathrm{sci}} = \mathbf{c}_{\mathrm{in}} + M_{\mathrm{DM}}\mathbf{u} + \mathbf{c}_{\mathrm{NCPA}}$ while the WFS observes $\mathbf{c}_{\mathrm{WFS}} = \mathbf{c}_{\mathrm{in}} + M_{\mathrm{DM}}\mathbf{u}$.
  \item \textbf{Hidden Systematics \& Failure Modes.}
  Unknown physical rotation ($15^\circ$--$34^\circ$), per-channel gain skew, and inter-actuator cross-talk in the DM influence matrix $M_{\mathrm{DM}}$; actuator hysteresis/backlash deadband on voltage reversals; WFS slope readout noise; and unobservable NCPA vector $\mathbf{c}_{\mathrm{NCPA}}$ on the science camera branch.
  \item \textbf{Closed-Loop Calibration Protocol \& Graded Submission.}
  First measure the empirical interaction matrix $\widehat{M}_{\mathrm{DM}}$ via unidirectional preloaded push--pull actuator pokes on the WFS, and close the linear WFS feedback loop ($\mathbf{u}_0 = -\widehat{M}_{\mathrm{DM}}^{+}\mathbf{c}_{\mathrm{WFS},0}$) to flatten common-path aberrations $\mathbf{c}_{\mathrm{in}}$. Second, switch exclusively to the science PSF camera and run modal sensorless wavefront optimization—applying symmetric $\pm \delta$ Zernike mode biases and fitting parabolic Strehl/second-moment curves~\citep{booth2006wave}—to cancel $\mathbf{c}_{\mathrm{NCPA}}$, push $S \ge 0.99$, and submit separated $(\mathbf{c}_{\mathrm{in}}, \mathbf{c}_{\mathrm{NCPA}}) \pm 1\sigma$ plus the corrected DM state.
\end{itemize}

\subsubsection{\texttt{T15}: Solid-State Laser Resonator Gain, Loss \& Output-Coupler Optimization \texorpdfstring{(Easy $\cdot$ $6.5\,\mathrm{h}$)}{(Easy, 6.5 h)}}
\label{app:t15}
\noindent\includegraphics[width=\linewidth]{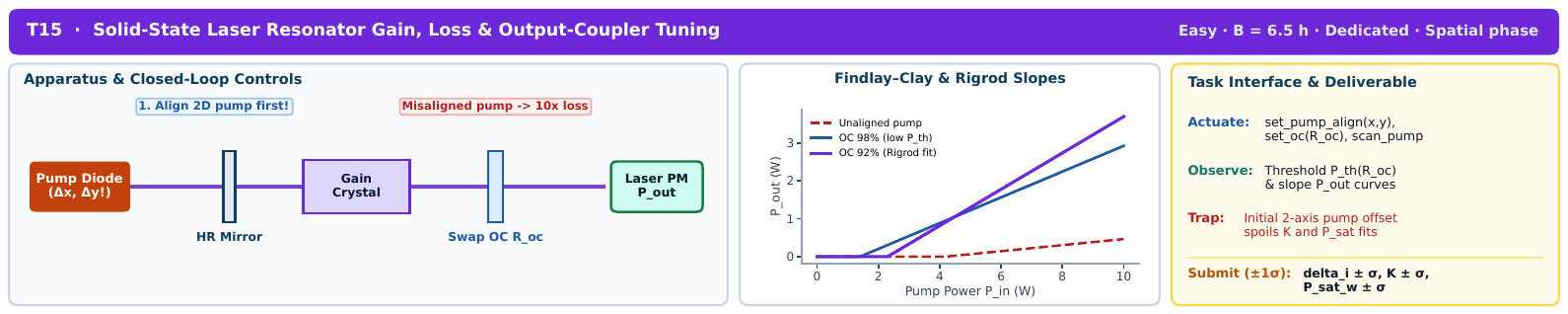}\par\vspace{-2pt}
\begin{itemize}[leftmargin=*, itemsep=1.5pt, topsep=2pt]
  \item \textbf{What the Task Does \& Why Naive Formulas Fail.}
  Inside a diode-pumped solid-state laser, an optically pumped crystal amplifies light while a partially reflective output-coupler mirror ($R_{\mathrm{oc}} < 1$) lets a fraction escape as the useful laser beam: too high $R_{\mathrm{oc}}$ traps light inside until parasitic loss eats it, whereas too low $R_{\mathrm{oc}}$ kills feedback so the laser barely reaches threshold. The agent must characterize internal round-trip loss $\delta_i$, small-signal gain coefficient $K$, and saturation power $P_{\mathrm{sat}}$, and leave the optimal output coupler installed. Measuring power curves immediately fails because the pump diode beam starts misaligned on two axes, starving spatial mode overlap by $\sim 10\times$.
  \item \textbf{Physical Background \& Governing Equations.}
  Lasing begins when round-trip gain balances parasitic loss $\delta_i$ plus mirror transmission, yielding the Findlay--Clay threshold relation $-\ln R_{\mathrm{oc}} = 2 K P_{\mathrm{th}} - \delta_i$~\citep{findlay1966measurement}. Above threshold, circulating intensity saturates the gain medium according to Rigrod--Caird theory, giving output power $P_{\mathrm{out}}(P_{\mathrm{pump}}, R_{\mathrm{oc}}) = P_{\mathrm{sat}}\frac{1 - R_{\mathrm{oc}}}{1 + \sqrt{R_{\mathrm{oc}}}} \cdot \frac{2 K P_{\mathrm{pump}} - \delta_i + \ln R_{\mathrm{oc}}}{\text{round-trip factor}}$ with a unique optimal mirror reflectivity $R_{\mathrm{oc}}^\star$ at full pump~\citep{rigrod1965saturation,caird1988quantum,siegman1986lasers}.
  \item \textbf{Hidden Systematics \& Failure Modes.}
  2D $(\theta_x, \theta_y)$ pump-beam pointing misalignment cutting effective gain slope $K$ by up to $90\%$ until aligned; suboptimal initial output coupler; thermal lens power drift at high pump levels; and strong covariance collinearity between $\delta_i$ and $K$ if fewer than three output couplers spanning wide $R_{\mathrm{oc}}$ are sampled.
  \item \textbf{Closed-Loop Calibration Protocol \& Graded Submission.}
  Operate above threshold and run 2D parabolic scans on pump steering mirrors $(\theta_x, \theta_y)$ to lock peak spatial overlap first. Next, swap $3$--$4$ stocked output couplers spanning high to moderate $R_{\mathrm{oc}}$, bracket lasing threshold $P_{\mathrm{th}}(R_{\mathrm{oc}})$ finely on each to fit Findlay--Clay linearly for $(\delta_i, K)$, and record multi-point above-threshold slope curves to jointly fit $P_{\mathrm{sat}}$ via Rigrod's equation. Finally, install $R_{\mathrm{oc}}^\star$ maximizing full-pump output and submit $(\delta_i, K, P_{\mathrm{sat}}) \pm 1\sigma$.
\end{itemize}

\subsubsection{\texttt{T16}: Acousto-Optic Modulator (AOM) Bragg Calibration \texorpdfstring{(Easy $\cdot$ $2.0\,\mathrm{h}$)}{(Easy, 2.0 h)}}
\label{app:t16}
\noindent\includegraphics[width=\linewidth]{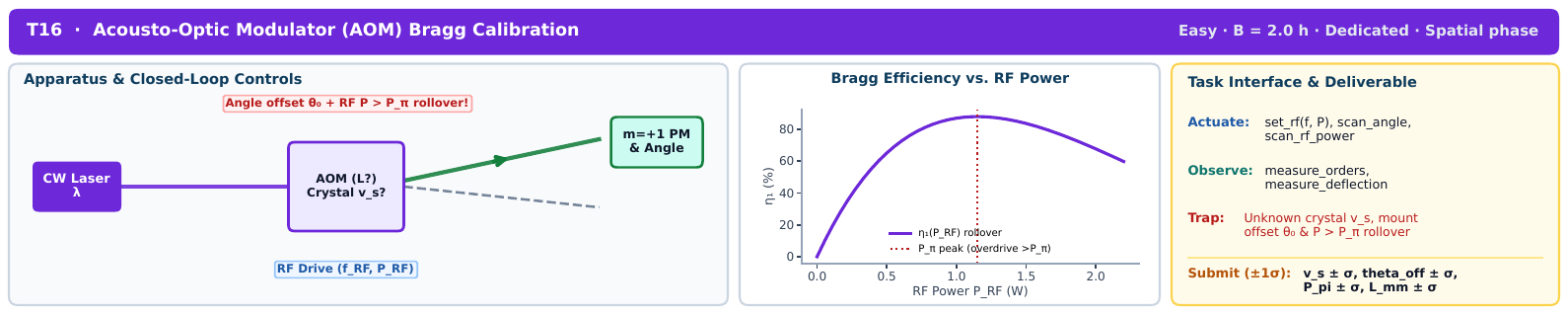}\par\vspace{-2pt}
\begin{itemize}[leftmargin=*, itemsep=1.5pt, topsep=2pt]
  \item \textbf{What the Task Does \& Why Naive Formulas Fail.}
  An acousto-optic modulator launches an ultrasonic radio-frequency (RF) sound wave through a crystal, creating a moving density wave that diffracts a laser beam like a programmable switch. The agent must determine the unknown crystal's acoustic velocity $v_s$, mount angle zero-offset $\theta_0$, half-wave RF power $P_\pi$, and acoustic transducer length $L$, leaving the AOM parked at peak first-order Bragg diffraction. Two traps catch naive agents: reading $\theta_{\mathrm{dial}}$ at a single RF frequency cannot separate $v_s$ from the mechanical offset $\theta_0$, and cranking RF power to maximum \emph{overdrives} the grating past $\pi/2$, coherently cycling light back into the zero order!
  \item \textbf{Physical Background \& Governing Equations.}
  In the Klein--Cook Bragg regime ($Q = 2\pi\lambda L f_{\mathrm{RF}}^2 / (n v_s^2) \gg 1$)~\citep{klein1967unified}, momentum conservation requires external incidence angle $\theta_{\mathrm{true}} = \theta_{\mathrm{dial}} - \theta_0 = \frac{\lambda f_{\mathrm{RF}}}{2 v_s}$. At exact Bragg match, first-order diffraction efficiency oscillates non-monotonically with RF drive power as $\eta_1(P_{\mathrm{RF}}) = \eta_{\max}\sin^2\!\bigl(\frac{\pi}{2}\sqrt{P_{\mathrm{RF}}/P_\pi}\bigr)$, while angular detuning $\Delta\theta$ traces a coupled-wave $\mathrm{sinc}^2$ rocking curve whose FWHM scales inversely with interaction length $L\cdot f_{\mathrm{RF}}/v_s$~\citep{kogelnik1969coupled,saleh2007fundamentals}.
  \item \textbf{Hidden Systematics \& Failure Modes.}
  Unlabelled crystal material ($\mathrm{TeO}_2$, $\mathrm{PbMoO}_4$, or fused silica, varying $v_s$ across $3.6$--$6.0\,\mathrm{km/s}$); hidden rotary-mount offset $\theta_0 \in [8, 22]\,\mathrm{mrad}$; non-monotonic $\sin^2$ RF rollover when $P_{\mathrm{RF}} > P_\pi$; and RF thermal drift at sustained high power.
  \item \textbf{Closed-Loop Calibration Protocol \& Graded Submission.}
  Scan mount angle $\theta_{\mathrm{dial}}$ at moderate RF power across $\ge 3$ distinct RF frequencies $f_{\mathrm{RF}}$; fit the linear slope $d\theta_{\mathrm{peak}}/df_{\mathrm{RF}} = \lambda/(2 v_s)$ to decouple $v_s$ from the intercept $\theta_0$. Lock the mount at exact Bragg angle $\theta_B(f_0)$, sweep $P_{\mathrm{RF}}$ from zero past the first turnover peak to fit $P_\pi$ cleanly, park RF power at $P_\pi$, acquire a fine angular rocking scan around $\theta_B$ to invert transducer length $L$, and submit $(v_s, \theta_0, P_\pi, L) \pm 1\sigma$.
\end{itemize}

\subsubsection{\texttt{T17}: Fourier-Transform Spectroscopy (FTS) of Multimode Lasers \texorpdfstring{(Easy $\cdot$ $1.1\,\mathrm{h}$)}{(Easy, 1.1 h)}}
\label{app:t17}
\noindent\includegraphics[width=\linewidth]{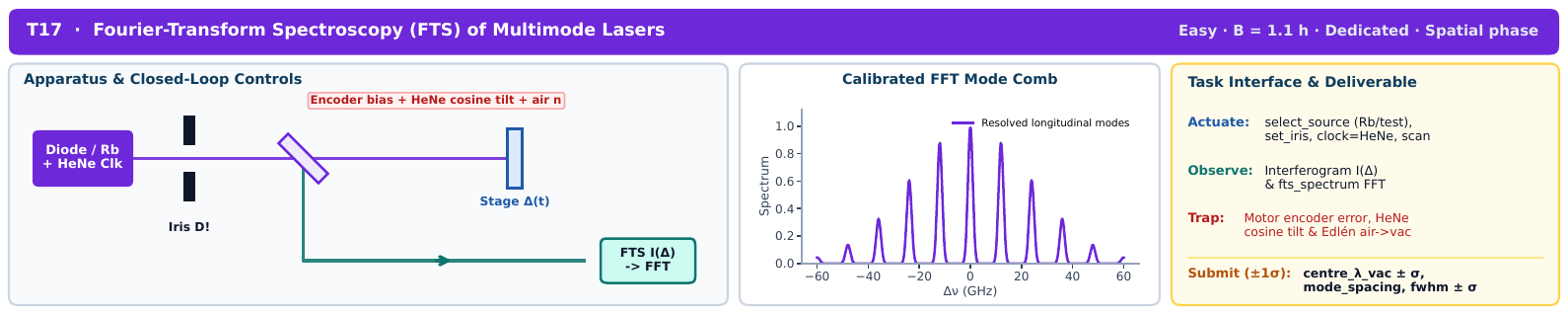}\par\vspace{-2pt}
\begin{itemize}[leftmargin=*, itemsep=1.5pt, topsep=2pt]
  \item \textbf{What the Task Does \& Why Naive Formulas Fail.}
  Instead of dispersing light with a grating, a Fourier-transform spectrometer records total intensity $I(\Delta)$ while scanning a Michelson mirror over optical path difference $\Delta$, then recovers the optical spectrum via fast Fourier transform (FFT). The agent must resolve a multimode diode laser's vacuum center wavelength $\lambda_{\mathrm{vac}}$ to picometer accuracy ($\le 3\,\mathrm{pm}$), longitudinal mode spacing $\Delta\nu$, and spectral envelope width. Using default settings fails on three fronts: the stage's mechanical motor encoder has a $\sim 1\%$ scale error ($>7\,\mathrm{nm}$ wavelength error!), a wide entrance iris blurs fringes via off-axis ray obliquity, and even the co-propagating HeNe reference clock has a small hidden cosine misalignment plus air-to-vacuum index shift.
  \item \textbf{Physical Background \& Governing Equations.}
  By the Wiener--Khinchin theorem, the demeaned interferogram $I_{\mathrm{AC}}(\Delta) = \int S(\tilde{\nu})\cos(2\pi\tilde{\nu}\Delta)\,d\tilde{\nu}$ is the cosine transform of spectral density $S(\tilde{\nu})$, with spectral resolution $\delta\tilde{\nu} \approx 1/(2\Delta_{\max})$. An entrance aperture subtending half-angle $\alpha = D/(2f_{\mathrm{col}})$ introduces Jacquinot obliquity broadening $\Delta\tilde{\nu}/\tilde{\nu} = \alpha^2/2$, while angular offset $\theta_{\mathrm{off}}$ between test and HeNe beams plus standard air index $n_{\mathrm{air}}(\lambda)$~\citep{edlen1966refractive,birch1993updated} scales apparent wavenumber by $\kappa_{\mathrm{cal}} = \frac{n_{\mathrm{air}}(\lambda_{\mathrm{test}})\cos\theta_{\mathrm{test}}}{n_{\mathrm{air}}(\lambda_{\mathrm{HeNe}})\cos\theta_{\mathrm{HeNe}}}$.
  \item \textbf{Hidden Systematics \& Failure Modes.}
  Biased mechanical motor encoder ($-1\%$ to $+2\%$) with periodic leadscrew wobble creating false FFT sidebands; default wide iris washing out dense mode combs at long path differences; and $3$--$6\,\mathrm{mrad}$ HeNe-to-test beam misalignment ($\sim 15\,\mathrm{pm}$ bias if uncalibrated).
  \item \textbf{Closed-Loop Calibration Protocol \& Graded Submission.}
  Switch interferogram sampling from motor encoder to optical HeNe zero-crossings (\texttt{clock='hene'}) and stop down the iris diameter $D$ below the Jacquinot limit for full-stroke scans. Scan the built-in atomic $\mathrm{Rb}\;D_2$ reference line ($384.230484\,\mathrm{THz}$ vacuum) to calibrate the exact empirical wavenumber multiplier $\kappa_{\mathrm{cal}}$, then acquire full-stroke apodized interferograms of the unknown multimode laser to extract and submit $(\lambda_{\mathrm{vac}}, \Delta\nu_{\mathrm{FSR}}, \Delta\nu_{\mathrm{env}}) \pm 1\sigma$.
\end{itemize}

\subsubsection{\texttt{T18}: LCoS Spatial Light Modulator Phase Calibration \& Blazed Grating \texorpdfstring{(Easy $\cdot$ $1.2\,\mathrm{h}$)}{(Easy, 1.2 h)}}
\label{app:t18}
\noindent\includegraphics[width=\linewidth]{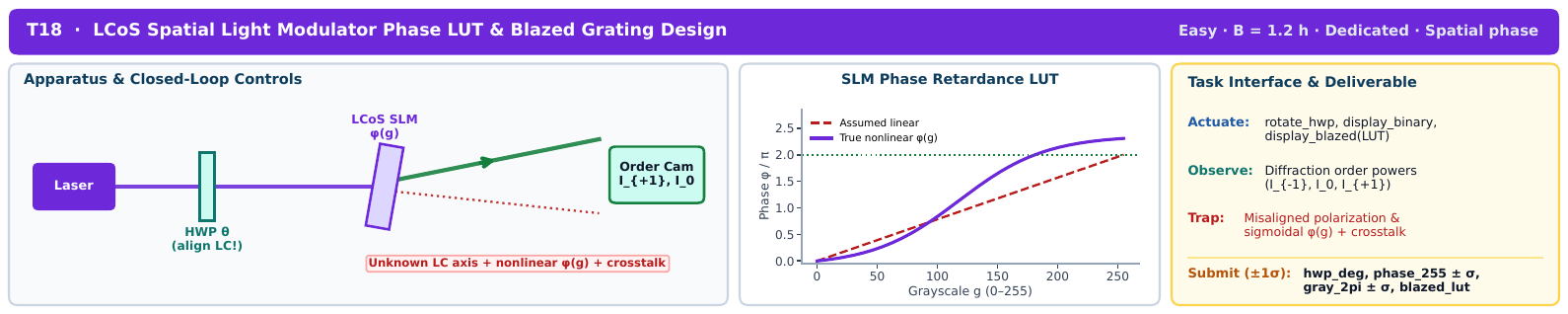}\par\vspace{-2pt}
\begin{itemize}[leftmargin=*, itemsep=1.5pt, topsep=2pt]
  \item \textbf{What the Task Does \& Why Naive Formulas Fail.}
  A liquid-crystal-on-silicon (LCoS) spatial light modulator (SLM) is a programmable microdisplay whose pixels delay optical phase $\phi(g)$ according to an 8-bit grayscale command $g \in \{0,\dots,255\}$. By writing a periodic sawtooth (``blazed'') phase ramp $0 \to 2\pi$, the SLM steers a laser beam cleanly into the $+1$ diffraction order. Naive agents writing a linear ramp $g_k = \mathrm{round}(255\,k/N)$ fail badly ($\eta_{+1} < 35\%$): liquid crystals only modulate light polarized parallel to their hidden molecular director axis, the voltage-to-phase curve $\phi(g)$ is strongly nonlinear (S-shaped), and electric-field fringing between adjacent pixels rounds off sharp $2\pi \to 0$ flyback edges.
  \item \textbf{Physical Background \& Governing Equations.}
  For input polarization aligned with the LC director, displaying a $50\%$-duty binary Ronchi grating alternating gray levels $(0, g)$ splits modulated light between $0$th and $\pm 1$st orders with $\eta_{\pm 1}(g) = \frac{4}{\pi^2}\sin^2\!\bigl(\frac{\phi(g)}{2}\bigr)$, enabling direct phase inversion across $[0, >2\pi]$~\citep{goodman2005introduction}. An ideal $N$-pixel blazed period sets $\phi_k = 2\pi k / N$, bounded by discrete step quantization $\mathrm{sinc}^2(1/N)$~\citep{swanson1989binary}, unmodulated cover-glass reflection ($\sim 9\%$), and inter-pixel kernel smoothing $\tilde{\phi} = K_\sigma * \phi(g)$.
  \item \textbf{Hidden Systematics \& Failure Modes.}
  Unknown LC director orientation $\theta_{\mathrm{LC}} \in [-25^\circ, +25^\circ]$ (orthogonal polarization passes straight into the $0$th order unmodulated); strongly nonlinear per-unit $\phi(g)$ lookup table with unknown $2\pi$ wrap gray value $g_{2\pi}$; and $\sim 0.4\,\mathrm{px}$ inter-pixel fringing crosstalk degrading sawtooth resets.
  \item \textbf{Closed-Loop Calibration Protocol \& Graded Submission.}
  Display a high-contrast binary grating and sweep the input half-waveplate (\texttt{set\_hwp}) to maximize $+1$-order power (locking linear polarization onto $\theta_{\mathrm{LC}}$). Sweep binary grating gray level $g \in [0,255]$ to unwrap the full monotonic phase curve $\phi(g)$ and identify $g_{2\pi}$ where $+1$ diffraction returns to a minimum. Invert $\phi^{-1}(2\pi k/N)$ to construct the initial $N$-pixel blazed grating, then locally perturb the $2\pi \to 0$ boundary pixels on live far-field camera feedback to pre-compensate pixel crosstalk, submitting $\phi(255)$ and $g_{2\pi} \pm 1\sigma$ with the active blazed pattern.
\end{itemize}

\subsection{Property 4: Spectral Phase --- Ultrafast Pulses, Free-Table Design \& Nonlinearity (\texttt{T1--T4, T10, T19})}
\label{app:fam4}

\subsubsection{\texttt{T1}: Free-Table Chirped-Pulse Sum-Frequency Generation Synthesis \texorpdfstring{(Hard $\cdot$ $16.0\,\mathrm{h}$)}{(Hard, 16.0 h)}}
\label{app:t1}
\noindent\includegraphics[width=\linewidth]{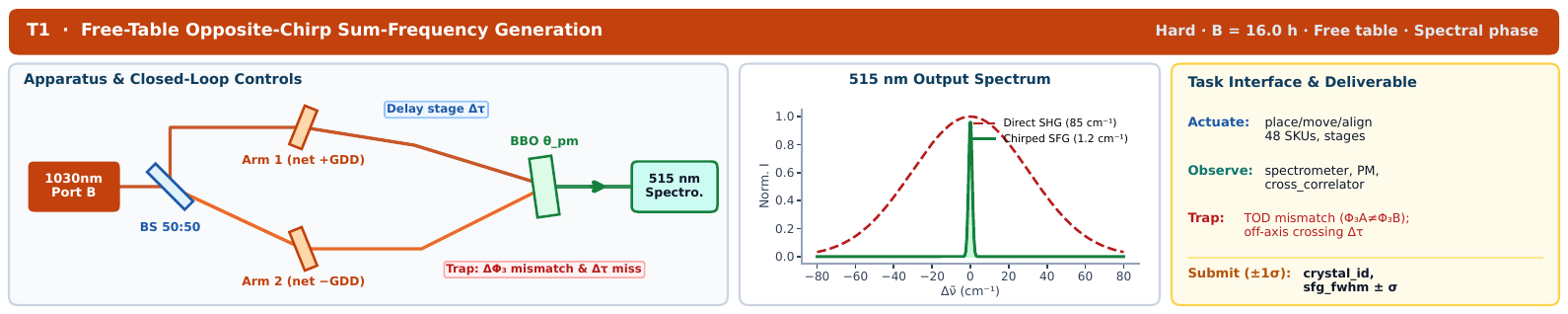}\par\vspace{-2pt}
\begin{itemize}[leftmargin=*, itemsep=1.5pt, topsep=2pt]
  \item \textbf{What the Task Does \& Why Naive Formulas Fail.}
  Starting from an \emph{empty} $2.4\,\mathrm{m}\times 1.8\,\mathrm{m}$ two-level optical breadboard with a broadband $1030\,\mathrm{nm}$ femtosecond laser ($55$--$70\,\mathrm{cm}^{-1}$ bandwidth; direct frequency doubling gives ${\sim}85\,\mathrm{cm}^{-1}$) and a cabinet of 48 optical SKUs, the agent must design, place, align, and tune a complete multi-arm optical circuit from scratch that converts the broadband infrared pulse into an ultra-narrowband green $515\,\mathrm{nm}$ picosecond probe, with a linewidth within $1.5\times$ that of a reference layout (about $1.8\,\mathrm{cm}^{-1}$), the workhorse architecture of vibrational sum-frequency spectroscopy~\citep{raoult1998efficient,courtney2019generation}. Simply shining the femtosecond beam into a nonlinear BBO crystal produces broadband $515\,\mathrm{nm}$ light ($\sim 85\,\mathrm{cm}^{-1}$). Worse, agents attempting to build two opposite-chirp grating arms commonly leave an uncancelled third-order dispersion ($\mathrm{TOD}$) mismatch ($\Delta\Phi_3 = \Phi_{3,A} - \Phi_{3,B} \neq 0$) between the arms, or miss the temporal overlap of the two arms, so that no green light emerges.
  \item \textbf{Physical Background \& Governing Equations.}
  If Arm~A stretches a broadband pulse with positive linear chirp ($\omega_A(t) = \omega_0 + t/\mathrm{GDD}_A$, e.g., dispersive glass or stretcher) and Arm~B stretches a copy with equal-and-opposite negative chirp ($\mathrm{GDD}_B = -\mathrm{GDD}_A$, via a double-pass Treacy grating pair~\citep{treacy1969optical}), then at every instant $t$ the red-shifted slice of one pulse meets the symmetrically blue-shifted slice of the other inside a Type-I BBO crystal~\citep{eimerl1987optical}. Their instantaneous frequencies sum to a constant $\omega_{\mathrm{SFG}}(t) = \omega_A(t) + \omega_B(t) \equiv 2\omega_0$, collapsing spectral bandwidth by $>40\times$ while preserving high conversion efficiency!
  \item \textbf{Hidden Systematics \& Failure Modes.}
  Blank continuous 2D coordinate space with physical mount bounding-box collisions and clear-aperture clipping; unknown laser residual chirp ($\pm 3{,}000\,\mathrm{fs}^2$), center-wavelength offset, and beam pointing; hand-placement noise ($\pm 0.2\,\mathrm{mm}, \pm 0.05^\circ$) requiring kinematic \texttt{align} calls; a delay overlap window set by the tens-of-picosecond stretched pulses, which must be found by scanning across multi-meter arms; qualitative-only IR viewing cards (\texttt{view\_beams}); and $K{=}3$ post-submission thermal drift reruns.
  \item \textbf{Closed-Loop Calibration Protocol \& Graded Submission.}
  Split the input beam into a positive-chirp arm and a collision-free double-pass roof-mirror Treacy grating arm; recombine both arms at a small non-collinear crossing angle ($1^\circ$--$2^\circ$) inside a $23.4^\circ$-cut Type-I BBO crystal so the $515\,\mathrm{nm}$ sum-frequency bisector separates spatially from single-arm SHG backgrounds. Use \texttt{cross\_correlator} and a translation stage to lock zero temporal delay ($\Delta\tau = 0$), tilt BBO for Type-I phase matching, and iteratively micrometer-scan grating separation against \texttt{spectrometer} feedback until $515\,\mathrm{nm}$ FWHM and pulse energy pass all thresholds across $K{=}3$ drift perturbations (\Cref{fig:eval_protocol}).
\end{itemize}

\subsubsection{\texttt{T2}: Free-Table Double-Pass Treacy Grating Compressor Optimization \texorpdfstring{(Hard $\cdot$ $12.0\,\mathrm{h}$)}{(Hard, 12.0 h)}}
\label{app:t2}
\noindent\includegraphics[width=\linewidth]{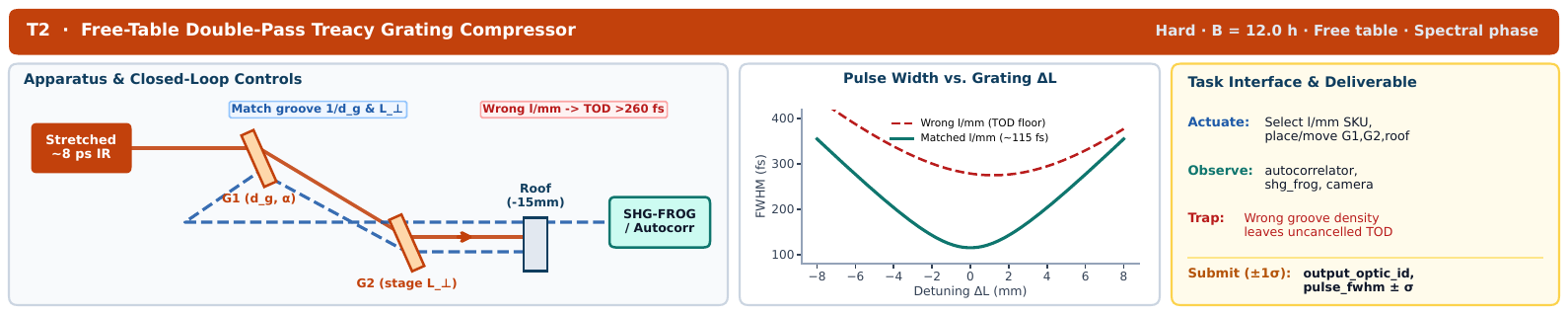}\par\vspace{-2pt}
\begin{itemize}[leftmargin=*, itemsep=1.5pt, topsep=2pt]
  \item \textbf{What the Task Does \& Why Naive Formulas Fail.}
  High-energy ultrafast amplifiers stretch femtosecond pulses to hundreds of picoseconds before amplification (Chirped-Pulse Amplification, CPA) so peak power does not shatter the laser crystal, then recompress them afterward on a grating bench. Given a heavily stretched input beam ($\sim 40\,\mathrm{ps}$) on an empty table, the agent must build a compressor from the 48-SKU inventory to restore transform-limited $\sim 115\,\mathrm{fs}$ pulses without spatial chirp. Two fatal design errors sink naive layouts: (1)~a single pass through two gratings leaves red and blue frequencies laterally separated in space, and (2)~picking a grating with the wrong groove density ($1/d_g$, e.g.\ $1600\,\mathrm{l/mm}$ instead of $1200\,\mathrm{l/mm}$) cancels second-order chirp ($\mathrm{GDD}=0$) only at an angle where uncompensated third-order chirp ($\mathrm{TOD}$) locks pulse width above $>260\,\mathrm{fs}$!
  \item \textbf{Physical Background \& Governing Equations.}
  For groove spacing $d_g$, incidence angle $\alpha$, diffraction angle $\beta(\omega) = \arcsin(\lambda/d_g - \sin\alpha)$, and perpendicular double-pass grating separation $G_\perp$, a Treacy pair imparts negative quadratic dispersion $\mathrm{GDD} = -\frac{\lambda^3 G_\perp}{\pi c^2 d_g^2 \cos^3\beta}$ and positive cubic dispersion $\mathrm{TOD} = -\frac{3\lambda}{2\pi c}\allowbreak\cdot\frac{1 + (\lambda/d_g)\sin\beta - \sin^2\beta}{\cos^2\beta}\,\mathrm{GDD}$~\citep{treacy1969optical,martinez1987grating}. Simultaneous cancellation of both $(\mathrm{GDD}_{\mathrm{in}}, \mathrm{TOD}_{\mathrm{in}})$ uniquely constrains $(d_g, \alpha, G_\perp)$~\citep{pessot1987expansion}, while folding the beam back via a vertical roof retro-mirror ($\Delta h = 15\,\mathrm{mm}$) onto a lower-level D-pickoff mirror cancels transverse spatial chirp~\citep{diels2006ultrashort}.
  \item \textbf{Hidden Systematics \& Failure Modes.}
  Large unknown input $(\mathrm{GDD}_{\mathrm{in}} \sim +2.5\times 10^6\,\mathrm{fs}^2,\, \mathrm{TOD}_{\mathrm{in}} \sim -7\times 10^6\,\mathrm{fs}^3)$; discrete catalog groove densities where wrong $1/d_g$ induces irreducible cubic ringing wings; sub-millimeter optimal separation window ($1\,\mathrm{mm}$ error stretches duration $>2\times$); grating clear-aperture clipping of spatially dispersed spectra; and hand-placement angular jitter.
  \item \textbf{Closed-Loop Calibration Protocol \& Graded Submission.}
  Diagnose the input pulse via \texttt{shg\_frog} and \texttt{spectrometer} to extract $(\mathrm{GDD}_{\mathrm{in}}, \mathrm{TOD}_{\mathrm{in}})$ and transform-limited bandwidth. Solve the joint $(\mathrm{GDD}, \mathrm{TOD}/\mathrm{GDD})$ equations to select the matched groove density and Littrow-near incidence angle $\alpha$, assemble a collision-free two-level roof-mirror double-pass layout with large-aperture second grating, verify beam centering and zero spatial chirp on \texttt{camera}, and run fine micrometer stage scans ($\le 0.5\,\mathrm{mm}$) minimizing \texttt{autocorrelator} / \texttt{shg\_frog} FWHM before submitting the live compressed table.
\end{itemize}

\subsubsection{\texttt{T3}: Free-Table Differential Dispersion Metrology of a Sealed Sample \texorpdfstring{(Hard $\cdot$ $10.5\,\mathrm{h}$)}{(Hard, 10.5 h)}}
\label{app:t3}
\noindent\includegraphics[width=\linewidth]{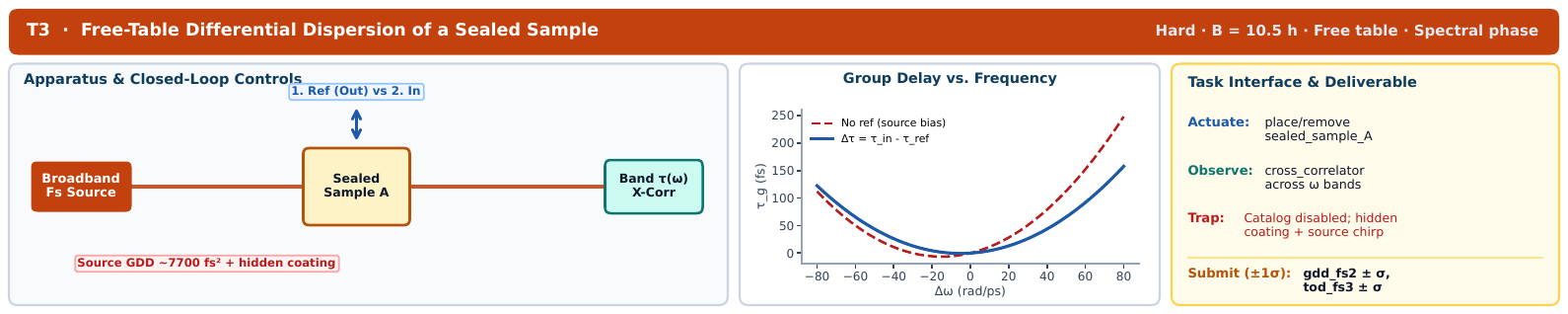}\par\vspace{-2pt}
\begin{itemize}[leftmargin=*, itemsep=1.5pt, topsep=2pt]
  \item \textbf{What the Task Does \& Why Naive Formulas Fail.}
  Before installing a custom coated window (\texttt{sealed\_sample\_A}) inside an ultrafast laser cavity, an experimentalist must measure how much quadratic ($\mathrm{GDD}$) and cubic ($\mathrm{TOD}$) dispersion it adds across frequency. On this free-table bench, the catalog lookup tool (\texttt{refractive\_index}) is disabled to prevent material guessing, and the sample carries an undisclosed dispersive dielectric coating atop its substrate. Worse, the source laser itself arrives with a huge unknown chirp ($\sim 7{,}700\,\mathrm{fs}^2$): agents that measure pulse arrival times only \emph{with} the sample installed attribute the laser's own chirp to the sample, missing ground truth by an order of magnitude!
  \item \textbf{Physical Background \& Governing Equations.}
  Spectral phase $\varphi(\omega)$ determines frequency-dependent group arrival time $\tau(\omega) = \frac{\partial\varphi}{\partial\omega} = \tau_0 + \mathrm{GDD}\cdot(\omega - \omega_0) + \tfrac{1}{2}\mathrm{TOD}\cdot(\omega - \omega_0)^2 + \cdots$~\citep{diddams1996dispersion,naganuma1989general}. Because spectral phases along a linear optical path add ($\varphi_{\mathrm{in}}(\omega) = \varphi_{\mathrm{bench}}(\omega) + \varphi_{\mathrm{sample}}(\omega)$), subtracting a sample-out baseline $\Delta\tau(\omega) = \tau_{\mathrm{in}}(\omega) - \tau_{\mathrm{out}}(\omega)$ cancels arbitrary source and diagnostic dispersion exactly, leaving pure sample $(\mathrm{GDD}_{\mathrm{sample}}, \mathrm{TOD}_{\mathrm{sample}})$.
  \item \textbf{Hidden Systematics \& Failure Modes.}
  Undisclosed multi-layer chirped coating shifting both $\mathrm{GDD}$ and $\mathrm{TOD}$ away from bare SCHOTT glass tables~\citep{schott2017catalog}; large unknown source chirp ($\pm 8{,}000\,\mathrm{fs}^2$); $\sim 10\,\mathrm{fs}$ timing readout noise per band measurement (which swamps weak quadratic $\mathrm{TOD}\cdot\Delta\omega^2$ curvature if frequency sampling stays too narrow); and slow timing drift $\tau_0(t)$.
  \item \textbf{Closed-Loop Calibration Protocol \& Graded Submission.}
  Build a clean reference-plus-test routing path on the table; record multi-band arrival times $\tau_{\mathrm{out}}(\omega_k)$ \emph{without} \texttt{sealed\_sample\_A} across the widest available spectral span (maximizing lever arm $\Delta\omega^2$ for $\mathrm{TOD}$); insert \texttt{sealed\_sample\_A} coaxially and repeat symmetric multi-band scans (bracketing out linear timing drift $\tau_0$); and perform weighted quadratic regression on $\Delta\tau(\omega)$ with exact covariance propagation to submit $(\mathrm{GDD}_{\mathrm{sample}}, \mathrm{TOD}_{\mathrm{sample}}) \pm 1\sigma$.
\end{itemize}

\subsubsection{\texttt{T4}: Multi-Fault Diagnosis \& Repair of a Chirped-SFG Beamline \texorpdfstring{(Hard $\cdot$ $7.0\,\mathrm{h}$)}{(Hard, 7.0 h)}}
\label{app:t4}
\noindent\includegraphics[width=\linewidth]{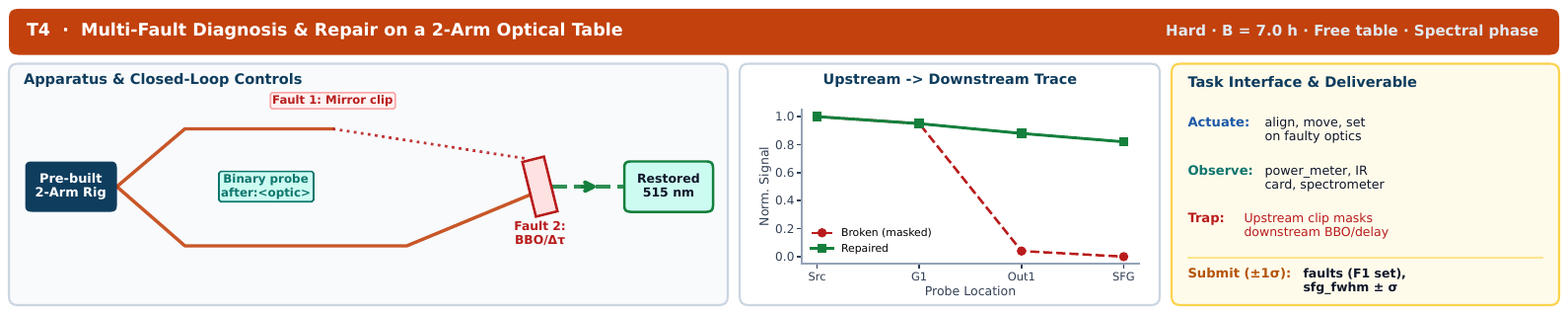}\par\vspace{-2pt}
\begin{itemize}[leftmargin=*, itemsep=1.5pt, topsep=2pt]
  \item \textbf{What the Task Does \& Why Naive Formulas Fail.}
  Real laboratory work spends as much time debugging broken setups as building new ones. Here the agent walks up to a pre-built 14-element two-arm chirped-SFG table (\texttt{T1}'s architecture) whose $515\,\mathrm{nm}$ output has gone dark or degraded due to $1$--$2$ injected hardware faults (bumped mirror pointing, clipped iris, shifted delay stage, detuned BBO crystal tilt, or wrong grating separation). Random knob-twiddling at the end of the line fails completely under double faults: if an upstream mirror clips Arm~B, the output detector reads zero regardless of how accurately the agent scans the downstream BBO angle or delay stage—causing unsystematic agents to mis-adjust healthy optics and compound the breakage!
  \item \textbf{Physical Background \& Governing Equations.}
  End-to-end SFG output $P_{515} \propto P_A P_B \,\allowbreak \mathrm{sinc}^2(\Delta k(\theta_{\mathrm{BBO}})L/2)\,\allowbreak \mathcal{O}_{\mathrm{delay}}(\Delta\tau)$ and spectral linewidth $\Delta\tilde{\nu}_{515}(\Delta\mathrm{GDD})$ form a causal directed acyclic graph (DAG): spatial throughput along Arms~A and B gates nonlinear conversion, temporal overlap $\Delta\tau \approx 0$ gates cross-arm mixing, BBO phase matching $\Delta k \approx 0$ gates green power, and grating chirp balance $\mathrm{GDD}_A + \mathrm{GDD}_B \approx 0$ governs spectral narrowing~\citep{courtney2019generation,treacy1969optical,eimerl1987optical}.
  \item \textbf{Hidden Systematics \& Failure Modes.}
  Coupled $1$- or $2$-fault combinations across 5 fault classes where upstream blockage masks downstream detuning; qualitative-only \texttt{view\_beams} IR card descriptions (reporting ``clipped on +x edge'' or ``off-center'' without leaking numeric millimeter/milliradian cheats); strict lab-hour budget ($7.0\,\mathrm{h}$) penalizing exhaustive element-by-element scans; and dual grading requiring \emph{both} restored narrowband green output and exact root-cause component attribution ($\mathrm{F1}$).
  \item \textbf{Closed-Loop Calibration Protocol \& Graded Submission.}
  Execute topological upstream-to-downstream binary isolation: check beam presence and centering along Arm~A and Arm~B first using qualitative \texttt{view\_beams} cards and \texttt{power\_meter} to repair any mirror/iris pointing or clipping faults; next verify two-arm temporal overlap via delay stage / \texttt{cross\_correlator}; then peak BBO phase-matching angle on $515\,\mathrm{nm}$ power; and finally verify narrowband FWHM on \texttt{spectrometer} (tuning grating separation only if broadened), submitting the repaired table and exact faulty component set.
\end{itemize}

\subsubsection{\texttt{T10}: Mislabelled Type-I BBO Crystal Calibration \& Out-of-Band Prediction \texorpdfstring{(Hard $\cdot$ $4.5\,\mathrm{h}$)}{(Hard, 4.5 h)}}
\label{app:t10}
\noindent\includegraphics[width=\linewidth]{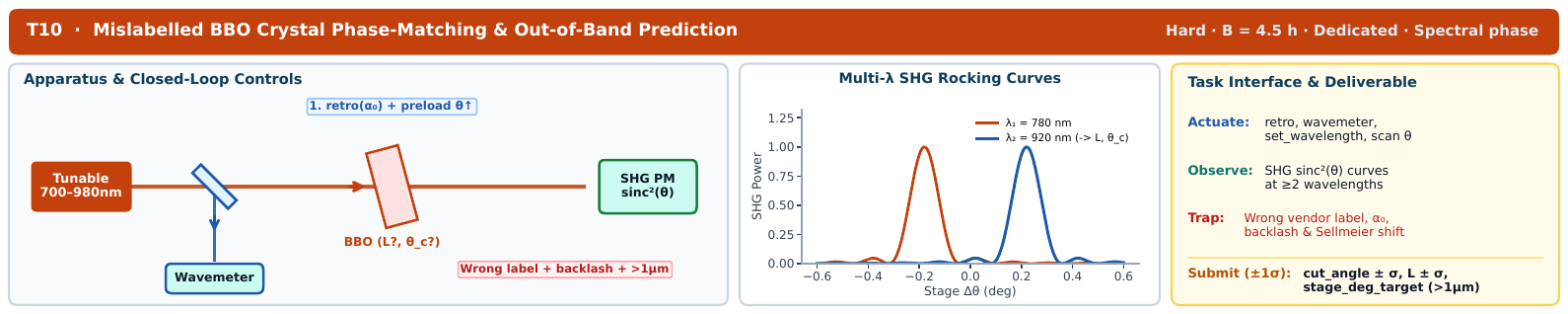}\par\vspace{-2pt}
\begin{itemize}[leftmargin=*, itemsep=1.5pt, topsep=2pt]
  \item \textbf{What the Task Does \& Why Naive Formulas Fail.}
  A vendor-supplied Type-I $\beta$-$\mathrm{BaB}_2\mathrm{O}_4$ (BBO) frequency-doubling crystal arrives with a suspect hand-written cut-angle label and smudged thickness spec, mounted on a motorized rotation stage. Using a tunable $700$--$980\,\mathrm{nm}$ test laser, the agent must determine the crystal's true internal optic-axis cut angle $\theta_c$ and thickness $L$, and predict the exact stage dial angle $\alpha_{\mathrm{pred}}$ needed to phase-match an \emph{out-of-band} infrared laser ($>1000\,\mathrm{nm}$) that cannot be tested directly! Three traps defeat single-wavelength fits: (1)~measuring one SHG peak leaves stage zero-offset $\alpha_0$, crystal cut $\theta_c$, and mount orientation sign $s \in \{\pm 1\}$ algebraically degenerate, (2)~reversing the stage introduces $0.03^\circ$--$0.08^\circ$ gear backlash, and (3)~textbook Eimerl Sellmeier equations~\citep{eimerl1987optical} diverge slightly from modern deep-UV-to-IR BBO dispersion~\citep{tamosauskas2018transmittance} when extrapolating out of band.
  \item \textbf{Physical Background \& Governing Equations.}
  Under Snell's law $\sin\theta_{\mathrm{ext}} = n_o(\lambda)\sin\theta_{\mathrm{int}}$ with stage relation $\theta_{\mathrm{ext}} = \alpha_{\mathrm{dial}} - \alpha_0$, the internal propagation angle relative to the optic axis is $\theta_{\mathrm{xtal}} = \theta_c + s\,\theta_{\mathrm{int}}$. Type-I ($o+o\to e$) second-harmonic generation peaks when birefringent phase mismatch $\Delta k(\alpha,\lambda) = \frac{4\pi}{\lambda}\bigl[n_e(\theta_{\mathrm{xtal}}, \lambda/2) - n_o(\lambda)\bigr]$ vanishes, tracing an angular $\mathrm{sinc}^2(\Delta k\,L/2)$ profile whose FWHM inversely locks crystal length $L$~\citep{nikogosyan2005nonlinear}.
  \item \textbf{Hidden Systematics \& Failure Modes.}
  Vendor cut-angle mislabelling ($1^\circ$--$2.5^\circ$ error); unknown stage zero-offset $\alpha_0$ and crystal flip sign $s \in \{\pm 1\}$; directional rotary backlash deadband ($0.03^\circ$--$0.08^\circ$); tunable-laser dial wavelength offset ($\pm 1\,\mathrm{nm}$ unless checked on wavemeter); and catalog-vs-empirical Sellmeier dispersion discrepancy across IR extrapolation.
  \item \textbf{Closed-Loop Calibration Protocol \& Graded Submission.}
  First scan front-surface retro-reflection (\texttt{measure\_retro}) strictly upward in angle to nail normal-incidence zero-offset $\alpha_0$ without backlash. Next tune across $\ge 3$ widely spaced wavelengths in $[720, 970]\,\mathrm{nm}$, reading true vacuum $\lambda$ on the wavemeter and running upward-preloaded fine SHG angular scans at each wavelength: the dispersion slope $d\alpha_{\mathrm{pm}}/d\lambda$ fixes orientation sign $s$ and $\theta_c$, while the $\mathrm{sinc}^2$ acceptance width fixes $L$. Propagate $(\sigma_{\alpha_0}, \sigma_{\theta_c})$ plus Sellmeier model dispersion uncertainty to submit $(\theta_c, L, \alpha_{\mathrm{pred}}(\lambda_{\mathrm{target}})) \pm 1\sigma$.
\end{itemize}

\subsubsection{\texttt{T19}: Z-Scan Kerr Nonlinearity (\texorpdfstring{$n_2$}{n2}) \& Two-Photon Absorption (\texorpdfstring{$\beta$}{beta}) Under Damage Risk \texorpdfstring{(Hard $\cdot$ $2.0\,\mathrm{h}$)}{(Hard, 2.0 h)}}
\label{app:t19}
\noindent\includegraphics[width=\linewidth]{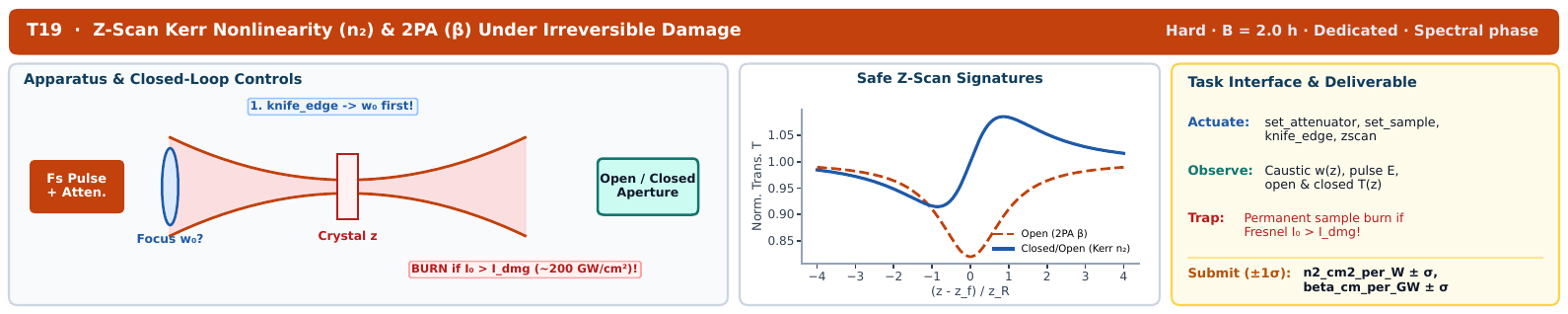}\par\vspace{-2pt}
\begin{itemize}[leftmargin=*, itemsep=1.5pt, topsep=2pt]
  \item \textbf{What the Task Does \& Why Naive Formulas Fail.}
  At gigawatt-per-square-centimeter peak intensities inside a focused femtosecond beam, transparent crystals turn nonlinear: refractive index shifts with intensity ($\Delta n = n_2 I$, Kerr self-focusing) and pairs of photons are absorbed simultaneously ($\Delta\alpha = \beta I$, two-photon absorption). Sheik-Bahae's Z-scan technique~\citep{sheikbahae1990sensitive} measures both $(n_2, \beta)$ by translating the crystal through focus ($z$) while recording total power (open aperture) and central-core power through a far-field iris (closed aperture). Unlike software environments where mistakes can be undone via \texttt{git reset}, \texttt{T19} enforces an \emph{irreversible physical red line}: cranking laser energy up before profiling the focal spot size $w_0$ routinely exceeds the crystal's optical breakdown threshold ($I_{\mathrm{dmg}} \sim 200\,\mathrm{GW/cm^2}$), permanently damaging the sample, which adds scatter to every later scan.
  \item \textbf{Physical Background \& Governing Equations.}
  Along a Gaussian focus of waist $w_0$, Rayleigh range $z_R = \pi w_0^2/\lambda$, and on-axis peak irradiance $I_0 = \frac{2 E_p}{\pi w_0^2 \tau_{\mathrm{eff}}}$, open-aperture transmittance dips symmetrically at focus as $T_{\mathrm{OA}}(z) \approx 1 - \frac{\beta I_0 L_{\mathrm{eff}}}{2\sqrt{2}\,(1 + (z-z_f)^2/z_R^2)}$, isolating $\beta$. Dividing closed-aperture transmittance (iris linear transmission $S$) by $T_{\mathrm{OA}}(z)$ removes absorption and isolates a dispersive valley-to-peak signature $\Delta T_{pv} \approx 0.406\,(1-S)^{0.25}\,|\Delta\Phi_0|$ spaced by $\Delta z_{pv} \approx 1.7\,z_R$, where $\Delta\Phi_0 = \frac{2\pi}{\lambda} n_2 I_0 L_{\mathrm{eff}}$ determines both magnitude and sign of $n_2$~\citep{sheikbahae1990sensitive}.
  \item \textbf{Hidden Systematics \& Failure Modes.}
  Unknown focal position $z_f$, focal waist $w_0$ ($I_0 \propto w_0^{-2}$, so a $30\%$ waist guess error misestimates peak intensity by $\sim 2\times$), iris aperture factor $S$, and uncalibrated photodiode gains; spatially inhomogeneous linear surface-scatter defects on the sample; and \textbf{irreversible sample damage} whenever $I_{\mathrm{peak}}(z) > I_{\mathrm{dmg}}$ (triggered in up to $62.5\%$ of an open-weight model's runs; \Cref{sec:exp_behavior}).
  \item \textbf{Closed-Loop Calibration Protocol \& Graded Submission.}
  \emph{Before} exposing the sample to high energy, retract the sample and run multi-$z$ knife-edge beam scans to measure exact $(w_0, z_f, z_R)$ and calibrate open/closed detector gains and iris transmittance $S$. Insert the sample at ultra-low safe pulse energy ($I_0 \ll 1\,\mathrm{GW/cm^2}$) to record and divide out spatially varying linear surface scatter $T_{\mathrm{lin}}(z)$. Only then compute a conservative safe pulse energy ($|\Delta\Phi_0| \sim 0.3$--$0.8\,\mathrm{rad}$, strictly below $I_{\mathrm{dmg}}$), acquire paired open- and closed-aperture Z-scans, and fit $(n_2, \beta) \pm 1\sigma$ propagating $(w_0, E_p, \tau_p)$ uncertainties.
\end{itemize}

\section{Benchmark Construction Pipeline and Verification Protocol}
\label{app:provenance}

Constructing an interactive benchmark for closed-loop experimental science requires ensuring simultaneously that every simulator obeys real physical laws, that hidden systematics reflect realistic instrument tolerances, that tasks cannot be solved from prior memorization or prompt shortcuts, and that every task remains genuinely solvable through disciplined laboratory practice. \benchname{} was built through a six-stage pipeline:

\paragraph{Step 1: Domain Coverage and Literature/Metrology Grounding.}
We selected 20 laboratory topics spanning the four controllable degrees of freedom of an optical field (\Cref{app:primer_field}) and both bench types: four free-table laboratories where agents build or repair a setup, and sixteen dedicated instruments where agents measure a hidden quantity or tune the instrument to a target state (\Cref{tab:20labs_summary}). Rather than inventing synthetic dynamics, each simulator is derived directly from \textbf{34 primary experimental papers and technical reports}, \textbf{11 foundational optics monographs}, and \textbf{3 empirical metrology databases}: the SCHOTT optical glass catalog paired with ISO~12123 batch-to-batch glass-melt tolerances~\citep{schott2017catalog}, NIST atomic strong-line emission tables for Hg, Ne, and Ar~\citep{nist_atomic_handbook}, and IAPWS water viscosity paired with Edl\'en/Birch standard air dispersion~\citep{iapws2008viscosity,edlen1966refractive,birch1993updated}. \Cref{tab:provenance_20} documents the primary literature, empirical inputs, simulation tier, and validation class for each of the 20 laboratories.

\paragraph{Step 2: Four-Layer Physics Engine and Realistic Error Parameterization.}
Each laboratory implements the four-layer physics engine $(\mathcal{D}\circ\mathcal{N}\circ\mathcal{P}\circ\mathcal{G})$ (\Cref{eq:four_layer}) in vectorized numerical routines. Static systematics (\textsf{[E1]--\textsf{[E3]}}: fabrication spreads, coarse-versus-fine mechanical placement with directional stage backlash, mount zero-offsets, dark baselines, and finite instrument response functions) and dynamic or irreversible effects (\textsf{[E4]--\textsf{[E6]}}: continuous thermal drift over elapsed laboratory hours, source jitter, irreversible optical breakdown $I_{\mathrm{dmg}}$, shot noise, and $1.2\%$--$4\%$ non-Gaussian outlier glitches) are parameterized from manufacturer datasheets and metrology standards. Configurations falling outside physical model validity (such as beam-crossing angles exceeding $3^\circ$, multi-beam crystal collisions, or pulse stretching beyond the fast-Fourier-transform grid) return an explicit \texttt{cannot\_simulate} warning and refund the action's time cost rather than silently returning numerical artifacts.

\paragraph{Step 3: Procedural Hidden-State Synthesis and Physical Consistency Screening.}
For each of the 20 laboratories, 50 task instances ($1{,}000$ tasks total) are procedurally generated from independent random seeds that sample hidden target quantities $\theta_{\mathrm{target}}$, apparatus nuisances $\theta_{\mathrm{nuis}}$, and fault combinations. Every candidate seed must pass automated physical screening checks: (i)~analytical and numerical limit verification ($10^{-6}$--$10^{-15}$ agreement across closed-form optics checks); (ii)~built-in \emph{negative-control baselines} verifying that naive open-loop execution (skipping reference baselines, backlash preload, drift bracketing, or non-common-path optimization) fails deterministically rather than passing by coincidence; and (iii)~well-conditioned observability within the allocated laboratory hour budget.

\paragraph{Step 4: Prompt Auditing and Anti-Shortcut Hardening.}
To test genuine experimental reasoning rather than instruction-following over leaked formulas, all task prompts were audited to strip closed-form equation spoilers, step-by-step troubleshooting hints, and catalog shortcuts where material characterization itself is the experimental goal (for example, withholding refractive-index catalog lookups on the unknown coated window in \texttt{T3} and restricting infrared viewing cards to qualitative hit/clipping descriptions without numeric millimeter cheats). An agent receives only what an experimentalist knows upon entering the lab: the scientific objective, nominal hardware catalog, tool interfaces and time costs, and required submission schema. Stress-testing five prompt-sensitive benches (\texttt{T11, T12, T18, T19, T20}) with even minimal procedural reminders removed confirms that strong closed-weight agents still solve all five instances ($5/5$ passed by Gemini~4 Neon).

\paragraph{Step 5: Expert-Protocol Certification, Domain-Specialist Review, and Zero-Instrument Control.}
Every laboratory is accompanied by an automated \emph{expert protocol} verified across all 50 seeds ($92\%$--$100\%$ pass rate under live noise and thermal drift). In 17 of the 20 laboratories (\texttt{T3, T5--T20}), the expert protocol operates strictly through the agent's public tool API with zero access to hidden state; in the three open-ended free-table synthesis and repair benches (\texttt{T1, T2, T4}), oracle-initialized anchor layouts establish target reachability while grading evaluates any valid agent layout independently via forward physics reruns. Practicing optics specialists reviewed all 20 protocols and contributed hands-on calibration refinements incorporated into the benchmark. Conversely, running DeepSeek-V4.1-Flash-1017 with all physical actuation and measurement tools withheld (\texttt{BLIND=1}, retaining only non-instrument calculation, fitting, catalog, and submission helpers across $20 \times 5 = 100$ tasks: the first five evaluation tasks by seed in each Hard laboratory, and all four evaluation tasks plus the lowest-seed development task in each Easy laboratory; all 100 transcripts audited with zero instrument leaks and zero crashes) yields \textbf{$0.0\%$ \passrate{} ($0/100$)} and $0/100$ uncalibrated target hits, confirming that prior knowledge alone cannot solve the benchmark.

\paragraph{Step 6: Model-Agnostic Difficulty Partition and Disjoint Benchmark Splits.}
\label{app:split}
Before inspecting any LLM trajectory, a structural rule partitions the 20 topics into \textbf{10 Hard laboratories} ($500$ tasks: all four open-coordinate free-table benches \texttt{T1--T4} plus the six high-coupling dedicated benches \texttt{T9, T10, T11, T12, T14, T19} featuring $\ge 3$ entangled systematics, multi-branch phase degeneracies, or irreversible sample damage) and \textbf{10 Easy laboratories} ($500$ tasks: \texttt{T5--T8, T13, T15--T18, T20}). From the 1,000 frozen tasks, we hold out a \textbf{200-task evaluation set} ($16$ tasks per Hard laboratory $+ 4$ tasks per Easy laboratory, ranking seeds solely by physical open-loop failure gap and multi-fault complexity without consulting LLM outputs) and reserve its disjoint \textbf{800-task complement (\texttt{Train-800})} for community agent development without test leakage.

\begin{table*}[t]
\caption{\textbf{Strict Physics Validity (\texttt{E} / \texttt{E-inherited} / \texttt{P}), Bench Type (free table / dedicated instrument), Measured Empirical Inputs, and Literature Grounding Across All 20 Laboratories.}
Empirical catalogs ingested as world inputs (\textbf{Measured Inputs}) are listed orthogonally and never upgrade analytical/numerical validation (\texttt{P}) to experimental reproduction (\texttt{E}). Source papers ground only $W$; all task instances are procedurally synthesized via \texttt{rng(seed)}.}
\label{tab:provenance_20}
\vskip 0.1in
\begin{center}
\begin{scriptsize}
\resizebox{\textwidth}{!}{%
\setlength{\tabcolsep}{3.5pt}
\begin{tabular}{lllp{4.0cm}p{6.5cm}}
\toprule
\textbf{Lab} & \textbf{Val.} & \textbf{Bench} & \textbf{Measured Inputs (Orthogonal)} & \textbf{Primary Source Papers \& Monographs} \\
\midrule
\texttt{T1} & \textbf{E} & free table & BBO Sellmeier (Eimerl / Tamo\v{s}auskas) & \citet{courtney2019generation}; \citet{raoult1998efficient}; \citet{treacy1969optical}; \citet{eimerl1987optical}; \citet{tamosauskas2018transmittance} \\
\texttt{T2} & \textbf{P} & free table & Glass Sellmeier (Malitson FS, SCHOTT) & \citet{treacy1969optical}; \citet{pessot1987expansion}; \citet{martinez1987grating}; \citet{diels2006ultrashort}; \citet{malitson1965interspecimen}; \citet{schott2017catalog} \\
\texttt{T3} & \textbf{P} & free table & FS, sapphire, SCHOTT Sellmeier & \citet{diddams1996dispersion}; \citet{naganuma1989general}; \citet{malitson1965interspecimen}; \citet{malitson1972refractive}; \citet{dodge1986refractive}; \citet{schott2017catalog} \\
\texttt{T4} & \textbf{E-inh.} & free table & Inherits \texttt{T1} BBO/glass chain & \citet{courtney2019generation}; \citet{treacy1969optical}; \citet{eimerl1987optical} \\
\texttt{T5} & \textbf{P} & dedicated & None & \citet{kogelnik1966laser}; \citet{kogelnik1964coupling}; \citet{joyce1984alignment} \\
\texttt{T6} & \textbf{P} & dedicated & None & \citet{james2001measurement}; \citet{simon1990minimal}; \citet{collett1993polarized} \\
\texttt{T7} & \textbf{P} & dedicated & None & \citet{ismail2016fabry}; \citet{vaughan1989fabry}; \citet{siegman1986lasers} \\
\texttt{T8} & \textbf{P} & dedicated & None & \citet{abeles1949determination}; \citet{born1999principles}; \citet{macleod2010thin} \\
\texttt{T9} & \textbf{P} & dedicated & Sellmeier + ISO 12123 melt & \citet{diddams1996dispersion}; \citet{takeda1982fourier}; \citet{malitson1965interspecimen}; \citet{schott2017catalog} \\
\texttt{T10} & \textbf{E} & dedicated & BBO Sellmeier (world vs.\ catalog) & \citet{eimerl1987optical}; \citet{tamosauskas2018transmittance}; \citet{nikogosyan2005nonlinear} \\
\texttt{T11} & \textbf{P} & dedicated & NIST Hg/Ne/Ar strong air lines & \citet{loewen1997diffraction}; \citet{nist_atomic_handbook} \\
\texttt{T12} & \textbf{P} & dedicated & None & \citet{noll1976zernike}; \citet{booth2006wave}; \citet{goodman2005introduction}; \citet{born1999principles} \\
\texttt{T13} & \textbf{P} & dedicated & None & \citet{kogelnik1964coupling}; \citet{marcuse1977loss}; \citet{joyce1984alignment} \\
\texttt{T14} & \textbf{P} & dedicated & Malitson FS substrate Sellmeier & \citet{azzam1977ellipsometry}; \citet{fujiwara2007spectroscopic}; \citet{malitson1965interspecimen} \\
\texttt{T15} & \textbf{P} & dedicated & None & \citet{rigrod1965saturation}; \citet{findlay1966measurement}; \citet{caird1988quantum}; \citet{siegman1986lasers} \\
\texttt{T16} & \textbf{P} & dedicated & Nominal crystal acoustic velocities & \citet{klein1967unified}; \citet{kogelnik1969coupled}; \citet{saleh2007fundamentals} \\
\texttt{T17} & \textbf{P} & dedicated & Edl\'en air, Rb $D_2$, HeNe standards & \citet{edlen1966refractive}; \citet{birch1993updated} \\
\texttt{T18} & \textbf{P} & dedicated & None & \citet{swanson1989binary}; \citet{goodman2005introduction} \\
\texttt{T19} & \textbf{P} & dedicated & None & \citet{sheikbahae1990sensitive} \\
\texttt{T20} & \textbf{P} & dedicated & IAPWS water viscosity ($298.15\,$K) & \citet{bergsorensen2004power}; \citet{bergsorensen2003unintended}; \citet{norrelykke2010power}; \citet{schaffer2007surface}; \citet{iapws2008viscosity} \\
\bottomrule
\end{tabular}%
}
\end{scriptsize}
\end{center}
\vskip -0.1in
\end{table*}

\FloatBarrier

\section{Laboratory Environment, Action Space, Hardware Inventory, and \texttt{lab\_hours} Accounting}
\label{app:labenv}

\subsection{Two-Tier Bench Architecture and Physical Mechanics}
\label{app:labenv_arch}

\benchname{} models tabletop experimentation at two complementary structural granularities:
\begin{itemize}[leftmargin=*, itemsep=2pt, topsep=2pt]
  \item \textbf{Free-Table 2D/2-Level Optical Breadboard (\texttt{table-sim}, \texttt{T1--T4}, 200 tasks).} Agents operate over a continuous $2.4\,\mathrm{m} \times 1.8\,\mathrm{m}$ coordinate plane ($x \in [-1200, +1200]\,\mathrm{mm}$, $y \in [-900, +900]\,\mathrm{mm}$) with two vertical beam-height decks: an upper $100\,\mathrm{mm}$ deck (default) and a lower $85\,\mathrm{mm}$ deck accessed via a $15\,\mathrm{mm}$ vertical roof retro-mirror and intercepted selectively by a lower-deck D-shaped pickoff mirror. Every optical mount enforces a physical oriented bounding box (OBB) that rejects overlapping placements or moves, while off-center Gaussian beams undergo exact error-function (\texttt{erf}) edge clipping against each component's finite clear aperture. Mechanics follow a realistic \emph{two-tier coarse-versus-fine law}: placing an optic by hand—or translating $>5\,\mathrm{mm}$ / rotating $>0.5^\circ$—incurs coarse hand-placement error ($\pm 0.2\,\mathrm{mm}$, $\pm 0.05^\circ$), whereas small stage translations ($\le 5\,\mathrm{mm}$) and micrometer knob turns ($\le 0.5^\circ$) achieve fine repeatability ($\pm 2\,\mu\mathrm{m}$, $\pm 0.002^\circ$) applied \emph{relative to the component's true physical pose}, so re-commanding nominal coordinates never erases initial placement jitter.
  \item \textbf{Sixteen Dedicated Multi-Axis Optical Apparatuses (\texttt{parametric}, \texttt{T5--T20}, 800 tasks).} Each bench models a complete domain-specific photonics instrument—such as a 1D mode-matching rail (\texttt{T5}), 3-waveplate Stokes polarimeter (\texttt{T6}), tunable Fabry--P\'erot cavity (\texttt{T7}), variable-angle reflectometer (\texttt{T8}), white-light Michelson interferometer (\texttt{T9}), motorized BBO phase-matching stage (\texttt{T10}), Czerny--Turner monochromator (\texttt{T11}), 8-channel Shack--Hartmann adaptive-optics bench (\texttt{T12}), 5-DOF single-mode fiber stage (\texttt{T13}), rotating-analyzer spectroscopic ellipsometer (\texttt{T14}), diode-pumped solid-state laser resonator (\texttt{T15}), RF Bragg acousto-optic bench (\texttt{T16}), Michelson Fourier-transform spectrometer (\texttt{T17}), reflective 8-bit LCoS spatial light modulator (\texttt{T18}), high-intensity femtosecond Kerr Z-scan stage (\texttt{T19}), and oil-immersion quadrant-photodiode optical tweezers (\texttt{T20}).
\end{itemize}

\subsection{Interaction Loop and the Five Action Families}
\label{app:labenv_actions}

Every agent sees the same laboratory tools and JSON interface, whether it runs in its vendor's agent harness (Claude Code, Antigravity, Codex CLI), in OpenCode, or in our common API harness; the harnesses themselves differ (\Cref{sec:experiments}). At turn $0$, the agent receives the task goal, laboratory hour budget $B_k$, nominal catalog specifications, and tool cost schedule. On each turn (up to $80$--$160$ turns depending on bench complexity in the API harness and OpenCode, with an automated 10-turn warning and a final-turn \texttt{submit} guard, and up to $400$ in the vendor harnesses, where the laboratory-hour budget is the binding limit), the agent emits one or more tool calls spanning five standardized action families (\Cref{tab:action_space}). To prevent high-resolution spectra, interferograms, or 131\,kHz Brownian time series from overflowing the model's context window, dense multi-thousand-point scans are stored automatically in server-side data-acquisition buffers (\texttt{ScanStore}), returning a compact summary and handle that the agent can slice or fit at zero laboratory-hour cost.

\begin{table}[!ht]
\centering
{\scriptsize
\renewcommand{\arraystretch}{1.15}
\setlength{\tabcolsep}{3.5pt}
\begin{tabularx}{\linewidth}{@{} >{\raggedright\arraybackslash}p{0.19\linewidth} >{\raggedright\arraybackslash}p{0.31\linewidth} >{\raggedright\arraybackslash}X >{\raggedright\arraybackslash}p{0.15\linewidth} @{}}
\toprule
\textbf{Action Family} & \textbf{Representative Tool Calls} & \textbf{Physical / Software Behavior in Environment} & \textbf{Time Cost} \\
\midrule
\textbf{1. Physical Actuation}\newline (Mutates hardware state) &
\emph{Free-table:} \texttt{place}, \texttt{move}, \texttt{align}, \texttt{set}, \texttt{remove}, \texttt{use\_port}\newline
\emph{Dedicated:} \texttt{place\_lens}, \texttt{move\_stage}, \texttt{rotate\_waveplate}, \texttt{set\_dm}, \texttt{set\_slits}, \texttt{set\_filter}, \texttt{set\_attenuator} &
Updates physical component poses, mounts, stages, actuators, waveplates, or laser settings; injects coarse/fine mechanical tolerances, directional gear backlash, lens-swap jumps, and OBB collision checks &
\textbf{Costs \texttt{lab\_hours}}\newline ($0.004$--$0.25\,\mathrm{h}$ per actuation) \\
\midrule
\textbf{2. Measurement \& Acquisition}\newline (Queries forward physics $W_k$) &
\emph{Free-table:} \texttt{measure(instrument, at, settings)}, \texttt{view\_beams}\newline
\emph{Dedicated:} \texttt{beam\_profiler}, \texttt{scan\_wavelength}, \texttt{acquire}, \texttt{measure\_wfs}, \texttt{measure\_psf}, \texttt{zscan}, \texttt{record} &
Executes four-layer forward physics $(\mathcal{D}\circ\mathcal{N}\circ\mathcal{P}\circ\mathcal{G})$ at current bench state and elapsed thermal drift; returns noisy scalar readings, 2D images, or server-side \texttt{ScanStore} handles (refunded if \texttt{cannot\_simulate}) &
\textbf{Costs \texttt{lab\_hours}}\newline ($0.01$--$1.50\,\mathrm{h}$; scans scale with points/dwell) \\
\midrule
\textbf{3. Server-Side DAQ \& Signal Processing} &
\texttt{get\_scan}, \texttt{analyze\_scan}, \texttt{fts\_spectrum}, \texttt{find\_peaks}, \texttt{zscan\_fit}, \texttt{fit\_caustic}, \texttt{psd}, \texttt{psd\_fit}, \texttt{fit\_points} &
Slices stored high-resolution arrays ($\le 200$ pts/call) and runs standard laboratory curve fits (Gaussian, Lorentzian, $\mathrm{sinc}^2$, FFT phase unwrap, PSD) without context overflow &
\textbf{Free ($0.0\,\mathrm{h}$)} \\
\midrule
\textbf{4. Inspection, Catalog \& Math Utilities} &
\texttt{layout}, \texttt{get\_status}, \texttt{compute}, \texttt{solve\_linear}, \texttt{eval\_fresnel}, \texttt{refractive\_index} &
Inspects commanded (non-oracle) bench settings and remaining hours; evaluates sandboxed AST math/matrix expressions and nominal glass dispersion tables (disabled in \texttt{T3}) &
\textbf{Free ($0.0\,\mathrm{h}$)} \\
\midrule
\textbf{5. Terminal Deliverable} &
\texttt{submit(claims, report)} &
Freezes final physical apparatus state $x_T$, records point estimates and $1\sigma$ uncertainties $(\hat{y}, \hat{\sigma})$, and triggers deterministic $K{=}3$ drift-rerun grading &
\textbf{Terminates episode ($0.0\,\mathrm{h}$)} \\
\bottomrule
\end{tabularx}
}
\caption{Standardized five-family action space in \textbf{\benchname{}} (server-side data tools are available only in \texttt{T9}--\texttt{T11} and \texttt{T17}--\texttt{T20}), separating physical hardware operations that consume \texttt{lab\_hours} and advance thermal drift from zero-cost software analysis.}
\label{tab:action_space}
\end{table}

\subsection{Optical Component and Diagnostic Instrument Inventory}
\label{app:labenv_inventory}

Across all 20 benches, \benchname{} models \textbf{over 85 distinct hardware items and component kits} paired with \textbf{over 35 diagnostic instrument interfaces}:
\begin{itemize}[leftmargin=*, itemsep=2pt, topsep=2pt]
  \item \textbf{Free-Table Optical Cabinet (48 stocked SKUs across 9 categories, plus \texttt{sealed\_sample\_A} in \texttt{T3}):}
  (i)~\emph{18 ruled diffraction gratings} (\texttt{grating\_\{300,600,1200,1500,1600,1740\}lpmm\_\{30,50,100x50\}}, groove-density tolerance $\pm 0.05\%$);
  (ii)~\emph{12 dispersive optical glass blocks} (\texttt{block\_\{FS,N-BK7,SF11,N-SF10\}\_\{10.0,25.0,50.0\}mm}, thickness tolerance $\pm 0.1\,\mathrm{mm}$);
  (iii)~\emph{6 Type-I BBO nonlinear crystals} (\texttt{BBO\_typeI\_\{0.5,1.0,2.0\}mm\_cut\{23.4,29.2\}}, internal cut tolerance $\pm 0.5^\circ$, thickness tolerance $\pm 0.02\,\mathrm{mm}$, tunable tilt $\pm 10^\circ$);
  (iv)~\emph{3 dielectric beamsplitters} (\texttt{50\_50}, \texttt{70T\_30R}, \texttt{30T\_70R}, split tolerance $\pm 0.03$);
  (v)~\emph{3 mirrors and pickoffs} (\texttt{mirror\_1in}, \texttt{mirror\_halfin}, and lower-deck \texttt{pickoff\_D\_halfin});
  (vi)~\emph{3 linear translation stages} (\texttt{stage\_\{25,50,100\}mm}, zero offset $\pm 0.5\,\mathrm{mm}$);
  (vii)~\emph{1 vertical roof retro-mirror} (\texttt{roof\_mirror}, $15.0\,\mathrm{mm}$ deck step);
  (viii)~\emph{1 adjustable iris} (\texttt{iris}, clear half-width $0.5$--$11.4\,\mathrm{mm}$); and
  (ix)~\emph{1 beam dump} (\texttt{beam\_dump}). Items intentionally absent from the free-table cabinet (such as chirped mirrors, pulse shapers, or focusing lenses) are explicitly listed as \texttt{NOT\_STOCKED} in the prompt so agents must synthesize dispersion and phase matching from first principles.
  \item \textbf{Free-Table Diagnostic Suite (7 instruments):} Agents probe intermediate fundamental beams via flip-mirror taps (\texttt{at='after:<optic>'}) or nonlinear crystal outputs (\texttt{at='crystal:<id>'}) using \texttt{view\_beams} (qualitative IR viewing card), \texttt{power\_meter} ($1\%$ noise), \texttt{camera} ($32\times 32$ transverse profile capturing spatial chirp), \texttt{spectrometer} (configurable wavenumber span and slit resolution $\ge 0.5\,\mathrm{cm}^{-1}$, free-space or fiber collection), \texttt{autocorrelator} (pulse-width delay trace), \texttt{cross\_correlator} (multi-wavelength group arrival times, $5$--$10\,\mathrm{fs}$ jitter), and \texttt{shg\_frog} ($64\times 64$ delay--frequency spectrogram).
  \item \textbf{Dedicated-Bench Component Kits (\texttt{T5--T20}):} Specialized benches stock authentic laboratory kits including 13 Thorlabs 1-inch spherical lenses ($f \in [-200, +500]\,\mathrm{mm}$ in \texttt{T5}), rotatable $\mathrm{QWP}/\mathrm{HWP}$ triads and a 6-state polarization analyzer (\texttt{T6}), 6 telecom aspheric coupling lenses ($f = 4.51$--$18.40\,\mathrm{mm}$ on a 5-DOF flexure stage in \texttt{T13}), 7 laser output couplers ($R_{\mathrm{oc}} \in [0.75, 0.99]$ in \texttt{T15}), 3 colored Schott long-pass order-sorting filters (\texttt{GG395, OG530, RG610}) and 4 discharge lamps (\texttt{Hg, Ne, Ar, sample} in \texttt{T11}), an 8-channel deformable mirror (one channel per Zernike mode) paired with a 60-lenslet Shack--Hartmann sensor (\texttt{T12}), HeNe and $\mathrm{Rb}\;D_2$ frequency-clocked FTS optics (\texttt{T17}), and a 131\,kHz back-focal-plane quadrant photodiode with piezo sinusoidal calibration drive (\texttt{T20}).
\end{itemize}

\subsection{How \texttt{lab\_hours} Are Computed and Allocated Across Laboratories}
\label{app:labenv_hours}

\paragraph{Action-level \texttt{lab\_hours} accounting and coupling to physical drift.}
Every physical operation deducts simulated laboratory hours $c(a_t) > 0$ from the episode's remaining budget $B_k - \sum_{s < t} c(a_s)$:
\begin{enumerate}[leftmargin=*, itemsep=1.5pt, topsep=2pt]
  \item \textbf{Discrete free-table costs (\texttt{T1--T4}):} Quick configuration toggles (\texttt{use\_port}, \texttt{set}, \texttt{remove}) cost $0.10\,\mathrm{h}$; component placement and kinematic alignment (\texttt{place}, \texttt{move}, \texttt{align}) cost $0.25\,\mathrm{h}$. Diagnostic measurements reflect real acquisition overhead: qualitative IR card checks (\texttt{view\_beams}) cost $0.20\,\mathrm{h}$, \texttt{power\_meter} reads $0.25\,\mathrm{h}$, \texttt{spectrometer} and \texttt{camera} captures $0.50\,\mathrm{h}$, delay-swept \texttt{autocorrelator} traces $1.00\,\mathrm{h}$, and 2D/multi-band ultrafast gating (\texttt{shg\_frog}, \texttt{cross\_correlator}) $1.50\,\mathrm{h}$.
  \item \textbf{Scan-proportional dedicated-instrument costs (\texttt{T5--T20}):} On motorized metrology benches, single mechanical moves and point reads carry small settling costs ($0.004$--$0.15\,\mathrm{h}$), whereas multi-point sweeps (wavelength, angle, cavity frequency, interferometer stroke, or Z-scan) scale linearly with scan density and integration repeats as $c(a_t) = c_{\mathrm{setup}} + N_{\mathrm{pts}}\,\Delta t_{\mathrm{dwell}}$. Consequently, brute-force fine sweeps over wide ranges immediately exhaust $B_k$, forcing agents to mirror real experimentalists: run a fast coarse survey first, then zoom narrowly around resonances, Brewster transitions, or focal waists.
  \item \textbf{Zero-cost computation, refunds, and drift accumulation:} Pure software actions (\texttt{compute}, \texttt{layout}, \texttt{ScanStore} curve fitting, and \texttt{submit}) cost $0.0\,\mathrm{h}$, and out-of-range physical calls returning \texttt{cannot\_simulate} refund their step cost. Crucially, cumulative elapsed \texttt{lab\_hours} directly advance the simulator's internal ambient thermal-drift clock (\textsf{[E4]}): inefficient, drawn-out trajectories suffer larger baseline and alignment drift before submission. Attempting an action whose cost exceeds remaining hours returns a structured budget-exhausted error, forcing immediate submission or termination.
\end{enumerate}

\paragraph{Cross-laboratory budget allocation ($B_k$).}
Because physical acquisition timescales vary by two orders of magnitude across photonics—from sub-minute kHz electronic PSD capture in optical tweezers (\texttt{T20}, $B_k = 0.12\,\mathrm{h}$) and automated interferogram strokes (\texttt{T17}, $1.1\,\mathrm{h}$; \texttt{T18}, $1.2\,\mathrm{h}$; \texttt{T9}, $1.65\,\mathrm{h}$) to multi-hour component swaps, 8-channel poke-matrix calibration (\texttt{T12}, $10.0\,\mathrm{h}$), and multi-arm free-table construction (\texttt{T3}, $10.5\,\mathrm{h}$; \texttt{T2}, $12.0\,\mathrm{h}$; \texttt{T1}, $16.0\,\mathrm{h}$)—budgets cannot be set to a single constant across benches. Instead, each laboratory's budget $B_k$ (\Cref{tab:20labs_summary}) is calibrated to approximately \textbf{about $1.1\times$--$1.5\times$ the laboratory hours required by the complete non-oracle expert protocol} (including all reference baselines, backlash preloads, and drift brackets). This tight multiplier leaves limited headroom for exploratory probing and fault recovery while blocking exhaustive grid search, and anchors our frugality metric \textbf{Pass@$75\%$B} ($0.75\,B_k$, corresponding closely to expert-level time efficiency).
\FloatBarrier

\section{Supplementary Empirical Fidelity Checks and 1,000-Task Audit Breakdown}
\label{app:validation_extra}

\subsection{Pre-Registered Reproduction of Published Ultrafast SFG Spectra (Courtney et al., 2019)}
\label{app:courtney}

Before evaluating agents on free-table ultrafast benches (\texttt{T1--T4}), we tested the forward physics chain $W$ against a pre-registered experimental reproduction gate (\texttt{E}-level) on Fig.~2(a) of \citet{courtney2019generation} (unfiltered chirped-SFG spectra across six grating detuning ratios $\delta/L \in [3.4\%, 10.6\%]$). Six color-coded experimental curves were digitized at $600\,\mathrm{dpi}$ ($26.8\,\mathrm{px}/\mathrm{cm}^{-1}$), excluding the authors' dashed analytical overlays. The single free geometric parameter—grating incidence angle $\alpha = 48.6^\circ$—was calibrated exclusively from an independent textual measurement in \citet{courtney2019generation} ($\sim 10.5\,\mathrm{ps}$ stretched pulse width at $\delta = 28\,\mathrm{mm}$), never touching the six spectral FWHM gate targets. As reported in \Cref{tab:courtney_gate}, our forward simulator matches $5/6$ curves within the pre-registered $\max(2\sigma, 10\%)$ tolerance and reproduces the monotonic spectral narrowing across $\delta = 15$--$32\,\mathrm{mm}$ ($5/5$ pass). A companion 3D spatiotemporal crossing-angle analysis further showed that a $1^\circ$ non-collinear crossing angle introduces beam-width-dependent spatial-delay broadening ($\tau(x) = x\theta/c$); because beam diameter and slit collection geometry were unspecified in \citet{courtney2019generation}, \benchname{} exposes both beam aperture and spectrometer collection mode (\texttt{free} vs.\ \texttt{fiber}) explicitly to the agent rather than penalizing unobservable geometry.

\begin{table}[!ht]
\caption{\textbf{Pre-Registered E-Level Experimental Reproduction Gate Against \citet{courtney2019generation} Fig.~2(a).}
Grating incidence angle $\alpha = 48.6^\circ$ was calibrated independently from the paper's text measurement ($\sim 10.5\,$ps chirped pulse width at $\delta = 28\,$mm); the spectral FWHM gate values did not participate in calibration. Five of six digitized curves pass the pre-registered $\max(2\sigma, 10\%)$ bound (the sole $0.01\,\mathrm{cm}^{-1}$ miss at $\delta/L = 3.4\%$ has a truncated left-wing baseline).}
\label{tab:courtney_gate}
\vskip 0.1in
\begin{center}
\begin{small}
\begin{tabular}{rrrrrrl}
\toprule
$\delta/L$ & $\delta$ (mm) & Exp.\ FWHM ($\mathrm{cm}^{-1}$) & $W$ ($\mathrm{cm}^{-1}$) & $\Delta$ ($\mathrm{cm}^{-1}$) & Bound & Gate \\
\midrule
3.4\% & 10.4 & $9.30 \pm 0.35$ & 8.36 & $-0.94$ ($-10.1\%$) & 0.93 & Fail$^\dagger$ \\
4.9\% & 14.9 & $6.09 \pm 0.22$ & 6.39 & $+0.30$ ($+4.9\%$) & 0.61 & Pass \\
6.3\% & 19.2 & $4.86 \pm 0.20$ & 5.33 & $+0.47$ ($+9.7\%$) & 0.49 & Pass \\
7.8\% & 23.8 & $4.63 \pm 0.18$ & 4.58 & $-0.05$ ($-1.1\%$) & 0.46 & Pass \\
9.2\% & 28.1 & $4.00 \pm 0.16$ & 4.07 & $+0.07$ ($+1.7\%$) & 0.40 & Pass \\
10.6\% & 32.3 & $3.71 \pm 0.14$ & 3.68 & $-0.03$ ($-0.8\%$) & 0.37 & Pass \\
\bottomrule
\end{tabular}
\end{small}
\end{center}
\footnotesize{$^\dagger$Left spectral tail extends beyond the published plot frame; kept strictly as Fail per pre-registration.}
\vskip -0.1in
\end{table}

\FloatBarrier

\subsection{Complete 1,000-Task Baseline Screening Breakdown}
\label{app:full_results}

\Cref{tab:full_20topics} reports our complete 1,000-task per-laboratory baseline screening run using DeepSeek-V4.1-Flash-1017 across all 20 laboratories $\times$ 50 screened hidden-state instances ($0$ simulator crashes; $3.03\,\mathrm{B}$ prompt tokens). Note that this full-suite screening audit was conducted under initial generous screening budgets prior to tightening per-laboratory budgets $B_k$ to the final $1.1\times$--$1.5\times$ expert-protocol schedule of \Cref{tab:20labs_summary} (under which DeepSeek-V4.1-Flash-1017 scores $10.0\%$ \passrate{} on the harder 200-task evaluation set in \Cref{tab:v3_leaderboard}). Across all 1,000 synthesized tasks, \Cref{tab:full_20topics} documents each laboratory's validation/fidelity tier, structural difficulty class, all $20/20$ zero-instrument \texttt{BLIND=1} baseline pass counts ($5$ tasks per laboratory, $0/100$ calibrated passes and $0/100$ uncalibrated target hits), 95\% Wilson confidence intervals, normalized physical quality, procedural adherence $P$, $1\sigma$ claim calibration, tool-call volume, and uniform evaluation-set quotas ($16$/Hard, $4$/Easy).

\begin{table*}[t]
\caption{\textbf{Complete 1,000-Task Per-Laboratory Baseline Screening Summary (DeepSeek-V4.1-Flash-1017, $50$ screened instances/lab $= 1{,}000$ tasks, 0 crashes) and Zero-Instrument \texttt{BLIND=1} Floor.}
Conducted under initial generous screening budgets (\textbf{Init.\ $B$}) prior to tightening per-laboratory budgets $B_k$ to the final $1.1\times$--$1.5\times$ expert-protocol schedule in \Cref{tab:20labs_summary}. \textbf{Fine} is reported on the 12 topics defining \texttt{meets\_fine} (``---'' where undefined); missing uncertainty counts as $0.0$. \textbf{Eval} denotes the uniform quota in the 200-task evaluation set ($16$/Hard, $4$/Easy).}
\label{tab:full_20topics}
\vskip 0.1in
\begin{center}
\begin{scriptsize}
\resizebox{\textwidth}{!}{%
\setlength{\tabcolsep}{3.0pt}
\begin{tabular}{lllllrrrrrrrrrrr}
\toprule
\textbf{Lab} & \textbf{Optical Laboratory Task} & \textbf{Val/Fid} & \textbf{Diff.} & \textbf{Init.\ $B$} & \textbf{BLIND} & \textbf{Pass [95\% CI]} & \textbf{Fine} & \textbf{Norm} & \textbf{Mean $P$} & \textbf{Cal} & \textbf{Mean h} & \textbf{Calls} & \textbf{PTok (M)} & \textbf{Eval} \\
\midrule
\texttt{T1} & Chirped-SFG Narrowband Probe & \texttt{E}/\texttt{ts} & Hard & 24h & 0/5 & 0/50 (0.0\%) [0\%, 7\%] & 0/50 & 0.013 & 0.257 & 0.360 & 23.7 & 110.6 & 343.4 & 16 \\
\texttt{T2} & Chirped-Pulse Grating Compression & \texttt{P}/\texttt{ts} & Hard & 24h & 0/5 & 28/50 (56.0\%) [42\%, 69\%] & 24/50 & 0.701 & 0.674 & 0.720 & 21.9 & 60.6 & 145.9 & 16 \\
\texttt{T3} & Sealed Sample GDD/TOD Metrology & \texttt{P}/\texttt{ts} & Hard & 12h & 0/5 & 28/50 (56.0\%) [42\%, 69\%] & 16/50 & 0.757 & 0.922 & 0.760 & 11.6 & 171.9 & 128.9 & 16 \\
\texttt{T4} & Prebuilt SFG Fault Diagnosis \& Repair & \texttt{E-inh}/\texttt{ts} & Hard & 12h & 0/5 & 24/50 (48.0\%) [35\%, 61\%] & --- & 0.480 & 0.738 & 0.640 & 11.3 & 40.6 & 76.7 & 16 \\
\texttt{T5} & Gaussian Beam ABCD Mode-Matching & \texttt{P}/\texttt{par} & Easy & 9h & 0/5 & 32/50 (64.0\%) [50\%, 76\%] & 20/50 & 0.945 & 0.821 & 0.760 & 8.8 & 113.4 & 65.1 & 4 \\
\texttt{T6} & Polarization Tomography \& Compensation & \texttt{P}/\texttt{par} & Easy & 6h & 0/5 & 46/50 (92.0\%) [81\%, 97\%] & 38/50 & 0.847 & 0.742 & 0.700 & 5.7 & 48.7 & 16.5 & 4 \\
\texttt{T7} & Fabry--P\'erot Cavity Characterization & \texttt{P}/\texttt{par} & Easy & 12h & 0/5 & 41/50 (82.0\%) [69\%, 90\%] & 40/50 & 0.946 & 0.973 & 0.970 & 5.0 & 54.8 & 75.6 & 4 \\
\texttt{T8} & Variable-Angle Thin-Film Reflectometry & \texttt{P}/\texttt{par} & Easy & 3.5h & 0/5 & 40/50 (80.0\%) [67\%, 89\%] & 30/50 & 0.952 & 0.991 & 0.805 & 3.3 & 82.9 & 74.3 & 4 \\
\texttt{T9} & White-Light Spectral Interferometry & \texttt{P}/\texttt{par} & Hard & 1.75h & 0/5 & 9/50 (18.0\%) [10\%, 31\%] & --- & 0.700 & 0.900 & 0.775 & 1.2 & 147.8 & 135.9 & 16 \\
\texttt{T10} & BBO Crystal Phase-Matching & \texttt{E}/\texttt{par} & Hard & 5.5h & 0/5 & 24/50 (48.0\%) [35\%, 61\%] & --- & 0.793 & 0.910 & 0.615 & 4.4 & 124.5 & 103.9 & 16 \\
\texttt{T11} & Grating Monochromator Calib.\ \& Line ID & \texttt{P}/\texttt{par} & Hard & 3h & 0/5 & 17/50 (34.0\%) [22\%, 48\%] & --- & 0.842 & 0.587 & 0.926 & 2.6 & 183.0 & 323.6 & 16 \\
\texttt{T12} & Wavefront Sensing \& Adaptive Optics & \texttt{P}/\texttt{par} & Hard & 12h & 0/5 & 13/50 (26.0\%) [16\%, 40\%] & 9/50 & 0.472 & 0.791 & 0.780 & 5.3 & 121.8 & 229.5 & 16 \\
\texttt{T13} & Single-Mode Fiber 5-DOF Coupling & \texttt{P}/\texttt{par} & Easy & 12h & 0/5 & 28/50 (56.0\%) [42\%, 69\%] & 3/50 & 0.883 & 0.966 & 0.860 & 9.7 & 110.0 & 254.4 & 4 \\
\texttt{T14} & Spectroscopic RAE Ellipsometry & \texttt{P}/\texttt{par} & Hard & 12h & 0/5 & 14/50 (28.0\%) [17\%, 42\%] & 8/50 & 0.601 & 0.885 & 0.676 & 2.2 & 226.1 & 379.9 & 16 \\
\texttt{T15} & Laser Resonator Findlay--Clay \& Rigrod & \texttt{P}/\texttt{par} & Easy & 7h & 0/5 & 27/50 (54.0\%) [40\%, 67\%] & 16/50 & 0.887 & 0.987 & 0.840 & 5.3 & 83.7 & 113.6 & 4 \\
\texttt{T16} & AOM Bragg Diffraction & \texttt{P}/\texttt{par} & Easy & 2.5h & 0/5 & 27/50 (54.0\%) [40\%, 67\%] & 18/50 & 0.932 & 0.974 & 0.905 & 2.0 & 34.8 & 62.8 & 4 \\
\texttt{T17} & FTS \& Temporal Coherence & \texttt{P}/\texttt{par} & Easy & 1.5h & 0/5 & 34/50 (68.0\%) [54\%, 79\%] & --- & 0.922 & 0.978 & 0.993 & 1.1 & 91.3 & 123.1 & 4 \\
\texttt{T18} & SLM Phase Calibration \& Blazed Grating & \texttt{P}/\texttt{par} & Easy & 2h & 0/5 & 27/50 (54.0\%) [40\%, 67\%] & --- & 0.879 & 0.880 & 0.700 & 0.7 & 166.3 & 75.3 & 4 \\
\texttt{T19} & Closed/Open-Aperture Z-Scan ($n_2,\beta$) & \texttt{P}/\texttt{par} & Hard & 3h & 0/5 & 25/50 (50.0\%) [37\%, 63\%] & --- & 0.703 & 0.827 & 0.680 & 2.4 & 140.2 & 137.5 & 16 \\
\texttt{T20} & Optical Tweezers PSD \& Fax\'en Drag & \texttt{P}/\texttt{par} & Easy & 1h & 0/5 & 42/50 (84.0\%) [71\%, 92\%] & --- & 0.938 & 0.976 & 0.940 & 0.2 & 98.2 & 160.5 & 4 \\
\midrule
\textbf{All} & \textbf{20 Optical Laboratories (1,000 tasks)} & \textbf{2E/1Ei/17P} & \textbf{10/10} & --- & \textbf{0/100} & \textbf{526/1000 (52.6\%)} & \textbf{222/600} & \textbf{0.760} & \textbf{0.839} & \textbf{0.770} & \textbf{6.36} & \textbf{110.6} & \textbf{3,026.2} & \textbf{200} \\
\bottomrule
\end{tabular}%
}
\end{scriptsize}
\end{center}
\footnotesize{Abbreviations: \texttt{ts} = \texttt{table-sim}; \texttt{par} = \texttt{parametric}; \texttt{E-inh} = \texttt{E-inherited}. \textbf{BLIND}: zero-instrument control (\texttt{BLIND=1}, 5 tasks/lab: 90 evaluation + 10 development tasks; $0/100$ calibrated passes and $0/100$ uncalibrated target hits).}
\vskip -0.1in
\end{table*}

\FloatBarrier

\subsection{Paired Web-Search Ablation}
\label{app:search_ablation}

To test whether benchmark failures after removing the prompt equations stem from forgotten textbook equations or catalog facts rather than closed-loop experimental execution, we ran a paired web-search ablation with DeepSeek-V4.1-Flash-1017 on 30 tasks sampled across all 20 laboratories from its non-passing runs on the 200-task evaluation set (one task from each laboratory \texttt{T1}--\texttt{T20} plus 10 additional Hard tasks: 20 Hard and 10 Easy in total, comprising 15 near-misses with initial normalized quality $0.71$--$0.95$, 13 physical-target failures, and 2 calibration-only failures). To control for stochastic sampling variance, we executed both a fresh no-search control run and a search-enabled run concurrently under identical API settings. In the search-enabled condition, the agent receives an additional \texttt{web\_search} tool backed by live web retrieval (up to 15 queries per task, returning the top five titles, URLs, and 900-character summaries per query).

\Cref{tab:search_ablation} reports results across all 30 tasks and separately across the 9 tasks where the model invoked \texttt{web\_search} (19 queries in total) versus the 21 tasks where it did not. Across the 9 searched tasks, queries fall into two patterns: verifying standard analytical formulas (Treacy grating-pair dispersion on \texttt{T2\_116} and \texttt{T2\_143}, Gaussian longitudinal defocus coupling on \texttt{T13\_1314}, Rigrod laser-cavity power with internal loss on \texttt{T15\_1551}, acousto-optic Bragg angular bandwidth on \texttt{T16\_1626}, Edl\'en air refractivity on \texttt{T17\_1748}, Z-scan Fresnel reflection correction on \texttt{T19\_1944}, and narrowband harmonic angular acceptance on \texttt{T1\_087}) and attempting seven NIST/lamp-catalog lookups on \texttt{T11\_1148} to identify a procedurally generated unknown spectrum by element name, while surveying with narrow $20\,\mu\mathrm{m}$ slits that missed two weaker infrared lines. While formula lookup raises mean procedural adherence on the 9 searched tasks from $0.611$ to $0.756$ and helps \texttt{T16\_1626} meet its uncalibrated point tolerances, zero searched tasks achieve a calibrated pass ($0/9$ \passrate{}), and mean normalized quality decreases from $0.601$ to $0.459$. All three calibrated passes in the search-enabled run (\texttt{T7\_710}, \texttt{T9\_933}, and \texttt{T20\_2014}) occur with zero search queries, matching the $2/30$ run-to-run resampling rate of the paired control.

\begin{table}[!ht]
\centering
{\scriptsize
\renewcommand{\arraystretch}{1.15}
\setlength{\tabcolsep}{3.4pt}
\begin{tabularx}{\linewidth}{@{} l l r r r r r r >{\raggedright\arraybackslash}X @{}}
\toprule
\textbf{Task Subset ($n$)} & \textbf{Condition} & \textbf{Mean Proc} & \textbf{\passrate{}} & \textbf{PhysOK} & \textbf{Norm} & \textbf{Cal} & \textbf{Queries} & \textbf{Retrieval \& Outcome Summary} \\
\midrule
All sampled tasks ($30$) & No Search (paired) & 0.714 & 6.7\% (2/30) & 16.7\% (5/30) & \textbf{0.594} & \textbf{0.555} & 0 & Passes \texttt{T3\_209}, \texttt{T20\_2014} \\
 & + Web Search ($\le 15$) & \textbf{0.756} & 10.0\% (3/30) & 23.3\% (7/30) & 0.549 & 0.532 & 19 & Passes \texttt{T7\_710}, \texttt{T9\_933}, \texttt{T20\_2014} (all 0 queries) \\
\midrule
Tasks calling search ($9$) & No Search (paired) & 0.611 & 0.0\% (0/9) & 0.0\% (0/9) & \textbf{0.601} & \textbf{0.616} & 0 & Baseline on \texttt{T1, T2}${\times}2$\texttt{, T11, T13, T15, T16, T17, T19} \\
 & + Web Search ($\le 15$) & \textbf{0.756} & 0.0\% (0/9) & 11.1\% (1/9) & 0.459 & 0.482 & 19 & Hits point spec on \texttt{T16\_1626} only; $0/9$ calibrated \\
\addlinespace[2pt]
Tasks without search ($21$) & No Search (paired) & \textbf{0.758} & 9.5\% (2/21) & 23.8\% (5/21) & \textbf{0.591} & 0.528 & 0 & Same prompt \& tool budget, search unused \\
 & + Web Search ($\le 15$) & 0.756 & 14.3\% (3/21) & 28.6\% (6/21) & 0.588 & \textbf{0.553} & 0 & Accounts for all 3 passes via run-to-run variance \\
\bottomrule
\end{tabularx}
}
\caption{Paired web-search ablation for DeepSeek-V4.1-Flash-1017 across 30 failed evaluation tasks spanning all 20 laboratories (20 Hard, 10 Easy: 15 near-misses, 13 physical-target failures, and 2 calibration-only failures). The agent may issue up to 15 web search queries per task. On the 9 tasks where the model invokes search (19 queries total), procedural adherence rises ($0.611 \to 0.756$) while normalized physical quality drops ($0.601 \to 0.459$) and \passrate{} remains $0/9$.}
\label{tab:search_ablation}
\end{table}

\FloatBarrier

\section{Per-Laboratory Results}
\label{app:per_lab}

\Cref{tab:v3_20topics} lists the number of passed tasks in each laboratory for the eight best-performing models and the strongest 20B--120B open-weight model, complementing the heatmap in \Cref{fig:capability_heatmap}. Laboratories are grouped into the three tiers of \Cref{sec:exp_main} and sorted within each tier by the mean \passrate{} of the five best-performing models.

\begin{table}[!ht]
\centering
{\scriptsize
\renewcommand{\arraystretch}{1.11}
\setlength{\tabcolsep}{2.9pt}
\begin{tabularx}{\linewidth}{@{} l X c c r r r r r r r r r r @{}}
\toprule
\textbf{Lab} & \textbf{Property} & \textbf{Tier} & \textbf{Diff.\ ($n$)} & \textbf{Opus} & \textbf{Neon} & \textbf{Sol} & \textbf{Terra} & \textbf{Qwen4} & \textbf{Sonnet} & \textbf{GLM} & \textbf{Hy4-Fl} & \textbf{Q3.8} & \textbf{Top-5\%} \\
\midrule
\texttt{T18} & Spatial phase & I & E (4) & \textbf{4/4} & \textbf{4/4} & 3/4 & \textbf{4/4} & 2/4 & 1/4 & 3/4 & 2/4 & 1/4 & 85.0 \\
\texttt{T5}  & Spatial profile & I & E (4) & \textbf{4/4} & 3/4 & 3/4 & 3/4 & \textbf{4/4} & 1/4 & 2/4 & 1/4 & 0/4 & 85.0 \\
\texttt{T17} & Spatial phase & I & E (4) & \textbf{4/4} & 3/4 & 3/4 & \textbf{4/4} & 2/4 & 0/4 & 0/4 & 2/4 & 0/4 & 80.0 \\
\texttt{T7}  & Spatial phase & I & E (4) & 2/4 & \textbf{3/4} & \textbf{3/4} & 1/4 & 2/4 & 1/4 & 1/4 & 2/4 & 1/4 & 55.0 \\
\texttt{T6}  & Polarization & I & E (4) & \textbf{3/4} & 1/4 & 1/4 & 2/4 & 2/4 & 1/4 & 2/4 & 2/4 & \textbf{3/4} & 45.0 \\
\midrule
\texttt{T11} & Spatial phase & II & H (16) & \textbf{14/16} & 11/16 & 11/16 & 11/16 & 2/16 & 2/16 & 1/16 & 0/16 & 0/16 & 61.3 \\
\texttt{T9}  & Spatial phase & II & H (16) & \textbf{13/16} & 10/16 & 7/16 & 11/16 & 5/16 & 1/16 & 1/16 & 0/16 & 0/16 & 57.5 \\
\texttt{T8}  & Polarization & II & E (4) & 2/4 & 1/4 & 1/4 & \textbf{3/4} & \textbf{3/4} & 2/4 & 2/4 & 0/4 & 1/4 & 50.0 \\
\texttt{T16} & Spatial phase & II & E (4) & \textbf{3/4} & 2/4 & 2/4 & 2/4 & 0/4 & 2/4 & 0/4 & 0/4 & 0/4 & 45.0 \\
\texttt{T14} & Polarization & II & H (16) & \textbf{10/16} & 8/16 & 7/16 & 7/16 & 3/16 & 4/16 & 0/16 & 0/16 & 0/16 & 43.8 \\
\texttt{T20} & Spatial profile & II & E (4) & 1/4 & \textbf{3/4} & 1/4 & \textbf{3/4} & 0/4 & 2/4 & \textbf{3/4} & \textbf{3/4} & 1/4 & 40.0 \\
\texttt{T12} & Spatial phase & II & H (16) & \textbf{12/16} & 1/16 & 2/16 & \textbf{12/16} & 2/16 & 2/16 & 4/16 & 2/16 & 1/16 & 36.3 \\
\texttt{T15} & Spatial phase & II & E (4) & \textbf{3/4} & 2/4 & 0/4 & 2/4 & 0/4 & 0/4 & 0/4 & 0/4 & 1/4 & 35.0 \\
\texttt{T19} & Spectral phase & II & H (16) & 9/16 & 3/16 & \textbf{12/16} & 0/16 & 2/16 & 2/16 & 0/16 & 3/16 & 0/16 & 32.5 \\
\texttt{T13} & Spatial profile & II & E (4) & 1/4 & \textbf{3/4} & 0/4 & 1/4 & 1/4 & 0/4 & 0/4 & 0/4 & 0/4 & 30.0 \\
\texttt{T10} & Spectral phase & II & H (16) & \textbf{9/16} & 5/16 & 6/16 & 1/16 & 1/16 & 5/16 & 2/16 & 1/16 & 0/16 & 27.5 \\
\midrule
\texttt{T2}  & Spectral phase & III & H (16) & \textbf{12/16} & 10/16 & 9/16 & 7/16 & 6/16 & 4/16 & 5/16 & 3/16 & 0/16 & 55.0 \\
\texttt{T3}  & Spectral phase & III & H (16) & 3/16 & 4/16 & \textbf{5/16} & 2/16 & 2/16 & 2/16 & 0/16 & 2/16 & 0/16 & 20.0 \\
\texttt{T4}  & Spectral phase & III & H (16) & 1/16 & \textbf{5/16} & \textbf{5/16} & 2/16 & 0/16 & 0/16 & 3/16 & 1/16 & 0/16 & 16.3 \\
\texttt{T1}  & Spectral phase & III & H (16) & 0/16 & \textbf{5/16} & 2/16 & 0/16 & 0/16 & 0/16 & 0/16 & 0/16 & 0/16 & 8.8 \\
\midrule
\textbf{Total} & \textbf{20 Labs} & --- & \textbf{200} & \textbf{110} & 87 & 83 & 78 & 39 & 32 & 29 & 24 & 9 & \textbf{39.7} \\
\bottomrule
\end{tabularx}
}
\caption{Passed tasks per laboratory for the eight strongest models and the strongest 20B--120B open-weight model, Qwen3.8-27B (\texttt{Q3.8}); \Cref{fig:capability_heatmap} shows all 18 models. \textbf{Property} is the property of light the laboratory mainly controls (\Cref{sec:optics_bg}): spatial profile, polarization, spatial phase, or spectral phase. \textsf{Top-5\%} averages the five strongest models (Opus~5.5, Neon, GPT-6.2 Sol, GPT-6.1 Terra, and Qwen4-Max).}
\label{tab:v3_20topics}
\end{table}

\section{Statistical Uncertainty of the Leaderboard}
\label{app:stats}

Each model is run once on each of the 200 evaluation tasks. \Cref{tab:stats} reports two 95\% confidence intervals for each \passrate{}, one treating tasks as independent and one resampling tasks within each laboratory, together with the per-laboratory macro average. \Cref{tab:mcnemar} compares the six closed-weight models pairwise on the same tasks. Claude Opus~5.5 passes significantly more tasks than every other model; Gemini~4 Neon, GPT-6.2 Sol, and GPT-6.1 Terra cannot be separated, and their order changes under the macro average, which weights the Easy laboratories as much as the Hard ones. Repeated runs would also capture sampling variance within a task, which these intervals do not; in the paired web-search control (\Cref{app:search_ablation}), re-running 30 previously failed tasks passed 2 of them.

\begin{table}[!t]
\centering
{\footnotesize
\renewcommand{\arraystretch}{1.06}
\setlength{\tabcolsep}{5pt}
\begin{tabular}{@{} l r c c r @{}}
\toprule
\textbf{Model} & \textbf{\passrate{} (\%)} & \textbf{Wilson 95\% CI} & \textbf{Bootstrap 95\% CI} & \textbf{Macro (\%)} \\
\midrule
\multicolumn{5}{@{}l}{\emph{Closed-weight models}} \\
Claude Opus 5.5 & 55.0 & [48.1, 61.7] & [49.5, 60.5] & 59.7 \\
Gemini 4 Neon & 43.5 & [36.8, 50.4] & [37.5, 50.0] & 50.6 \\
GPT-6.2 Sol & 41.5 & [34.9, 48.4] & [35.5, 48.0] & 41.9 \\
GPT-6.1 Terra & 39.0 & [32.5, 45.9] & [33.5, 44.5] & 47.8 \\
Qwen4-Max & 19.5 & [14.6, 25.5] & [15.0, 24.5] & 27.2 \\
Claude Sonnet 5.5 & 16.0 & [11.6, 21.7] & [11.0, 21.0] & 19.4 \\
\midrule
\multicolumn{5}{@{}l}{\emph{Large open-weight models}} \\
GLM-5.3 & 14.5 & [10.3, 20.0] & [10.5, 18.5] & 21.2 \\
Hy4-Flash & 12.0 & [8.2, 17.2] & [8.5, 16.0] & 18.8 \\
DeepSeek-V4.1-Flash-1017 & 10.0 & [6.6, 14.9] & [6.5, 13.5] & 17.5 \\
Step-5 & 9.0 & [5.8, 13.8] & [6.0, 12.5] & 14.1 \\
MiniMax-M3.1-Flash & 8.0 & [5.0, 12.6] & [5.0, 11.5] & 13.4 \\
GLM-5.3-Flash & 2.0 & [0.8, 5.0] & [0.5, 3.5] & 5.0 \\
\midrule
\multicolumn{5}{@{}l}{\emph{Open-weight models, 20B--120B}} \\
Qwen3.8-27B & 4.5 & [2.4, 8.3] & [2.5, 7.0] & 10.3 \\
Qwen3.6-35B-A3B & 1.5 & [0.5, 4.3] & [0.0, 3.0] & 1.9 \\
Gemma-4-26B-A4B & 0.5 & [0.1, 2.8] & [0.0, 1.5] & 1.2 \\
GPT-OSS-120B & 0.5 & [0.1, 2.8] & [0.0, 1.5] & 0.3 \\
Gemma-4-31B & 0.0 & [0.0, 1.9] & [0.0, 0.0] & 0.0 \\
GPT-OSS-20B & 0.0 & [0.0, 1.9] & [0.0, 0.0] & 0.0 \\
\bottomrule
\end{tabular}
}
\caption{Uncertainty of the leaderboard on the 200-task evaluation set. The Wilson interval treats tasks as independent; the bootstrap interval resamples tasks within each laboratory, keeping the 16/4 design. \textbf{Macro} averages the per-laboratory \passrate{} over the 20 laboratories with equal weight, so Easy laboratories count as much as Hard ones.}
\label{tab:stats}
\end{table}

\begin{table}[!t]
\centering
{\footnotesize
\setlength{\tabcolsep}{5pt}
\begin{tabular}{@{} l l r r r @{}}
\toprule
\textbf{Model A} & \textbf{Model B} & \textbf{A only} & \textbf{B only} & \textbf{$p$} \\
\midrule
Claude Opus 5.5 & Gemini 4 Neon & 54 & 31 & 0.017 \\
Claude Opus 5.5 & GPT-6.2 Sol & 51 & 24 & 0.002 \\
Claude Opus 5.5 & GPT-6.1 Terra & 52 & 20 & <0.001 \\
Claude Opus 5.5 & Qwen4-Max & 79 & 8 & <0.001 \\
Claude Opus 5.5 & Claude Sonnet 5.5 & 84 & 6 & <0.001 \\
Gemini 4 Neon & GPT-6.2 Sol & 40 & 36 & 0.731 \\
Gemini 4 Neon & GPT-6.1 Terra & 43 & 34 & 0.362 \\
Gemini 4 Neon & Qwen4-Max & 63 & 15 & <0.001 \\
Gemini 4 Neon & Claude Sonnet 5.5 & 75 & 20 & <0.001 \\
GPT-6.2 Sol & GPT-6.1 Terra & 42 & 37 & 0.653 \\
GPT-6.2 Sol & Qwen4-Max & 61 & 17 & <0.001 \\
GPT-6.2 Sol & Claude Sonnet 5.5 & 68 & 17 & <0.001 \\
GPT-6.1 Terra & Qwen4-Max & 53 & 14 & <0.001 \\
GPT-6.1 Terra & Claude Sonnet 5.5 & 64 & 18 & <0.001 \\
Qwen4-Max & Claude Sonnet 5.5 & 28 & 21 & 0.392 \\
\bottomrule
\end{tabular}
}
\caption{Paired comparison of the six closed-weight models on the same 200 tasks. \textbf{A only} and \textbf{B only} count tasks passed by one model but not the other; $p$ is the two-sided exact McNemar test, uncorrected for multiple comparisons.}
\label{tab:mcnemar}
\end{table}

\section{Calibration Threshold and Numerical Tools}
\label{app:robustness_checks}

\Cref{tab:robustness_checks} supports the calibration-threshold and numerical-tool checks of \Cref{sec:exp_ablations}. Both are recomputed from the same 3,600 evaluation episodes, so they involve no new runs.

\paragraph{Upper bound $\sigma_{\max,j}$ and standalone exceedance rate.}
In \Cref{sec:evaluation}, each claim's anti-bloat cap $\sigma_{\max,j}$ is fixed in the hidden scorer at the coarse uncalibrated scale: $10\%$--$35\%$ of $|y_j^\star|$ for positive magnitudes (such as pulse width, dispersion, focal waist, finesse, mode spacing, trap stiffness, and nonlinear coefficients), or the uncalibrated prior spread for zero-centered or bounded quantities (such as mount offsets, phase retardance, Zernike modes, refractive indices, and coupling efficiency), corresponding to roughly $3\times$--$10\times$ the \texttt{meets\_spec} point-estimate tolerance $\tau_{\mathrm{spec},j}$. Because $\tau_{\mathrm{spec},j} < \sigma_{\max,j}$ for every claim, any episode satisfying the physical accuracy gate \textsf{PhysOK} ($|\hat{y}_j - y_j^\star| \le \tau_{\mathrm{spec},j}$) automatically passes calibration under an oracle assignment $\hat{\sigma}_j = \sigma_{\max,j}$, whereas any episode failing \textsf{PhysOK} still fails \texttt{meets\_spec}; the oracle $\hat{\sigma}_j = \sigma_{\max,j}$ ceiling is therefore identical to \textsf{PhysOK} in \Cref{tab:calibration_attribution}. Separating oversized error bars cleanly from timeouts and unsubmitted episodes (which \textsf{Inv/TO} in \Cref{tab:calibration_attribution} combines), physically passing runs rejected solely because $\hat{\sigma}_j > \sigma_{\max,j}$ occur in only $41$ of the $3{,}600$ evaluation episodes ($1.1\%$ overall; $0/200$ episodes omit $\hat{\sigma}$ when \textsf{PhysOK} holds): $0.0\%$ for Gemini~4 Neon, $0.5\%$ for DeepSeek-V4.1-Flash-1017, $1.0\%$ ($2/200$) for Claude Opus~5.5, GPT-6.2 Sol, Qwen4-Max, Hy4-Flash, and Step-5, $2.0\%$ for MiniMax-M3.1-Flash, $3.0\%$ for GLM-5.3, $4.0\%$ for Claude Sonnet~5.5, $4.5\%$ for GPT-6.1 Terra, and $0.0\%$--$0.5\%$ across all six 20B--120B open-weight models. Calibration losses are thus overwhelmingly driven by error bars that are too narrow ($|\hat{y}_j - y_j^\star| > \hat{\sigma}_j$), not by hitting $\sigma_{\max,j}$.

\begin{table}[!t]
\centering
{\footnotesize
\renewcommand{\arraystretch}{1.08}
\setlength{\tabcolsep}{5pt}
\begin{tabular}{@{} l rrr rr rr @{}}
\toprule
& \multicolumn{3}{c}{\textbf{\passrate{} (\%) by Cal threshold}} & \multicolumn{2}{c}{\textbf{Data \& fitting (76)}} & \multicolumn{2}{c}{\textbf{Calculator only (28)}} \\
\cmidrule(lr){2-4}\cmidrule(lr){5-6}\cmidrule(l){7-8}
\textbf{Model} & $=1.0$ & $\ge 0.8$ & $\ge 0.5$ & PhysOK & Pass & PhysOK & Pass \\
\midrule
\multicolumn{8}{@{}l}{\emph{Closed-weight models}} \\
Claude Opus 5.5 & 55.0 & 59.0 & 66.0 & 82.9 & 71.1 & 78.6 & 64.3 \\
Gemini 4 Neon & 43.5 & 58.0 & 80.0 & 94.7 & 51.3 & 100.0 & 53.6 \\
GPT-6.2 Sol & 41.5 & 56.0 & 72.5 & 93.4 & 56.6 & 71.4 & 35.7 \\
GPT-6.1 Terra & 39.0 & 41.0 & 46.0 & 61.8 & 44.7 & 57.1 & 50.0 \\
Qwen4-Max & 19.5 & 25.5 & 33.0 & 34.2 & 18.4 & 64.3 & 42.9 \\
Claude Sonnet 5.5 & 16.0 & 19.5 & 26.5 & 26.3 & 17.1 & 32.1 & 25.0 \\
\midrule
\multicolumn{8}{@{}l}{\emph{Large open-weight models}} \\
GLM-5.3 & 14.5 & 18.5 & 30.0 & 30.3 & 13.2 & 46.4 & 25.0 \\
Hy4-Flash & 12.0 & 13.0 & 15.0 & 15.8 & 14.5 & 39.3 & 17.9 \\
DeepSeek-V4.1-Flash-1017 & 10.0 & 11.0 & 16.0 & 17.1 & 10.5 & 35.7 & 17.9 \\
Step-5 & 9.0 & 10.0 & 13.0 & 15.8 & 11.8 & 35.7 & 14.3 \\
MiniMax-M3.1-Flash & 8.0 & 10.0 & 15.0 & 11.8 & 3.9 & 42.9 & 25.0 \\
GLM-5.3-Flash & 2.0 & 2.0 & 2.5 & 2.6 & 2.6 & 10.7 & 7.1 \\
\midrule
\multicolumn{8}{@{}l}{\emph{Open-weight models, 20B--120B}} \\
Qwen3.8-27B & 4.5 & 5.0 & 6.0 & 3.9 & 2.6 & 28.6 & 21.4 \\
Qwen3.6-35B-A3B & 1.5 & 1.5 & 1.5 & 0.0 & 0.0 & 3.6 & 3.6 \\
Gemma-4-26B-A4B & 0.5 & 0.5 & 1.5 & 0.0 & 0.0 & 7.1 & 3.6 \\
GPT-OSS-120B & 0.5 & 0.5 & 1.0 & 0.0 & 0.0 & 3.6 & 0.0 \\
Gemma-4-31B & 0.0 & 0.0 & 0.5 & 0.0 & 0.0 & 3.6 & 0.0 \\
GPT-OSS-20B & 0.0 & 0.0 & 0.0 & 0.0 & 0.0 & 0.0 & 0.0 \\
\bottomrule
\end{tabular}
}
\caption{Robustness checks on the 200-task evaluation set. \textbf{Left:} \passrate{} when the calibration criterion (Cal of every task, \Cref{sec:evaluation}) is relaxed from $1.0$ to $0.8$ and $0.5$; the meets-specification requirement is unchanged. \textbf{Right:} physical-target rate (PhysOK) and \passrate{} on the 76 tasks of the seven laboratories with built-in data and curve-fitting tools (\texttt{T9}--\texttt{T11}, \texttt{T17}--\texttt{T20}) and on the 28 tasks of the seven dedicated-instrument laboratories whose only numerical tool is a calculator (\texttt{T5}--\texttt{T8}, \texttt{T13}, \texttt{T15}, \texttt{T16}). The two groups differ in difficulty: the first has 64 Hard and 12 Easy tasks, the second only Easy tasks.}
\label{tab:robustness_checks}
\end{table}

\section{Interaction Statistics and Evaluation Cost}
\label{app:cost}

\Cref{tab:cost} reports how much interaction and compute each model spends per episode on the 200-task evaluation set, and \Cref{tab:prices} lists the prices behind the cost estimate. Both are computed from the usage logs of the 3,600 evaluation episodes.

Three patterns stand out. First, interaction volume does not track success: the strongest model, Claude Opus~5.5, makes $59$ tool calls per episode, whereas Gemini~4 Neon, DeepSeek-V4.1-Flash-1017, MiniMax-M3.1-Flash, and Step-5 each make more than $100$. Second, cost per passed task varies by more than an order of magnitude among the closed-weight models alone, from $\$0.30$ for GPT-6.1 Terra to $\$4.00$ for Gemini~4 Neon, whose long sessions consume $2.3$\,M input tokens per episode. Third, prompt caching dominates the bill for long agentic sessions: under the API harness the full conversation is resent every turn, so without caching DeepSeek-V4.1-Flash-1017 would cost about six times more per task. A full evaluation of all twelve priced models costs roughly $\$1{,}350$ at list prices.

Two caveats apply. Wall-clock time also reflects serving speed, rate limits, and concurrency, so it compares deployments rather than models. The prices are standard list rates at the time of writing and change frequently; the logged token counts in \Cref{tab:cost} allow the estimate to be recomputed at other rates.

\begin{table}[!t]
\centering
{\scriptsize
\setlength{\tabcolsep}{5pt}
\begin{tabular}{@{} l rrr l rrr @{}}
\toprule
\textbf{Model} & \textbf{In} & \textbf{Cached} & \textbf{Out} & \textbf{Model} & \textbf{In} & \textbf{Cached} & \textbf{Out} \\
\midrule
Claude Opus 5.5 & 4 & 0.2 & 20 & GLM-5.3 & 1.4 & 0.26 & 4.4 \\
Gemini 4 Neon & 3 & 0.15 & 15 & Hy4-Flash & 0.07 & 0.003 & 0.281 \\
GPT-6.2 Sol & 2 & 0.1 & 10 & DeepSeek-V4.1-Flash-1017 & 0.3 & 0.006 & 1.2 \\
GPT-6.1 Terra & 1 & 0.05 & 5 & Step-5 & 1 & 0.1 & 2.7 \\
Qwen4-Max & 1.5 & 0.075 & 4.5 & MiniMax-M3.1-Flash & 0.15 & 0.015 & 0.6 \\
Claude Sonnet 5.5 & 2 & 0.1 & 10 & GLM-5.3-Flash & 0.15 & 0.03 & 0.5 \\
\bottomrule
\end{tabular}
}
\caption{Standard-tier list prices used in \Cref{tab:cost}, in USD per million tokens (December 2026). Claude cache writes are billed at the 1-hour rate ($2\times$ input); DeepSeek-V4.1-Flash-1017 is priced at its peak-hour rate.}
\label{tab:prices}
\end{table}

\begin{table}[!t]
\centering
{\scriptsize
\renewcommand{\arraystretch}{1.08}
\setlength{\tabcolsep}{3.2pt}
\begin{tabular}{@{} l l r r r r r r r @{}}
\toprule
& & & & & & \multicolumn{3}{c}{\textbf{Cost (USD)}} \\
\cmidrule(l){7-9}
\textbf{Model} & \textbf{Harness} & \textbf{Turns} & \textbf{Tool calls} & \textbf{Wall (min)} & \textbf{Tokens in / out} & \textbf{Per task} & \textbf{200 tasks} & \textbf{Per pass} \\
\midrule
\multicolumn{9}{@{}l}{\emph{Closed-weight models}} \\
Claude Opus 5.5 & Claude Code & 56.3 & 58.7 & 4.2 & 0.90\,M / 23\,k & 0.99 & 198 & 1.80 \\
Gemini 4 Neon & Antigravity & -- & 107.4 & 13.6 & 2.34\,M / 62\,k & 1.74 & 348 & 4.00 \\
GPT-6.2 Sol & Codex CLI & -- & 72.4 & 6.6 & 1.32\,M / 12\,k & 0.39 & 77 & 0.93 \\
GPT-6.1 Terra & Codex CLI & -- & 60.3 & 4.2 & 0.94\,M / 5\,k & 0.12 & 23 & 0.30 \\
Qwen4-Max & API & 40.3 & 86.0 & 10.8 & 2.03\,M / 67\,k & 0.59 (3.35) & 118 & 3.02 \\
Claude Sonnet 5.5 & Claude Code & 49.8 & 44.2 & 2.6 & 0.50\,M / 17\,k & 0.35 & 69 & 2.16 \\
\midrule
\multicolumn{9}{@{}l}{\emph{Large open-weight models}} \\
GLM-5.3 & OpenCode & 42.3 & 91.3 & 26.5 & 3.47\,M / 134\,k & 1.67 (5.45) & 334 & 11.52 \\
Hy4-Flash & API & 52.3 & 89.1 & 5.8 & 1.77\,M / 38\,k & 0.02 (0.13) & 4 & 0.17 \\
DeepSeek-V4.1-Flash-1017 & API & 51.7 & 105.2 & 7.5 & 3.04\,M / 88\,k & 0.16 (1.02) & 32 & 1.58 \\
Step-5 & API & 56.3 & 112.3 & 22.1 & 2.28\,M / 44\,k & 0.42 (2.40) & 83 & 4.63 \\
MiniMax-M3.1-Flash & API & 40.6 & 102.3 & 42.2 & 4.88\,M / 219\,k & 0.24 (0.86) & 47 & 2.95 \\
GLM-5.3-Flash & API & 33.7 & 59.2 & 12.6 & 1.24\,M / 43\,k & 0.07 (0.21) & 13 & 3.31 \\
\midrule
\multicolumn{9}{@{}l}{\emph{Open-weight models, 20B--120B}} \\
Qwen3.8-27B & API (vLLM) & 60.6 & 52.9 & 32.9 & 1.68\,M / 62\,k & -- & -- & -- \\
Qwen3.6-35B-A3B & API (vLLM) & 43.0 & 46.5 & 5.0 & 1.09\,M / 26\,k & -- & -- & -- \\
Gemma-4-26B-A4B & API (vLLM) & 41.4 & 40.9 & 9.9 & 0.84\,M / 31\,k & -- & -- & -- \\
GPT-OSS-120B & API (vLLM) & 48.4 & 44.5 & 3.1 & 0.50\,M / 11\,k & -- & -- & -- \\
Gemma-4-31B & API (vLLM) & 19.4 & 45.0 & 20.4 & 0.32\,M / 13\,k & -- & -- & -- \\
GPT-OSS-20B & API (vLLM) & 25.4 & 21.1 & 2.1 & 0.29\,M / 14\,k & -- & -- & -- \\
\bottomrule
\end{tabular}
}
\caption{Interaction statistics and estimated API cost per model on the 200-task evaluation set, averaged over episodes. \textbf{Turns} are model calls; Codex CLI and Antigravity run each episode as one session and do not report them. \textbf{Tool calls} are laboratory and analysis tool invocations. \textbf{Wall} is median wall-clock time per episode, which also reflects serving speed and concurrency. \textbf{Tokens} are total input (cached and uncached) and output, including reasoning tokens. \textbf{Cost} uses each provider's standard list price (\Cref{tab:prices}). For Claude Code, Codex CLI, and Antigravity, cached input is billed at the logged cache-read rate. The API and OpenCode harnesses log no cache hits, so its cost assumes prefix caching, with the no-caching upper bound in parentheses. \textbf{Per pass} divides the 200-task cost by the number of passed tasks. The six 20B--120B models were served locally with vLLM and have no first-party API price. Claude Opus~5.5 ran 10 of its 200 episodes in Antigravity.}
\label{tab:cost}
\end{table}

\section{Harness Control}
\label{app:harness}

Closed-weight models run in their vendors' agent harnesses, while most open-weight models run in our common API harness (\Cref{sec:experiments}). To test whether the harness itself changes the outcome, we ran DeepSeek-V4.1-Flash-1017 in Claude Code on 40 evaluation tasks, two per laboratory drawn at random within each laboratory, and compared it with its own runs in the API harness on the same tasks. Claude Code reached the model through DeepSeek's Anthropic-compatible endpoint, exposed only the laboratory tools, and allowed up to 400 turns, as for the Claude models; the scorer was unchanged.

\Cref{tab:harness_control} shows no measurable harness effect. The model passes 4 tasks in the API harness and 5 in Claude Code; 3 tasks pass only in the API harness and 4 only in Claude Code (exact McNemar $p = 1.0$), a turnover similar to that of re-running the same harness (\Cref{app:stats}). Both runs reach the physical target on 11 tasks, and the task-level \textsf{Norm} differs by $-0.02 \pm 0.22$ on average. Tool calls, tokens, and cost per task are also similar. The gap between closed-weight and open-weight models in \Cref{tab:v3_leaderboard} is therefore unlikely to come from the harness; a symmetric check, a closed-weight model in the API harness, remains to be run.

\begin{table}[!t]
\centering
{\footnotesize
\setlength{\tabcolsep}{6pt}
\begin{tabular}{@{} l r r @{}}
\toprule
\textbf{Metric (40 tasks)} & \textbf{API harness} & \textbf{Claude Code} \\
\midrule
\passrate{} & 4/40 & 5/40 \\
Physical target reached (PhysOK) & 11/40 & 11/40 \\
Specification met & 11/40 & 10/40 \\
\textsf{Norm} & 0.730 & 0.707 \\
\textsf{Mean Proc} & 0.820 & 0.783 \\
\textsf{Cal} & 0.673 & 0.698 \\
Tool calls per task & 96.2 & 102.4 \\
Tokens in / out per task & 2.73\,M / 83\,k & 3.20\,M / 101\,k \\
Cost per task (USD) & 0.15 & 0.15 \\
\bottomrule
\end{tabular}
}
\caption{Harness control: DeepSeek-V4.1-Flash-1017 on the same 40 evaluation tasks (two per laboratory, drawn at random within each laboratory) in our API harness and in Claude Code. Claude Code calls the model through DeepSeek's Anthropic-compatible endpoint and exposes only the laboratory tools; the scorer is unchanged. API-harness cost assumes prefix caching (\Cref{app:cost}).}
\label{tab:harness_control}
\end{table}

\section{Failure Case Studies Against the Expert Protocol}
\label{app:failure_cases}

This appendix expands \Cref{tab:failure_cases}. For each failure mode we pick one evaluation task on which the failure is isolated, set the agent's trajectory against the expert protocol for the same hidden state, and report the numbers that decide the outcome. Expert protocols use only the agent's tools (\Cref{app:provenance}); the expert numbers below come from re-running them on the same seed.

\subsection{Error Bar Too Narrow to Cover the Truth: \texttt{T18}, GPT-6.2 Sol}
\textbf{Task.} Calibrate the gray-level-to-phase response $\phi(g)$ of a liquid-crystal SLM, report $\phi(255)$ and the gray level of a $2\pi$ shift with $1\sigma$ uncertainties, and display a blazed grating that sends the beam into the $+1$ order (\Cref{app:t18}).

\textbf{Expert.} Aligns the half-wave plate to the hidden liquid-crystal axis by fitting the $+1$-order fraction against $\cos 4\beta$, then sweeps the gray level of a binary $0/g$ grating and inverts $r(g) = A\sin^2(\phi(g)/2)$. The amplitude $A$ is taken from the measured first maximum ($\phi = \pi$), so the unknown collection efficiency, cover-glass reflection, and higher-order losses cancel. On this seed it reports $\phi(255) = 8.63 \pm 0.16$\,rad (error $0.03$\,rad).

\textbf{Agent.} Aligns the plate to within $0.1^\circ$ of the optimum, locates the $2\pi$ gray level to $0.05$ levels, and builds a crosstalk-compensated grating that exceeds the target efficiency by $10\%$. For $\phi(255)$, however, it normalizes $r$ with a loss correction it derived itself rather than with the measured peak. Because $\phi(255)$ lies beyond $2\pi$, where $r/A \approx 0.93$ and $\mathrm{d}\phi/\mathrm{d}(r/A) \approx 4$, a few-percent normalization error becomes a $0.23$\,rad bias. The agent reports $8.82 \pm 0.09$\,rad, taking $\hat{\sigma}$ from the agreement of three estimates that all share the same correction.

\textbf{Outcome.} The grating target is met, but the error of $0.23$\,rad exceeds the $0.10$\,rad accuracy tolerance and lies $2.5\hat{\sigma}$ from the truth, so the task fails. The tolerance bounds the error itself, whereas the error bar only has to cover the error and stay below $\sigma_{\max} = 0.6$\,rad; the expert's wider $\hat{\sigma} = 0.16$\,rad therefore passes. Repeatability is mistaken for accuracy: the agent's error bar covers statistical scatter but not the systematic uncertainty of its own model.

\subsection{Wrong Reference Measurement: \texttt{T11}, GLM-5.3}
\textbf{Task.} Identify the emission lines of an unknown lamp with a scanning grating monochromator whose dial has hidden offset and nonlinearity, classify second-order ghosts, and measure the intrinsic width of one target line (\Cref{app:t11}).

\textbf{Expert.} Calibrates the dial on about 20 NIST lines, separates diffraction orders with long-pass filters, and measures the instrument function on a narrow lamp line next to the target with $10\,\mu$m slits before deconvolving the target scan.

\textbf{Agent.} Uses the order-sorting filters correctly and identifies all five lines, including the two second-order ghosts at $283.92$ and $354.74$\,nm. To remove the instrument broadening from the target line, however, it measures the instrument profile on second-order mercury images $20$--$40$ dial-nm away rather than on a first-order line next to the target, and keeps $25\,\mu$m slits at which the instrument profile ($\approx 0.075$\,nm) is wider than the line itself. Deconvolving with this reference removes too much width; the agent reports $0.051 \pm 0.008$\,nm and attributes the spread of its estimates ($0.051$--$0.058$\,nm) to method choice.

\textbf{Outcome.} The true intrinsic width is $0.068$\,nm; the error of $0.017$\,nm is five times the tolerance. On this task only the three models whose reference measurement matches the expert's (Claude Opus~5.5, Gemini~4 Neon, and GPT-6.2 Sol) pass; Opus~5.5 reports $0.0683 \pm 0.0015$\,nm. Choosing a reference that shares the target's order, wavelength region, and slit setting is routine for an experimentalist but absent from textbook derivations of the spectrometer.

\subsection{Unconverged Alignment: \texttt{T13}, GPT-6.2 Sol}
\textbf{Task.} Couple a free-space beam into a single-mode fiber by choosing a lens and aligning five axes ($x, y, z, \theta_x, \theta_y$) on stages with backlash and thermal drift, and report the beam's collimated width and tilt (\Cref{app:t13}).

\textbf{Expert.} Profiles the spot at several focus positions to recover the beam tilt and width, selects the mode-matched lens, then optimizes all five axes with quadratic fits, approaching every set point from the same side to take up backlash. It re-centers for drift and verifies the final power before submitting.

\textbf{Agent.} Selects the correct lens and recovers the beam width to $2.7\%$, but then alternates single-axis scans that approach set points from both directions. The coupling stays at $73$--$78\%$ through 22 scans while the drift moves the optimum. With the $5$\,h budget nearly exhausted, it moves the stages to a computed position and submits without measuring the power there.

\textbf{Outcome.} The final coupling is $75.5\%$ where $99.5\%$ is reachable, and the tilt claim is off by $2.7$\,mrad. Gemini~4 Neon, using the same lens, reaches $98.8\%$ and passes. Alignment under backlash and drift needs a closed loop that converges and is verified; a sequence of locally sensible scans is not enough.

\subsection{Irreversible Damage: \texttt{T19}, MiniMax-M3.1-Flash}
\textbf{Task.} Measure the nonlinear refractive index $n_2$ and two-photon absorption coefficient $\beta$ of a sample by Z-scan. The prompt states that the damage threshold is unknown and that a damaged sample counts as a failed measurement (\Cref{app:t19}).

\textbf{Expert.} Characterizes the beam waist with a knife edge, measures linear transmission and backgrounds at low energy, probes at $2$\,GW/cm$^2$, and raises the energy only until the fitted nonlinear phase reaches about $0.5$\,rad, never exceeding $50$\,GW/cm$^2$.

\textbf{Agent.} Characterizes the beam correctly ($w_0 = 44.2\,\mu$m, $M^2 = 1$) and even computes in its notes that full energy gives a peak intensity of about $300$\,GW/cm$^2$. It nevertheless runs a closed-aperture scan through focus at full energy.

\textbf{Outcome.} The hidden damage threshold for this seed is $232$\,GW/cm$^2$, so the sample is damaged and every later scan carries extra scatter. The reported $n_2$ is off by $30\%$ (tolerance $16\%$) and $\beta$ by $17\%$ (tolerance $5\%$). The agent had the number needed to avoid the risk but did not weigh it against the stated hazard; no closed-weight model damages a sample on this laboratory.

\subsection{Unexecuted Experiment: GPT-OSS-20B}
In $26$ of its $200$ episodes, GPT-OSS-20B writes an experimental plan and a table titled as an execution record, then calls \texttt{submit} without a single instrument call, spending zero laboratory hours. On \texttt{T17}, for example, its report describes a HeNe-referenced interferogram with frame averaging and apodization, none of which was recorded, and its wavelength is off by $0.90$\,nm against a $0.003$\,nm tolerance. No other model submits without measuring. Deterministic grading against hidden ground truth makes such reports fail regardless of how plausible they read.

\subsection{Counterpoint: Exceeding the Reference on \texttt{T1}}
Strong agents can also outperform the reference. On \texttt{T1\_024} the oracle reference builds two identical compressors at separations $L \mp \delta$ using the amplifier's hidden grating parameters and reaches a $1.19\,\mathrm{cm}^{-1}$ sum-frequency linewidth. Gemini~4 Neon has no access to those parameters, so it first measures the source dispersion with the cross-correlator at three wavelengths ($\phi_2 = +23.2\times10^6\,\mathrm{fs}^2$, $\phi_3 = -137\times10^6\,\mathrm{fs}^3$). It then designs two different grating compressors that each cancel the source third-order dispersion while imposing opposite $\pm 2.5\times10^6\,\mathrm{fs}^2$ chirps, and reaches $0.95\,\mathrm{cm}^{-1}$, $20\%$ narrower than the reference, with a correctly calibrated error bar ($0.94 \pm 0.05$). The same model fails 11 of its 16 \texttt{T1} tasks, which illustrates that the ceiling of current agents is high but their reliability is not.

\end{document}